\documentclass[preprint,authoryear,12pt]{elsarticle}

\usepackage[T1]{fontenc}
\usepackage{lmodern}
\usepackage{amsmath,amssymb}
\usepackage{graphicx}
\usepackage{booktabs}
\usepackage{array}
\usepackage{multirow}
\usepackage{threeparttable}
\usepackage{xcolor}
\usepackage{placeins}
\usepackage{etoolbox}
\usepackage[hidelinks,hypertexnames=false]{hyperref}
\usepackage{orcidlink}%
\hypersetup{pdftitle={A re-identification layer for long-term camera tracking of group-housed farm animals: towards longitudinal analysis},
  pdfauthor={Haiyu Yang, Sumit Sharma, Enhong Liu, Miel Hostens}}
\makeatletter
\newcommand{\eadas}[2]{\@ifundefined{@eadauthor}{}{\@eadauthor={#1}}\ead{#2}}
\providecommand{\nonumnote}[1]{\par\noindent #1\par}
\makeatother

\input{supp_xref}

\providecommand{\suppref}[1]{\ref{S-#1}}

\newcounter{pendingitems}
\DeclareRobustCommand{\pending}[1]{%
  \stepcounter{pendingitems}%
  \textcolor{red}{\textbf{[PENDING: #1]}}%
  \typeout{PENDING placeholder \arabic{pendingitems} (page \thepage): \detokenize{#1}}}
\AtEndDocument{%
  \ifnum\value{pendingitems}>0
    \typeout{}\typeout{*** \arabic{pendingitems}\space PENDING placeholder(s) remain in this build ***}\typeout{}%
  \fi}

\newcommand{\pl}[1]{\ensuremath{+}#1}
\newcommand{\qmark}{`?'}                         %
\newcommand{\calfmin}{calf-min}                   %
\newcommand{\pp}{percentage points}               %
\newcommand{\vitS}{ViT-S/16}
\newcommand{\vitB}{ViT-B/16}
\newcommand{\vitL}{ViT-L/16}
\newcommand{\vitG}{ViT-7B/16}

\newcolumntype{Q}[1]{>{\raggedright\arraybackslash}p{#1}}
\AtBeginEnvironment{table}{\renewcommand{\baselinestretch}{1}}

\makeatletter
\newcommand{\pending@measure}[1]{\textcolor{red}{\textbf{[PENDING: #1]}}}
\long\def\@makecaption#1#2{%
  \vskip\abovecaptionskip
  \def\@tempb{figure}\ifx\@captype\@tempb\scriptsize\else\footnotesize\fi
  \sbox\@tempboxa{\let\pending\pending@measure#1. #2}%
  \ifdim \wd\@tempboxa >\hsize
    #1. #2\par
  \else
    \global \@minipagefalse
    \hb@xt@\hsize{\hfil\box\@tempboxa\hfil}%
  \fi
  \vskip\belowcaptionskip}
\makeatother

\journal{Computers and Electronics in Agriculture}

\begin{document}

\begin{frontmatter}

\title{A re-identification layer for long-term camera tracking of group-housed farm animals: towards longitudinal analysis%
}

\author{Haiyu Yang\,\orcidlink{0009-0007-5125-4958}\corref{cor1}}
\eadas{Haiyu Yang}{hy625@cornell.edu}
\author{Sumit Sharma\,\orcidlink{0000-0002-4824-7569}}
\author{Enhong Liu\,\orcidlink{0000-0001-8608-9074}}
\author{Miel Hostens\,\orcidlink{0000-0001-5376-976X}}

\affiliation{organization={College of Agriculture and Life Sciences, Cornell University},
  city={Ithaca},
  statesep={},
  state={NY},
  postcode={14853},
  country={USA}}

\cortext[cor1]{Corresponding author.}

\nonumnote{\textit{Abbreviations:} CI, confidence interval; CPU, central processing unit; fps, frames per second; GPU,
  graphics processing unit; RFID, radio-frequency identification; SAM~3, Segment Anything Model~3; ViT, vision
  transformer.}

\begin{abstract}
Video tracking can follow animals in a pen for days, and farms already keep a record of every animal in their
management tools; aligning the two could support longitudinal analyses. Trackers, however, switch identities over long
video, and one switch misaligns the rest of an animal's visual history. Instead of pursuing higher tracking scores, we
developed a lightweight re-identification layer that assigns identities to anonymous tracker segments every 3~min using
part-based DINOv3 embeddings matched against frozen, expert-verified exemplars and a temporal pool accumulated over the
week. The layer can revise assignments, leave segments unlabelled or flag them for review. We evaluated it on four
group-housed dairy calves under one overhead camera, including infrared nights and nightly recording stops of almost
6~h, using whole days for training, validation and testing. On the two validation days, used for ablations and tuning,
99.97\% and 99.88\% of labelled calf-time was correct. During expert review of the five test days, no exchange of two
calves' labels was found, and the two wrong labels lasting more than 1~min were both flagged for review. The
results demonstrate the feasibility of appearance-based identity recovery over a week in this setting, although
evaluation across larger groups, pens and conditions remains necessary.
\end{abstract}


\end{frontmatter}

\section{Introduction}\label{sec:intro}

Precision livestock farming aims to monitor each animal continuously and automatically, so that care reaches individuals
rather than the group average \citep{berckmans2017general,halachmi2019smart}, increasingly with computer vision
\citep{garcia2020systematic,oliveira2021review}. Behaviour carries early signs of illness: sick calves change their
feeding and stop playing \citep{weary2009using}, and veal calves later diagnosed with disease behaved
differently ten days before diagnosis \citep{belaid2020using}. Such indicators can be measured automatically
\citep{rushen2012automated}, but only if each observation is attributed to the right animal.

Dairy farms already keep a record for every animal. Radio-frequency identification (RFID) ties milkings and feeder
visits to each animal \citep{trevarthen2008rfid,svensson2007identification}, and herd-management
software holds each cow's health events \citep{wenz2012retrospective}. Cameras add to such records wherever a gate or
a reader names the animal \citep{truman2022body}. In group-housed pens without individual identification at entry or
exit, cameras can record animals continuously for days, including behaviours that may precede illness. However, these
observations can be linked to individual farm records only when animal identities are maintained throughout the
recording period.

Multi-object trackers can follow animals in group pens \citep{yang2026modular}, but identity is their weak point over
long horizons \citep{luiten2021hota}: a weaner-pig tracker that scored 91.41\% multi-object tracking accuracy on short
clips reached a tracking percentage per individual of 16.78\% on an 85-min video \citep{wang2022towards}. In a
longitudinal record a switch costs more than in a benchmark, because until it is repaired one animal's observations
are written into another's history.

Re-identification has therefore been added to tracking to correct identity. In livestock, tracks have been named or
corrected from ear tags, from identifications at feeders and milking gates and from faces seen at the feeder
\citep{psota2020longterm,ngobibinbe2026hmm,guzhva2018now,han2025knowledge}, and general trackers and multi-animal tools
re-identify by appearance but assume continuous video \citep{aharon2022botsort,lauer2022multi}. Most of these
corrections rely on a tag or an external reader and were evaluated over minutes to days; re-identification of pigs
across weeks or months has been described as an unexplored challenge \citep{bernotas2026large}. To our knowledge, no
system has kept every animal of a group pen named from appearance, without tags or readers, through a week of video
with nightly recording stops and infrared nights (Table~\suppref{tab:s_related} compares this study with related
work).

Instead of a tracker with fewer switches, we built a lightweight re-identification layer that acts as a safety net
under the tracker, in place of the untested pool of hourly averaged embeddings proposed in our earlier work
\citep{yang2026lightweight}. The tracker follows each animal as anonymous segments and never decides identity. The
layer names every segment from appearance, revises a name when later evidence disagrees, and leaves a segment
unlabelled (\qmark) or flags it for review when the evidence is weak, so that a break in tracking or a night without
recording does not carry a wrong identity forward. Its exemplar pool, a dated, named set of each animal's appearances,
could in turn anchor longitudinal analyses of that animal. We tested the layer on four group-housed dairy calves,
which look alike from above, using a week of overhead video of one pen, by day and in infrared at night
\citep{yang2026calfplay}.

Our contributions are as follows.
\begin{itemize}
\item A resilient re-identification layer based on individual exemplars of part-based DINOv3 embeddings
  \citep{simeoni2025dinov3}, matched jointly every 3~min against a frozen, expert-verified pool and a temporal pool.
  On the two validation days 99.97\% and 99.88\% of labelled calf-time was correct, and in the expert review of the
  five test days no two calves exchanged labels and both wrong labels of more than a minute were flagged.
\item An ablation study from four angles, the embedding, the matching, the exemplar pool and the decision rule, to
  find the best combination of design choices for the layer.
\item Identity annotations for a real-farm video recording from a public dataset \citep{yang2026calfplay}, verified by
  a veterinarian on the training and validation days, and an evaluation of the layer on this recording with whole
  days for training, validation and testing, expert review of all five test days and six overnight recording stops.
\end{itemize}
\section{Materials and methods}\label{sec:methods}

\subsection{Animals, housing and recording}\label{sec:data}

We followed four female Holstein-Friesian calves housed as one group in a straw-bedded pen on a dairy farm in the
Netherlands. The same four calves were present on every recording day, a closed group, and we name them by coat: Black,
White, Half-and-half and Two-dots. The system reads no tag or other marker.

\begin{figure}[htbp]
\centering
\includegraphics{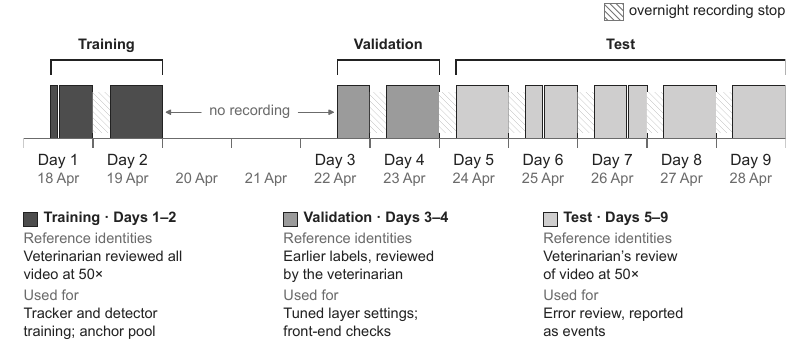}
\caption{Study design. Each bar is one recording day, Days~1--9, on a calendar axis (April 2024); breaks inside a bar
are missing video, and hatched gaps are overnight recording stops. Bar shade gives the split, and the text strip gives
each split's reference identities and use. 50$\times$, overlay video played at 50 times normal speed.}
\label{fig:design}
\end{figure}

One fixed camera gave a true overhead view of the whole pen, with no neighbouring pen in view, in colour by day and in
greyscale infrared at night, at 2304\,$\times$\,1296 pixels and about 25 frames per second (fps). The video is the
FarmA\_R1 recording of the public Calf Play Behavior Dataset \citep{yang2026calfplay,yang2026calfdescriptor}. Nine
days were recorded in April 2024, and we refer to them as Days~1--9 (Fig.~\ref{fig:design} gives the calendar dates;
nothing was recorded on the two days between Day~2 and Day~3). A day ran from about 05:45 to midnight, and recording
stopped every night for almost 6~h. We decoded every fifth frame (5~fps), the rate at which we tracked and scored
(Table~\suppref{tab:s_inventory} lists the dates, hours and frames of each day).

\subsection{Data partition}\label{sec:partition}

We split the recording into blocks of whole days in chronological order, as in deployment (Fig.~\ref{fig:design}):
Days~1--2 for training (31.83~h), Days~3--4 for validation (29.54~h) and Days~5--9 for testing (90.46~h). The day is
the unit for two reasons. First, at 5~fps neighbouring frames are nearly identical, so a random split of frames or
crops would put near-copies of the same posture, lying place and light on both sides and inflate accuracy through
leakage \citep{kapoor2023leakage,adam2024seaturtleid,roberts2017cross}. Second, a farm needs identity on days the
system has never seen: no track survives the nightly recording stop, so the identities must be recovered each morning
from appearance alone, and day blocks put these stops inside the evaluation, one within the validation days, one
before the test days and four within them.

The training days supplied the tracking front end (tracker backbone, detector and clean-up thresholds) and the frozen
anchor pool (Sections~\ref{sec:frontend} and~\ref{sec:identity}). The validation days served to tune the
re-identification layer, to check the front end, including two of its re-seed thresholds, and to run every ablation
(Section~\ref{sec:ablationdesign}). The test days served for the expert review of the final system's errors
(Section~\ref{sec:res_test}); the layer labelled Days~3--9 in one pass without any reference identity, so on the test
days its temporal pool also holds exemplars that it labelled itself on the validation days.
Section~\suppref{sec:s_splituse} lists what each split informed.

\subsection{Reference identities and scoring}\label{sec:scoring}

\begin{figure}[htbp]
\centering
\includegraphics{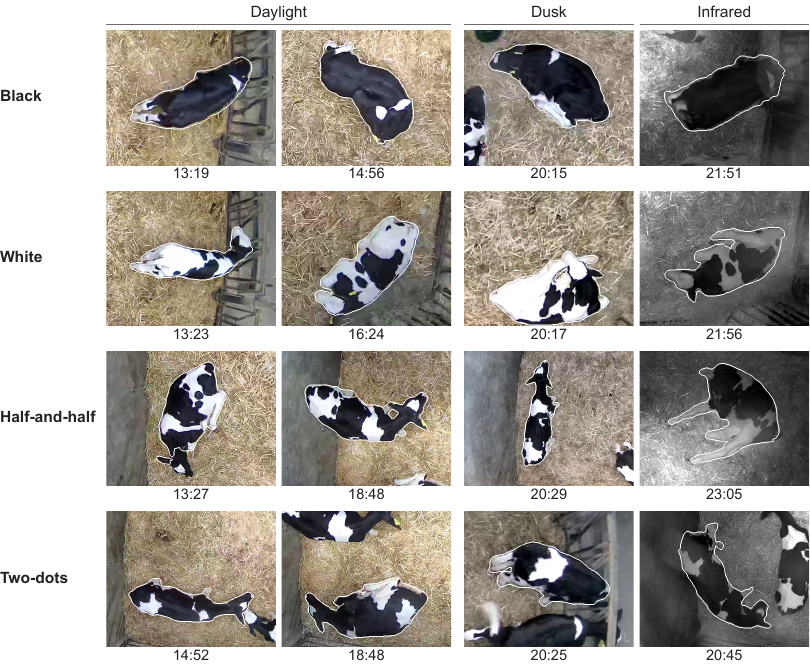}
\caption{The four calves, named by coat pattern. Rows: Black, White, Half-and-half and Two-dots; columns: two daylight
stills, one dusk still and one infrared still from Day~3, with the clock time below each. White outlines are tracked
masks. Dusk and infrared stills are contrast-stretched, because coat patterns are faint in raw infrared frames.}
\label{fig:calves}
\end{figure}

A veterinarian, one of the authors, made the reference identities of all three splits by reviewing overlay video of a
system's output (Fig.~\ref{fig:design}; Section~\suppref{sec:s_reference}). On the training days he judged identity
correct throughout on video of the original SAM~3 model's tracks \citep{carion2025sam3}, played at 50 times normal
speed (50$\times$), and he named the four calves blind on stills (Fig.~\ref{fig:calves}), which tied the training-day
identities to the labels of the week. On the validation days he reviewed an identity chain from an earlier version of
the system end to end, and it was corrected where he found it wrong. On the test days he reviewed the final system's video of
Days~6--9 end to end at 50$\times$, noting each wrong label, each mask merge and each stretch in which a calf was
unlabelled or not drawn. For Day~5 we used his interval notes on an earlier version's video, transferred to the final
system's masks (Section~\suppref{sec:s_test24}). Supplementary Videos S1--S7 show the
final system's video for Days~3--9.

Identity was scored on the validation days in calf-minutes. In each frame, system masks are paired with reference
masks by intersection over the smaller mask (at least 0.60) and take the paired reference calf
(Section~\suppref{sec:s_scoring}). Every calf-frame with a reference identity (trusted calf-time, $T$) is classed as
correct ($C$); wrong, flagged ($W_{\mathrm{f}}$, carrying a review flag); wrong, silent ($W_{\mathrm{s}}$); unlabelled
($U$, \qmark); or uncovered ($N$, no system mask), so that $T = C + W_{\mathrm{f}} + W_{\mathrm{s}} + U + N$. The
headline measure is the accuracy of labelled calf-time,
\begin{equation}
  A = \frac{C}{C + W_{\mathrm{f}} + W_{\mathrm{s}}},
  \label{eq:accuracy}
\end{equation}
which leaves \qmark{} and uncovered time out. Scoring the classes separately keeps coverage and accuracy apart, as in
selective prediction \citep{geifman2017selective}. Where results are split by time of day, dusk is 20:00--21:00 and
night starts at 21:00, by the clock (Section~\suppref{sec:s_phases}).

\subsection{Overview of the system}\label{sec:overview}

\begin{figure}[htbp]
\centering
\includegraphics{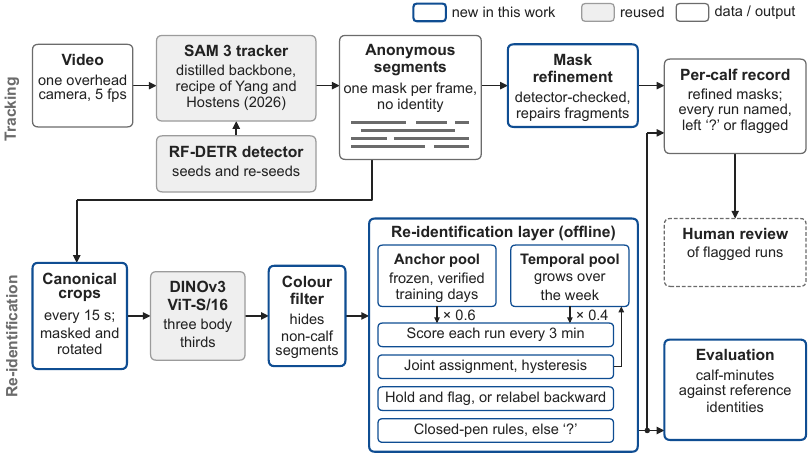}
\caption{The tracker and the re-identification layer. Top: a Segment Anything Model~3 (SAM~3) tracker with a distilled
backbone \citep{yang2026lightweight}, re-seeded by RF-DETR, stores anonymous mask segments. Bottom: crops cut every
15~s are embedded with DINOv3 \vitS; every 3~min the re-identification layer scores runs against both pools and names, flags or
leaves them \qmark. Dashed, human step; fps, frames per second.}
\label{fig:pipeline}
\end{figure}

The system has two parts (Fig.~\ref{fig:pipeline}). A tracker follows the four calves through each recording day
without knowing which is which and stores anonymous segments: a segment is one track's unbroken stretch of spatial
continuity, one instance mask per frame, which ends wherever that continuity is in doubt, for example after an absence
of more than a minute or a merge of two masks. The tracker never assigns an identity.

The re-identification layer (Section~\ref{sec:identity}) names the segments afterwards. In every 3-min window it compares each
segment's crop embeddings with two pools of exemplars, one frozen and expert-verified, one accumulated over the week,
and gives each run, a stretch of a segment between label changes, one of the four calf names or leaves it unlabelled
(\qmark), flagging contested evidence for review. Because every segment is named afresh, a break in tracking or an
overnight recording stop does not carry a wrong identity forward, and because labels are re-examined in every window,
a mask that has moved to another calf can be split off.

\subsection{Tracking front end}\label{sec:frontend}

\subsubsection{Tracker}

We used the distilled SAM~3 tracker design of \citet{yang2026lightweight}: the video tracker of SAM~3
\citep{carion2025sam3} with its image backbone replaced by a TinyViT student \citep{wu2022tinyvit} distilled from
SAM~3's backbone features. For this pen we distilled a new student with that recipe from training-day frames only
(Section~\suppref{sec:s_students}).

\subsubsection{Detector}

An RF-DETR-Seg-Small detector \citep{robinson2025rfdetr}, fine-tuned on 5,904 training-day images labelled from checked
SAM~3 tracks, seeds and re-seeds the tracker (Section~\suppref{sec:s_detector}). It runs every 120~s to confirm, close
or open tracks, and every 10~s while a calf's mask is lost or has collapsed to a sliver; it then re-seeds that calf
from a calf-sized detection that contains most of the calf's last whole mask and overlaps no other track or, by daylight
only, from a calf-sized detection that no track claims
(Table~\suppref{tab:s_trackerrules}). Every re-seed starts a new segment, so whether the calf is the same is left to
the re-identification layer.

\subsubsection{Clean-up}

Two offline steps follow, neither of which reads identity. Mask refinement replaces a fragment, a mask shrunk to part
of a calf such as its head, with the single calf-sized detection that contains it; it improves the stored masks and
the review videos, while the re-identification layer reads crops of the tracker's own masks (Section~\suppref{sec:s_refine}).
A colour filter hides segments that are not calves, such as a person in the pen: the coats are black, white or both,
so a segment is hidden when at least half of its crops contain more than a small share of bright, saturated pixels
(thresholds from the training days; Section~\suppref{sec:s_noncalf}).

\subsubsection{Crops and embeddings}\label{sec:crops}

Every 15~s, each track's mask yields a canonical crop: masked on a constant background, rotated so that the spine, the
first principal axis of the mask, is vertical, contrast-stretched and resized to 224\,$\times$\,224 pixels. The whole
crop and its top, middle and bottom thirds along the spine, each also turned by $180^{\circ}$ because the axis does
not tell which end is the head, are embedded with the small DINOv3 vision transformer, \vitS{}
\citep{simeoni2025dinov3}, which gives one L2-normalised 384-dimensional vector per image; the re-identification layer matches
only the thirds (Section~\suppref{sec:s_frontend}).

\subsection{Re-identification layer}\label{sec:identity}

\begin{figure}[htbp]
  \centering
  \includegraphics{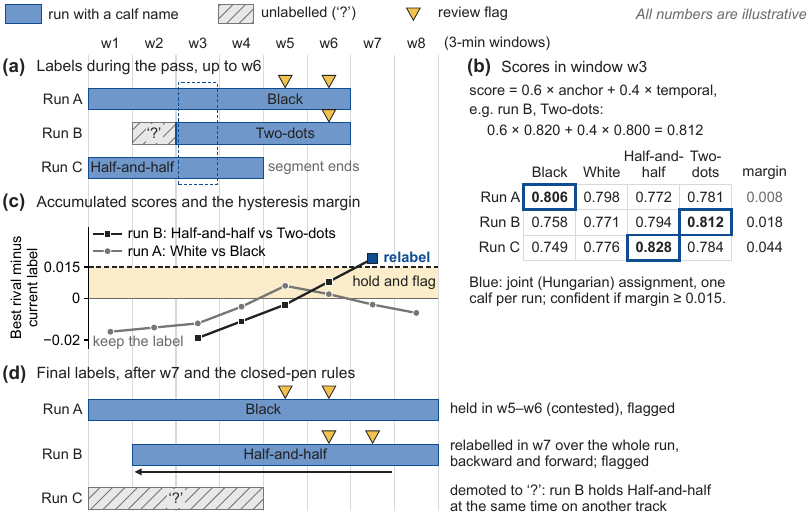}
  \caption{The re-identification layer at work (illustrative numbers). (a) Labels of three concurrent runs after
  window w6 of eight 3-min windows; triangles, review flags. (b) Window w3: scores ($0.6\times$ anchor
  $+\,0.4\times$ temporal) and joint assignment. (c) Accumulated scores: a rival's lead below 0.015 flags run A; a
  larger lead relabels run B. (d) Final labels: B relabelled backward, C demoted to \qmark.}
  \label{fig:layer}
\end{figure}

The re-identification layer gives every run one of the four coat names or leaves it unlabelled (\qmark;
Fig.~\ref{fig:layer}). It works after the tracker, not inside it: within a segment spatial continuity is a stronger
cue than appearance, and a tracker updated from its own uncertain appearance estimates drifts
\citep{matthews2004template}, so identity is decided by a layer that sees the whole timeline and may revise a label
or abstain. The layer scores each run against two pools of exemplars, decides jointly for all runs in view and then
applies the rules of a closed pen. Its main choices were compared with their alternatives on the validation days
(Section~\ref{sec:ablationdesign}).

\subsubsection{Exemplar pools and scores}

Runs are matched against individual exemplars, each embedded as three body parts (Section~\ref{sec:crops}),
because a single vector per crop, or an average over time such as the hourly averages proposed in our earlier work
\citep{yang2026lightweight}, may blur local and posture-specific detail.

The exemplars are kept in two pools. The anchor pool is frozen and holds expert-verified exemplars of each calf from
the two training days. The temporal pool is self-fed: it grows during the week from the crops of runs that the layer
has labelled with confidence, and so follows each calf's recent appearance. A self-fed pool alone can lock in its
first error, the confirmation bias known from self-training \citep{arazo2020pseudo}; the anchors, which the layer
cannot change, guard against it.

In each 3-min window, every run with at least two usable crops in it (a live run $r$) is scored against each calf $g$
as
\begin{equation}
  s_{r,g} = w\, s^{\mathrm{A}}_{r,g} + (1 - w)\, s^{\mathrm{T}}_{r,g},
  \label{eq:blend}
\end{equation}
where $s^{\mathrm{A}}_{r,g}$ and $s^{\mathrm{T}}_{r,g}$ are the mean similarities of the run's crops in the window to
their most similar exemplars of calf $g$ in the anchor pool and in the temporal pool, and $w = 0.6$ is the anchor
weight, chosen in the ablation (Section~\ref{sec:ablationdesign}). Sections~\suppref{sec:s_identity}
and~\suppref{sec:s_anchors} specify the similarity and how each pool is built, fed and sampled.

\subsubsection{Joint, reversible decisions}

A single crop is weak evidence, so the layer accumulates evidence over windows. In each window the Hungarian method
assigns live runs to distinct calves \citep{kuhn1955hungarian,munkres1957algorithms}; a run's window is confident if
its assigned calf leads every other calf by at least 0.015, a margin carried over from an earlier version of the layer
and never varied. Labels change with hysteresis: re-solving on accumulated scores relabels whole runs only if the joint
score gains at least this margin per changed run, and only outside a disturbed period (a burst of tracker events, as
during feeding); otherwise the runs are flagged as contested (Section~\suppref{sec:s_identity}).

The layer prefers abstention to error, as in the reject option of statistical decision theory \citep{chow1970optimum}: when
the evidence is weak or contradictory, it holds, flags or withdraws a label rather than switching it, and lists every
flagged run for review.

\subsubsection{Rules for a closed pen}

After the pass over the timeline, four rules use the fact that the pen holds exactly four calves
(Section~\suppref{sec:s_identity} gives their thresholds). A run that the windows left unlabelled takes the calf on
which most of its confident windows agree, the one calf that the other three tracks do not hold, or the label of a
predecessor that lost the calf moments before; and two concurrent runs may not hold the same calf, the run with weaker
evidence being demoted to \qmark. A label given by elimination comes neither from appearance nor from continuity, so
it always carries a flag. The overnight recording stops need no rule of their own: each morning's segments open as
unlabelled runs and are named against both pools like any other run.

\subsection{Ablation design}\label{sec:ablationdesign}

We compared the parts of the re-identification layer with their alternatives on the validation days, from four
angles: the embedding, the matching, the exemplar pool and the decision rule. Section~\ref{sec:res_ablation} lists
every alternative with its result, and Sections~\suppref{sec:s_ablation}--\suppref{sec:s_history} give the protocols.
Three sets of data were used.
\begin{itemize}
\item \textit{Query windows} (cue, body split and matching): 536 five-minute windows of Day~3, cut from
  review-verified tracks of the original SAM~3 and each matched against exemplars more than 30~min away. We also
  counted how many of 19 tracker breaks each matcher resolved.
\item \textit{Final tracks} (pool across days): the layer's labels, scored in calf-minutes
  (Section~\ref{sec:scoring}).
\item \textit{Tracks of an earlier version of our tracker} (backbone, pool feeding, anchor weight, decision rule and
  window length): compared once and not repeated on the final tracks.
\end{itemize}
Differences between matchers are given with 95\% confidence intervals (CI) from a paired bootstrap.

\subsection{Implementation}\label{sec:impl}

All stages were written in Python with PyTorch \citep{paszke2019pytorch} and Hugging Face Transformers
\citep{wolf2020transformers} and run on the Databricks cloud platform. Tracking, detector included, ran with each
recording day as a separate job on one NVIDIA A10 graphics processing unit (GPU); the calf student, the detector and
the backbone comparison were trained or run on an NVIDIA A100. The re-identification layer is a single-threaded
program for a central processing unit (CPU) that reads the stored segments, crops and embeddings, needs neither a GPU
nor the video, and can recompute every decision offline from the stored data; joint assignments use the Hungarian
solver of SciPy \citep{virtanen2020scipy}. The code, the masks with the final labels and the model weights are public
(see Data availability).
\section{Results}\label{sec:results}

\subsection{Identity on the validation days and over the week}\label{sec:res_week}

\begin{table}[htbp]
\centering
\renewcommand{\baselinestretch}{1}\small
\begin{threeparttable}
\caption{Identity scores of the final system on the two validation days, in calf-minutes against reference
identities.}
\label{tab:identity}
\footnotesize
\setlength{\tabcolsep}{5pt}
\begin{tabular}{@{}Q{1.5cm}rrrrrrr@{}}
\toprule
 & & & \multicolumn{2}{c}{Wrong} & & & Accuracy\textsuperscript{a} \\
\cmidrule(lr){4-5}
Day & Trusted\tnote{a} & Correct & flagged & silent & \qmark & Uncovered & (\%) \\
\midrule
Day 3            & 2,557.94 & 2,518.39 & 0.00 & 0.83 & 0.63 & 38.09 & 99.97 \\
Day 4\tnote{b}   & 4,127.48 & 4,049.02 & 0.54 & 4.14 & 3.89 & 69.89 & 99.88 \\
\bottomrule
\end{tabular}
\begin{tablenotes}\footnotesize
\item[a] Classes and accuracy as defined in Section~\ref{sec:scoring}: trusted, calf-minutes with a reference
identity; accuracy, correct $\div$ (correct + wrong), Eq.~\eqref{eq:accuracy}.
\item[b] The last half hour of Day~4, a pen-wide disturbance, is scored separately: 93.31\% of labelled time correct
(Section~\suppref{sec:s_scoring}).
\end{tablenotes}
\end{threeparttable}
\end{table}

On the two validation days, 99.97\% and 99.88\% of labelled calf-time was correct (Table~\ref{tab:identity}); over
both days the layer was wrong for 5.51~\calfmin{} in 111.4 calf-hours. Because the layer's settings were chosen on
these two days, the scores describe its tuned operating point, and the expert review of the test days is the
check on later days (Section~\ref{sec:res_test}).

\begin{figure}[htbp]
\centering
\includegraphics{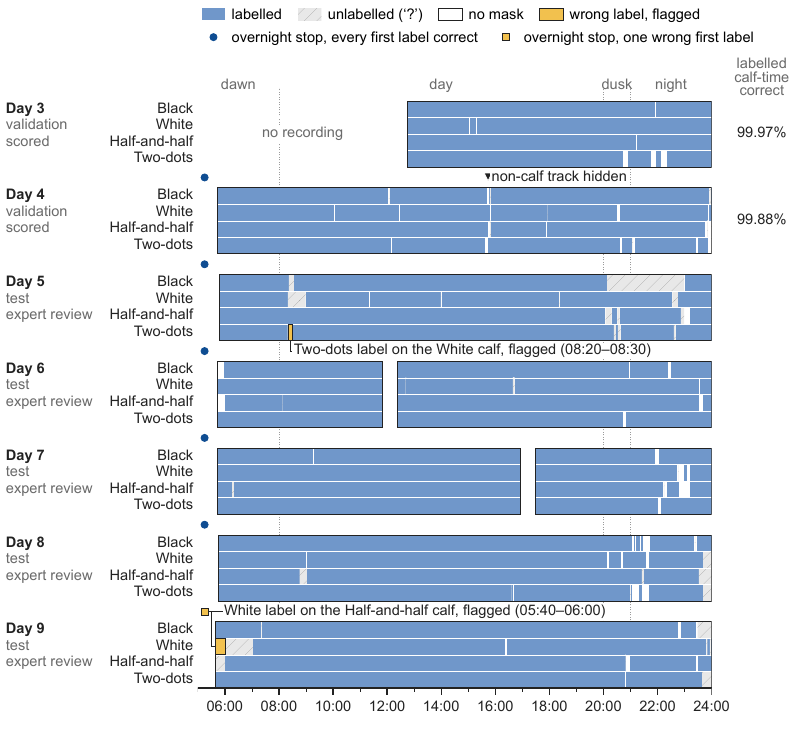}
\caption{Identities over the week (Days~3--9), one row per calf label per day in 1-min steps. Blue shows
coverage, not correctness; the right column gives the accuracy of labelled calf-time on the validation days. Markers
at the left show the overnight stop before each day; amber, the two wrong labels of more than a minute in the test
week, both flagged; triangle, hidden non-calf track.}
\label{fig:week}
\end{figure}

Over the week (Days~3--9; Fig.~\ref{fig:week}), 96.60\% of track time carried a calf label, 1.68\% was unlabelled
(\qmark) and for 1.68\% the tracker had no mask. These shares describe coverage, not correctness
(Table~\suppref{tab:s_shares}).

\subsection{What each part of the re-identification layer contributes}\label{sec:res_ablation}

\begin{figure}[htbp]
\centering
\includegraphics{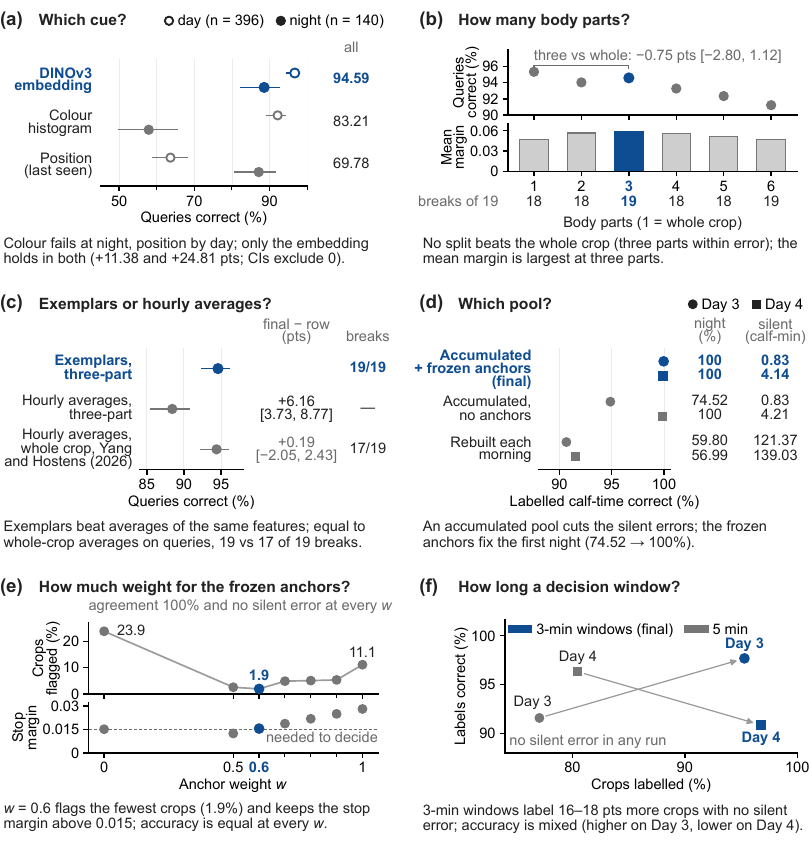}
\caption{What each part of the re-identification layer contributes (validation days). Blue, final choice; grey,
alternatives. (a--c) 536 five-minute query windows of Day~3: (a) cue; (b) number of body parts; (c) individual
exemplars against hourly averages. Whiskers and brackets, 95\% confidence intervals; breaks, tracker breaks resolved.
(d) Pool, on identical final tracks. (e) Anchor weight. (f) Window length. (e, f) Tracks of an earlier tracker
version.}
\label{fig:ablation}
\end{figure}

Table~\ref{tab:ablation} lists the comparison behind each design choice, and Fig.~\ref{fig:ablation} shows six of
them (Sections~\suppref{sec:s_ablation} and~\suppref{sec:s_backbone} give all comparisons). Three findings stand out.

\begin{table}[htbp]
\centering
\renewcommand{\baselinestretch}{1}\footnotesize
\begin{threeparttable}
\caption{What each part of the re-identification layer contributes on the validation days. Paired values (x / y) are
for Day~3 / Day~4; query windows are 536 five-minute windows of Day~3; pts, percentage points.}
\label{tab:ablation}
\scriptsize\setlength{\tabcolsep}{3pt}\renewcommand{\arraystretch}{1.0}
\begin{tabular}{@{}Q{1.9cm}Q{2.3cm}Q{2.7cm}Q{5.9cm}@{}}
\toprule
Part & Final choice & Compared with & Result \\
\midrule
\multicolumn{4}{@{}l}{\textbf{\scriptsize{}Embedding}} \\
\addlinespace[1pt]
Cue & DINOv3 embedding & colour histogram; last-seen position & 94.59 vs 83.21 and 69.78\% of query windows
  (Fig.~\ref{fig:ablation}a) \\
Body split & three body parts & whole crop & 94.59 vs 95.34\% of query windows; mean decision margin 0.0595 vs 0.0469
  (Fig.~\ref{fig:ablation}b) \\
Backbone & \vitS & \vitB, \vitL, \vitG\textsuperscript{a} & per crop 87.92 vs 84.87--86.75\%; 5-min windows
  98.97--99.34\% for all four (Fig.~\ref{fig:backbone}) \\
\multicolumn{4}{@{}l}{\textbf{\scriptsize{}Matching}} \\
\addlinespace[1pt]
Exemplars & individual exemplars & hourly averages & \pl{6.16} pts vs three-part averages; \pl{0.19} pts vs
  whole-crop averages \citep{yang2026lightweight}; tracker breaks resolved 19 vs 17 of 19
  (Fig.~\ref{fig:ablation}c) \\
\multicolumn{4}{@{}l}{\textbf{\scriptsize{}Pool}} \\
\addlinespace[1pt]
Pool feeding & frozen anchors + self-fed temporal pool & correctly labelled vs self-fed pool\textsuperscript{a} &
  99.26 vs 92.00\% of 5-min windows; night of Day~3 99.22 vs 54.26\% \\
Pool across days & accumulated pool + anchors & rebuilt each morning $\to$ accumulated $\to$ + anchors & 90.66 / 91.56
  $\to$ 94.87 / 99.90 $\to$ 99.97 / 99.90\% of labelled calf-time\textsuperscript{b,c} (Fig.~\ref{fig:ablation}d) \\
Anchor weight & $w = 0.6$ & $w = 0$ to 1\textsuperscript{a} & every labelled crop correct at every $w$; crops flagged
  1.9\% vs 23.9\% ($w = 0$) and 11.1\% ($w = 1$) (Fig.~\ref{fig:ablation}e) \\
\multicolumn{4}{@{}l}{\textbf{\scriptsize{}Decisions}} \\
\addlinespace[1pt]
Decision rule & jointly, every 3~min & once per segment\textsuperscript{a} & once per segment 85.56\% of frames
  correct on Day~3 (night 46.5\%); every 3~min, no silent error \\
Window length & 3~min & 5~min\textsuperscript{a} & crops labelled 95.3 / 96.8 vs 77.1 / 80.5\%; no silent error at
  either length (Fig.~\ref{fig:ablation}f) \\
\bottomrule
\end{tabular}
\begin{tablenotes}\scriptsize
\item[a] On tracks of an earlier tracker version (Section~\ref{sec:ablationdesign}).
\item[b] The colour filter, the last step to the final system, gives 99.97 / 99.88\% (Table~\ref{tab:identity}).
\item[c] The version with anchors also differs in two further settings (even sampling of the temporal pool; start
without seed segments) that were not compared on their own on the final tracks
(Sections~\suppref{sec:s_abl_anchor} and~\suppref{sec:s_abl_final}). Day~3 is the first day processed, so its gain from
the rebuilt to the accumulated pool cannot come from an earlier day; it reflects settings that differ within the day,
such as how far back the pool reaches (3~h against 36~h; Section~\suppref{sec:s_abl_week}).
\end{tablenotes}
\end{threeparttable}
\end{table}

\subsubsection{The pool mattered most}

On identical final tracks, the accuracy of labelled calf-time rose from 90.66\% and 91.56\% with a temporal pool
rebuilt each morning to 99.97\% and 99.90\% with a pool accumulated across days and blended with the frozen anchors
(Fig.~\ref{fig:ablation}d). The anchors corrected the first night of the week, when the temporal pool was still
young: night accuracy on Day~3 rose from 74.52\% to 100\%. A pool fed only with the matcher's own decisions lost
accuracy, most at night (Table~\ref{tab:ablation}).

\subsubsection{Individual exemplars beat hourly averages}

With the same three-part features, matching against individual exemplars identified 6.16 \pp\ more query windows than
matching against hourly averages (95\% CI 3.73--8.77; Fig.~\ref{fig:ablation}c). Against the whole-crop hourly
averages proposed in our earlier work \citep{yang2026lightweight}, the exemplars were level on query windows but
resolved all 19 tracker breaks against 17.

\subsubsection{Re-deciding jointly made errors visible}

On tracks of an earlier tracker version, one decision per segment labelled 85.56\% of frames correctly on Day~3 but
only 46.5\% at night, where a single low-margin decision swapped two calves from 21:00 onwards. Re-deciding jointly
every 3~min on the same tracks left no silent error on either validation day (Table~\ref{tab:ablation}).

\subsubsection{The remaining choices}

No simpler cue could replace the embedding: colour histograms failed at night and last-seen position by day
(Fig.~\ref{fig:ablation}a). The remaining choices were not settled by accuracy. Three body parts matched whole crops
within sampling error and were kept for their larger mean decision margin (Fig.~\ref{fig:ablation}b). On tracks of an
earlier tracker version, every labelled
crop was correct at every anchor weight, so $w = 0.6$ was chosen for the smallest share of crops flagged for review
(Fig.~\ref{fig:ablation}e). In a separate comparison on tracks of the same tracker version,
windows of 3~min labelled more crops than 5-min windows, with no silent error at either
length and mixed accuracy among the labelled crops (Fig.~\ref{fig:ablation}f).

\subsection{Embedding backbone}\label{sec:res_backbone}

\begin{figure}[htbp]
\centering
\includegraphics{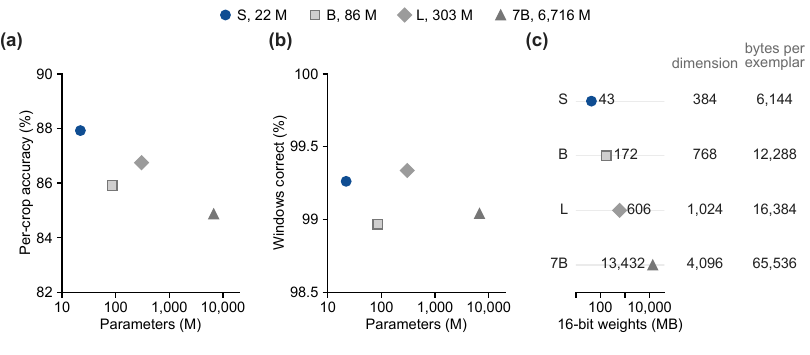}
\caption{Embedding backbone on the validation days: DINOv3 \vitS\ (S), \vitB\ (B), \vitL\ (L) and \vitG\ (7B),
three-part embedding. (a) Accuracy of single crops against parameters (log scale). (b) Accuracy of 5-min windows
against a correctly labelled pool. (c) 16-bit weights (MB, log scale), embedding dimension and bytes per stored
exemplar.}
\label{fig:backbone}
\end{figure}

Replacing DINOv3 \vitS\ by \vitB, \vitL\ or \vitG, on the same crops and with the same three-part embedding, did not
improve identification on the validation days (Fig.~\ref{fig:backbone}). Per crop, the smallest model was the most
accurate, 87.92\% against 84.87--86.75\% for the larger models. Matched in 5-min windows against a correctly labelled
pool, all four reached 98.97--99.34\% (\vitS\ 99.26\%), and no per-day difference from \vitS\ excluded zero
(Table~\suppref{tab:s_bb_day}). The small model has 305 times fewer parameters than \vitG\
(22 against 6,716 million), and its embeddings are about a tenth the size (384 against 4,096 dimensions).

\subsection{Test days: expert review and overnight stops}\label{sec:res_test}\label{sec:res_nights}

The layer also performed well on the test days. A calf carried a wrong label for more than a minute only twice, both
times flagged for review (amber in Fig.~\ref{fig:week}), and no exchange of labels between two calves was found; the
two exchanges that the veterinarian's Day~5 notes implied as written did not hold when we re-examined the video
(Section~\suppref{sec:s_test24_scores}). At the feeder on Day~5 a tracker mask hopped to a neighbouring calf, and a
later joint decision gave the whole segment that neighbour's label (Section~\suppref{sec:s_test24_episodes}); other
wrong labels that day were brief, 1.1~\calfmin{} in all. Every first label was correct after five of the six overnight
stops, four of the five in the test week (for three of these the review is the only evidence); the exception was
Day~9, when the Half-and-half calf was labelled White for 20~min until the layer split the run and relabelled the rest
(Section~\suppref{sec:s_review_dawn}).

The price of the layer's caution was unlabelled time, mostly at dusk and night (Table~\suppref{tab:s_shares}).
The longest stretch, almost 3~h on the evening of Day~5, followed a contest over the Black calf's identity
(Section~\suppref{sec:s_review_q24}).

\subsection{Tracking front end and cost}\label{sec:res_frontend}\label{sec:res_cost}

In a replay of 854 detector calls on the validation days, the detector missed 27 of the 3,006 calves with a reference
identity. On the test days, mask refinement cut fragment time from 24.56 to 3.90 track-hours, although on the
validation days it had failed several acceptance criteria fixed beforehand, and over the week the colour filter hid
one segment, a person on Day~4 (Sections~\suppref{sec:s_detector}--\suppref{sec:s_noncalf}). Tracking the week on one
A10 GPU ran at 3.76~fps against the 5~fps analysed, or 1.33 GPU-hours per hour of video, within 2.45~GiB of GPU memory;
the re-identification layer ran offline on a CPU. The one-time human input was the veterinarian's check of the two training
days, 37.96~min of video at 50$\times$, and the blind naming of the calves (Table~\suppref{tab:s_cost} lists all costs).

\FloatBarrier
\section{Discussion}\label{sec:discussion}

\subsection{What makes the re-identification resilient}\label{sec:disc_why}

The ablations on the validation days (Sections~\ref{sec:res_ablation} and~\ref{sec:res_backbone}) and the history of
our tracker leave four lessons.

The first is that what the pool holds matters more than the model that embeds it. The largest gain in the accuracy of
labelled calf-time came from accumulating the temporal pool and blending in the frozen anchors. The blend needs
both pools: anchors alone were weak at night (Table~\suppref{tab:s_anchordiag}), and a self-fed pool alone lost
accuracy (Section~\ref{sec:res_ablation}).

The second is that individual exemplars keep evidence that an average loses. With the same features, matching against
a calf's most similar exemplars identified more query windows than matching against averaged prototypes
\citep{snell2017prototypical}, so a pool should store a calf's varied appearances rather than a summary of them.

The third is that aggregating evidence over windows, not the embedding of one crop, makes the labels dependable. Per-crop
errors behaved as if largely unsystematic and cancelled when aggregated over a window (Fig.~\ref{fig:backbone}), as in
re-identification over tracklets and track fragments \citep{zheng2016mars,romeroferrero2019idtracker}. This is why,
against a correctly labelled pool, neither model capacity nor the body split changed the accuracy of windows
measurably, and why our accuracies of labelled calf-time, produced by
aggregation and abstention, are not comparable with per-image identification, which reaches 93.8--96\% among 46--90
Holstein-Friesian cows \citep{andrew2021visual,yu2025holstein}.

The fourth is that appearance must not steer the tracker. The first version of our tracker, which let the appearance
pool re-assign its tracks, permuted tracks that it had been following correctly
(Section~\suppref{sec:s_hist_reanchor}). Naming segments afterwards avoids this but leaves the layer weakest inside a
segment: when a mask hops to a neighbour without a break, part of the segment can be named wrongly, as at the feeder
on Day~5.

\subsection{Implications for longitudinal records}\label{sec:disc_management}

The longer-term implication is that this work provides a consistent, chronological visual history of each animal in
the pen. By longitudinal analysis we mean following the same animal through repeated observations over time, such as
its daily feeding, lying, activity and play, and relating changes in them to its health and production. Each history
is a dated series of the animal's images, from which the system already computes embeddings. These embeddings can be
used to do cross-modality analysis if aligned with other data records, such as the farm's milking records, body
condition scores and sensor records \citep{rutten2013invited,truman2022body}. For example, we could match the visual
embeddings with lameness annotations to train a model that predicts lameness early \citep{siachos2024automated}. Or
they can be matched with milk yield and be used to predict the lactation curve. Such analyses could bring early,
individual care to group-housed animals. These applications are yet to be tested, but this work could serve as a first
step to build a strong foundation for future work.

\subsection{Limitations}\label{sec:limitations}

The evidence comes from one pen of four calves of one coat type, one camera, one farm and one week; the frozen pool
was tested only up to 216~h after the last training frame, and several constants of the layer were never varied
(Table~\suppref{tab:s_constants}), so the operating point may need re-validation in a new pen.

The evaluation itself relies on one veterinarian reviewing a system's overlay video, blind only when naming the
calves. Except on Day~5 (Section~\suppref{sec:s_test24}), the test-week review counts errors, not calf-minutes, and may
miss wrong labels. The identity scores carry no confidence intervals. A software error of unmeasured effect made the
seven-day pass that labelled the test days treat far more windows as disturbed than the two-day pass behind the
validation scores (Section~\suppref{sec:s_identity_prov}).

Two limits are practical. The first is scale: on a large farm, such as one of more than 2,000 cows, the difficulty is
capturing the video. The frozen pool need not be the obstacle, because every cow eventually enters the calving pen,
where a pool could be built for each animal (Section~\ref{sec:nextsteps}). But one overhead camera sees one pen, so
following a herd needs either many cameras whose footage is combined \citep{yamamoto2025entire} or a drone flown over
the barns at set intervals (identification from a drone was shown for 17 heifers at pasture by
\citealp{andrew2019aerial}), and the joint assignment needs a current roster of the animals in
view (Section~\suppref{sec:s_scaling}). The second is verification: the
frozen pool rests on one expert check of two training days and one blind naming of the calves, and a large farm needs
a cheaper route.

\subsection{Next steps: building the exemplar pool on a working farm}\label{sec:nextsteps}

\begin{figure}[htbp]
\centering
\includegraphics{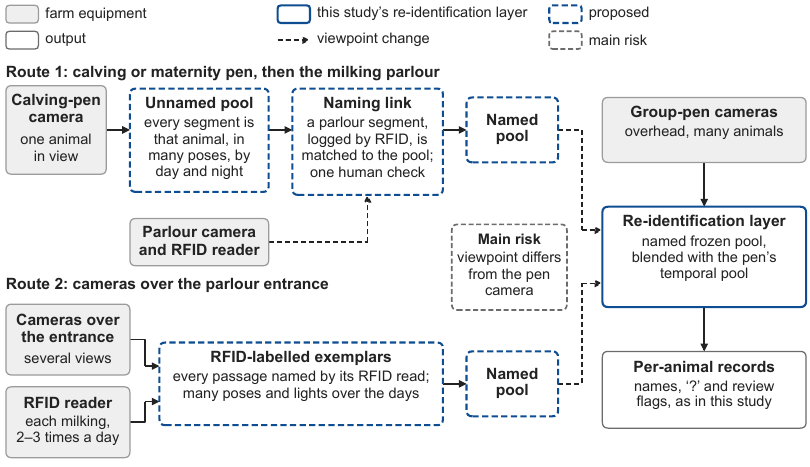}
\caption{Two routes to a frozen exemplar pool on a commercial farm. Route~1: a camera over a single-animal
calving pen builds an unnamed pool, named when the parlour's radio-frequency identification (RFID) reader logs the cow
and a person confirms the match. Route~2: cameras over the parlour entrance collect RFID-labelled exemplars at every
milking.}
\label{fig:nextsteps}
\end{figure}

Scale and verification lead to one question: how to found and name a frozen pool for every animal on a commercial farm
without a veterinarian watching video. We see two routes (Fig.~\ref{fig:nextsteps}).

The first route starts in pens that hold one animal, such as the maternity pens in which cows calve
\citep{rorvang2018prepartum,proudfoot2019maternal} and the individual pens of milk-fed calves
\citep{costa2016invited}. There every segment is that animal, so the tracker can harvest exemplars without identity
labelling, and the pool is named later, when an RFID reader at the parlour \citep{trevarthen2008rfid} or, for calves, at
an automatic milk feeder \citep{svensson2007identification} logs the animal and a person confirms the match once. The second
route places cameras over the parlour entrance and labels every passage by RFID, so the pool gains exemplars recorded
close in time to their use. Its risk is incomplete capture: with a camera and an RFID antenna in the alley after
milking, a video could be merged with the cow's identity for only 79.4\% of the cows that the antenna
identified \citep{vanhertem2018implementation}.

Both routes share a larger risk: the pool is recorded by one camera and used with another, so a transferred pool will probably need the target camera's temporal pool, review flags and abstention. A
wrong link between an RFID read and a segment would mislabel a pool for its whole life, which is why both routes keep
one human check per animal at that link. Testing these routes on a working farm, in pens of more than four animals, is
the next step.

\section{Conclusions}\label{sec:conclusions}

We provide an offline, lightweight re-identification layer that kept the identities of four group-housed dairy calves
over a week of overhead farm videos. On the two validation days, which were also used for tuning, 99.97\% and 99.88\%
of labelled calf-time was correct. In the expert review of the five test days, no exchange of two calves' labels was
found, and both wrong labels that lasted more than a minute were flagged for review. Extending the layer to a whole
herd would build a consistent, chronological visual history of each animal in the herd, which could be used for
further analysis against other records, such as disease records, milk yield and sensor records, to predict lameness,
diseases and even milk yield. These potential uses are yet to be tested, but this marks a first step in the effort to
build visual histories for precision farm management.

\providecommand{\FloatBarrier}{}
\FloatBarrier

\section*{CRediT authorship contribution statement}
\textbf{Haiyu Yang:} Conceptualization, Methodology, Software, Formal analysis, Investigation, Data curation,
Validation, Visualization, Writing -- original draft, Writing -- review \& editing.
\textbf{Sumit Sharma:} Investigation, Data curation, Validation, Writing -- review \& editing.
\textbf{Enhong Liu:} Investigation.
\textbf{Miel Hostens:} Conceptualization, Supervision, Writing -- review \& editing.

\section*{Declaration of competing interest}
The authors declare that they have no known competing financial interests or personal relationships that could have
appeared to influence the work reported in this paper.

\section*{Funding}
This research did not receive any specific grant from funding agencies in the public, commercial, or not-for-profit
sectors.

\section*{Data availability}
\begingroup\sloppy
The video is recording FarmA\_R1 of a public dataset released under the CC0~1.0 licence \citep{yang2026calfplay}, whose
dataset card describes the farms and recordings and how people in the footage were mosaicked.
\par
The refined per-frame calf masks of Days~3--9 (22--28 April 2024) with the final system's identity labels for those
seven days (Section~\suppref{sec:s_identity_prov}), the identity-verified masks of the training days and the reference identity chains of the
validation days are available at
\url{https://huggingface.co/datasets/Sonam5/Calf-Identity-Tracking-Masks} under the SAM License
\citep{yang2026calfmasks}, together with one overlay video per day (Supplementary Videos S1--S7).
\par
The calf tracker backbone and the calf detector are available at
\url{https://huggingface.co/Sonam5/Calf-Identity-Tracking-Weights} under the SAM License \citep{yang2026calfweights}, and
the pipeline code, from frame decoding to the re-identification layer, the colour filter, mask refinement and the overlay videos,
at \url{https://github.com/Sonam525/Re-id-for-tracking} under the MIT licence \citep{yang2026reidcode}. The distillation
code is available at \url{https://github.com/Sonam525/FarmSAM} \citep{yang2026lightweight}, and the same two calf
checkpoints also at \url{https://huggingface.co/Sonam5/FarmSAM}. SAM~3 and the DINOv3 weights are available from their
developers' Hugging Face repositories after acceptance of the SAM License and the DINOv3 License, respectively; RF-DETR is
distributed under the Apache License~2.0.
\par\endgroup

\section*{Ethics statement}
No animal was handled, restrained or exposed to any procedure or intervention for the recording or for this study. The
video comes from an observational study, covering the whole dataset, that was approved by the Animal Welfare Body of
Utrecht University (approval 10818-2024-02; \citealp{yang2026calfdescriptor}). Recording was non-invasive, and the farm
owners consented to recording and to public release of the data \citep{yang2026calfplay}. Farm staff appear in the
footage during routine work. An effort was made to mosaic every person in the frames and videos shown with this article
and its Supplementary Material, but this cannot be guaranteed.

\section*{Acknowledgements}
This work uses SAM~3 (Meta Platforms, Inc.)\ under the SAM License and DINOv3 (Meta Platforms, Inc.)\ under the DINOv3
License.

\section*{Declaration of generative AI and AI-assisted technologies in the manuscript preparation process}
During the preparation of this work the authors used Claude (Anthropic) in Claude Code to draft and edit text, write
figure and checking scripts, and cross-check numbers and references. After using this tool/service, the authors reviewed
and edited the content as needed and take full responsibility for the content of the published article.

\bibliographystyle{elsarticle-harv}
\bibliography{references}

\end{document}


\begin{frontmatter}
\title{Supplementary Material for:\\ A re-identification layer for long-term camera tracking of group-housed farm animals: towards longitudinal analysis%
}
\author{Haiyu Yang\corref{cor1}}
\ead{hy625@cornell.edu}
\author{Sumit Sharma}
\author{Enhong Liu}
\author{Miel Hostens}
\cortext[cor1]{Corresponding author.}
\affiliation{organization={College of Agriculture and Life Sciences, Cornell University},
  city={Ithaca}, statesep={}, state={NY}, postcode={14853}, country={USA}}
\end{frontmatter}

\tableofcontents
\clearpage

\section{Recording inventory}\label{sec:s_inventory}

Values that survive only in the project log written during the work, whose result files were not retained, are marked
`(project log)' in Sections~\ref{sec:s_inventory}--\ref{sec:s_anchors} and~\ref{sec:s_test24}--\ref{sec:s_scaling}, and
with a dagger (\dag) in Sections~\ref{sec:s_ablation}--\ref{sec:s_history}.

\subsection{Video and decoding}

The video is one fixed overhead camera over the calves' pen, published as recording FarmA\_R1 of the Calf Play Behavior
Dataset \citep{yang2026calfplay}; every clip used here is a file \texttt{videos/\allowbreak FarmA\_R1/\allowbreak <date>/\allowbreak FarmA\_R1\_ch01...mp4}
of that dataset. Clips are 2304\,$\times$\,1296 pixels at about 25 frames per second (fps) and last about 42~min on
Days 1--2 and about 34~min from Day 3 onwards. We decoded every fifth frame (5~fps) and stored it as a JPEG image at
quality 90; tracking, crops and scoring all work on these frames. The clock time of a frame is the clip's start time from
its file name plus the frame index divided by the clip's native frame rate.

Table~\ref{tab:s_inventory} lists every day and is the key between the day numbers used throughout the paper and the
calendar dates. The 264 clips of the camera in the study period hold nine days; one clip is truncated at source
(note~a), so 263 clips were decoded, giving 2,732,846 frames (151.82~h). The week, Days 3--9, holds 2,159,944 frames
(120.00~h). Farm staff appear in the pen or the feed alley on most days (Ethics statement of the main article; how the
supplementary videos hide them is stated with the videos at the end of this Supplementary Material).

\begin{table}[htbp]
\centering
\begin{threeparttable}
\caption{Recording inventory per day, with the day numbers used in the paper. Hours are decoded frames at 5 fps $\div$
18,000; a split total can differ by 0.01~h from the sum of its rounded days. Dates are in 2024; times are local clock
times. The reference
identities of each day are listed in Table~\ref{tab:s_tiers} and the use of each split in Table~\ref{tab:s_splituse}.}
\label{tab:s_inventory}
\footnotesize
\setlength{\tabcolsep}{3pt}
\begin{tabular}{@{}lllrrllrr@{}}
\toprule
Day & Date & Split & Clips\tnote{a} & Frames & First frame & Last frame\tnote{b} & Hours & Stop (h)\tnote{c} \\
\midrule
1 & 18 April & Training   & 20 & 248,087 & 09:27:31 & 23:55:46 & 13.78 & 6.05 \\
2 & 19 April & Training   & 26 & 324,815 & 05:58:35 & 24:00    & 18.05 & 60.75 \\
3 & 22 April & Validation & 20 & 202,630 & 12:45:16 & 24:00    & 11.26 & 5.74 \\
4 & 23 April & Validation & 33 & 329,093 & 05:44:28 & 24:00    & 18.28 & 5.81 \\
5 & 24 April & Test       & 33 & 327,854 & 05:48:42 & 24:00    & 18.21 & 5.74 \\
6 & 25 April & Test       & 32 & 318,619 & 05:44:28 & 24:00    & 17.70 & 5.74 \\
7 & 26 April & Test       & 32 & 318,939 & 05:44:28 & 24:00    & 17.72 & 5.76 \\
8 & 27 April & Test       & 33 & 331,886 & 05:45:52 & 24:00    & 18.44 & 5.67 \\
9 & 28 April & Test       & 34 & 330,923 & 05:40:04 & 24:00    & 18.38 & -- \\
\midrule
\multicolumn{3}{@{}l}{Training (Days 1--2)}   &  46 &   572,902 & & &  31.83 & \\
\multicolumn{3}{@{}l}{Validation (Days 3--4)} &  53 &   531,723 & & &  29.54 & \\
\multicolumn{3}{@{}l}{Test (Days 5--9)}       & 164 & 1,628,221 & & &  90.46 & \\
\multicolumn{3}{@{}l}{The week (Days 3--9)}   & 217 & 2,159,944 & & & 120.00 & \\
\multicolumn{3}{@{}l}{All days}               & 263 & 2,732,846 & & & 151.82 & \\
\bottomrule
\end{tabular}
\begin{tablenotes}\footnotesize
\item[a] Decoded clips. Day 1 excludes one clip, 11:33:01--12:15:06, which is truncated at source and absent from the
parent dataset.
\item[b] From Day 2 onwards the last frame of each day falls within 2~s of midnight (23:59:59.7 to 00:00:01.6 of the
next day), shown as 24:00.
\item[c] Recording stop from the day's last frame to the next day's first frame. Nothing was recorded on 20 and 21 April, between
Day~2 and Day~3: the last training frame precedes the first validation frame by 60.75~h and the first test frame by
101.81~h.
\item[] Intra-day gaps: Day 1 11:33:01--12:15:06 (42.1~min, the truncated clip); Day 6 11:49:29--12:23:17 (33.8~min);
Day 7 16:55:51--17:29:38 (33.8~min). Overlapping clips, whose frames are counted twice: Day 5 5~s at 16:23:50;
Day 8 10.75~min (06:04:14--06:14:59); Day 9 71~s from 05:41:38 (12.0~min in all, so the 120.00~h of Days 3--9
include 0.20~h of video decoded twice).
\end{tablenotes}
\end{threeparttable}
\end{table}

\subsection{Time base: why hours come from frames, not clip names}

Clip file names give each clip's start and end in local clock time. From Day 3 onwards the last clip of every day is
named as if it lasted 8.5--8.6~min, but it holds 14.9--33.2~min of frames and runs to within one second of midnight;
for example, the last Day 3 clip is named 23:29:38--23:38:14, yet its 9,119 decoded frames run to 00:00:00.7. On
Days 1--2 names and frames agree to within 3~s. Clip names would therefore shorten each day from Day 3 by
6--25~min and lengthen the overnight recording stops to 5.85--6.10~h. We time every frame from its clip's start and
its frame index, count hours as decoded frames $\div$ 18,000 and measure each stop from the last frame of one day to
the first frame of the next; this gives the 5.67--5.81~h stops of Days 3--9 (Table~\ref{tab:s_inventory}). The
60.75~h and 101.81~h separations between the training days and the first validation and test frames depend only on the
last training frame, which agrees with its clip name to within 3~s, and on clip start times, so they are unaffected. The parent dataset notes that the camera's burned-in clock and
the file times can differ by a few seconds; every time in this paper is on the file-and-frame basis described here.

\section{Reference identities and the use of each split}\label{sec:s_reference}

A reference identity names the calf under a tracked mask. Every tier concerns identity only: no day has a pixel-level
mask reference. Table~\ref{tab:s_tiers} summarises the tiers; the subsections give the details. Two vocabularies occur.
The training days are labelled by coat (Black, White, Half-and-half, Two-dots); the week (Days 3--9) is labelled by the
four indices of the Day 3 tracks (0, Half-and-half; 1, White; 2, Two-dots; 3, Black), and the coat key links the two
(Section~\ref{sec:s_anchors_pi}).

\begin{table}[htbp]
\centering
\begin{threeparttable}
\caption{Tiers of reference identities. Track-hours count the time a reference segment is present; calf-hours and
calf-minutes count identity-trusted time of one calf.}
\label{tab:s_tiers}
\footnotesize
\setlength{\tabcolsep}{4pt}
\begin{tabular}{@{}Q{2.1cm}Q{2.5cm}Q{5.6cm}Q{2.6cm}@{}}
\toprule
Tier (days) & Masks it names & How the identities were made & Size \\
\midrule
Training days (Days 1--2) & Tracks of the original SAM~3 model \citep{carion2025sam3} & The system's labels drawn as
50$\times$ overlay video; a veterinarian judged identity correct throughout and listed 20 mask faults & 119.24 verified
calf-h (50.76 + 68.48) \\
Coat key (Day 3 crops) & Verified Day 3 tracks & An automatic match of the training-day anchors to the Day 3 tracks, recorded before
the naming, then the veterinarian's blind naming of four unlabelled rows of stills; acceptance rule fixed in advance & One
permutation; 1,000 of 1,000 bootstrap resamples agree \\
Validation chain, Day 3 & Earlier tracker, 27 segments & An earlier re-identification layer's segment labels; the full-day
overlay video reviewed end to end by the veterinarian; two segments relabelled & 20 segments labelled (44.13 track-h); 7
unlabelled (0.33 track-h) \\
Validation chain, Day 4 & Earlier tracker, 136 segments & The earlier layer's labels, none flagged; the full-day overlay
video reviewed end to end by the veterinarian & 59 segments labelled (70.88 track-h); 77 unlabelled (0.65 track-h) \\
Overnight join Days 3$\to$4 & -- & The calves' identities at the start of Day 4 checked against the end of Day 3 &
4 of 4 \\
Interval notes as written (Day 5) & Previous pipeline's tracks & Notes written while watching the previous pipeline's overlay
video: eight intervals, 05:48:52--22:49:00, each mapping every displayed label to a calf & 3,825.50 trusted calf-min \\
Revised reference (Day 5) & Previous pipeline's tracks & The notes with two change points corrected
(Section~\ref{sec:s_test24}) & Seven intervals; 3,843.23 trusted calf-min \\
Expert review (Days 6--9) & Final system, refined masks & End-to-end review of the final system's 50$\times$ overlay
video, with the automatic list of candidate events sealed; free-text observations & 52 observations; no minute score \\
\bottomrule
\end{tabular}
\begin{tablenotes}\footnotesize
\item[] Except for the coat key, every tier was made by reviewing a system's own overlay video. Section~\ref{sec:s_trackers}
describes the earlier tracker and the previous pipeline (that tracker with an earlier re-identification layer).
The validation chains are the reference versions used for the validation scores (`Versions' below). Fig.~\mainref{fig:design}
of the main text summarises both test-day tiers as the veterinarian's review of video at 50$\times$.
\end{tablenotes}
\end{threeparttable}
\end{table}

\subsection{Training days}

The training days were tracked with the original SAM~3 model in 15 stretches (one of them with the distilled student;
Section~\ref{sec:s_anchors_build}). The system's identity labels, joined across the boundaries between stretches, were
drawn on the masks in four colours and rendered as one overlay video per
day (640\,$\times$\,360 pixels at 25 fps, one frame per 2~s of recording, i.e.\ 50$\times$; 988.64~s for Day 1 and
1,289.16~s for Day 2, 37.96~min in all). A veterinarian watched both videos and judged that identity was correct and consistent on both days,
including across the 42-min gap left by the truncated clip on Day 1 and across the overnight join into Day 2.
Every issue listed was a mask fault, not an identity error: on Day 1 four merges, one merge followed by a split, one
missing mask and one stretch judged not usable (23:27--23:55); on Day 2 seven merges, one merge followed by a split,
four missing masks and one partial mask. The notes give positions in the overlay video; we transcribed them to clock
time through the video's frame map, which agreed with the clock stamp printed in each of the 56,945 overlay frames.
Each fault was excluded with a margin of 90~s on either side, extended where the stored masks showed the same
fault for longer; this removed 3.22 and 2.45 calf-hours and left 50.76 and 68.48 verified calf-hours (119.24 in total).
The anchor pool was cut from this verified time only (Section~\ref{sec:s_anchors}).

\subsection{Coat key: linking training labels to the week's labels}

The training days carry the veterinarian's coat names, whereas the week's labels are indices of the Day 3 tracks. The
link between the two had to come from a source independent of the appearance matcher, or the matcher would define the
labels it is scored against. The veterinarian therefore named the four calves blind on a sheet of Day 3 stills (per
calf four daylight, one dusk and one infrared still, the last two contrast-stretched; Fig.~\mainref{fig:calves} shows
four of the six stills of each calf),
and a rule fixed beforehand accepted the link only if this naming equalled an automatic match recorded before it.
Section~\ref{sec:s_anchors_pi} gives the three steps and their result.

\subsection{Validation days}

Table~\ref{tab:s_tiers} gives the segment counts of both chains. On Day 3 the two relabelled segments removed one swap
of two calves after their exchange at about 21:00, and five of the seven unlabelled segments are shorter than 60~s. On
Day 4 the earlier layer raised no review flag; the 77 unlabelled segments are mostly sub-minute fragments, 66 of them
shorter than 60~s, many in the last half hour of the day, which is scored separately (Section~\ref{sec:s_scoring}).

\paragraph{Versions} A second chain exists on tracks of the original SAM~3 model for all of Day 3 and for Day 4
from 18:02 onwards. The validation scores reported in the paper use the chains on the earlier tracker described above;
the original-model tracks are used only to fill frames in which the earlier tracker had lost a calf (on Day 3 with
their own verified identities, on Day 4 with identities carried over by mask overlap). No identity score of the final system was
computed on the original-model chains; the matcher study of Section~\ref{sec:s_abl_matcher} was scored on the
Day 3 chain of the original model's tracks.

\subsection{Day 5: interval notes}

The veterinarian wrote the notes while watching the previous pipeline's overlay video of Day 5 (positions 0:00 to
20:51), weeks before the final system existed. Each of eight intervals between 05:48:52 and 22:49:00 states, for every
label drawn in the video, which calf it was on, or that it was on none. We transcribed the video positions to clock time
and turned each label of the previous pipeline into the calf the notes give for it at that time. The coat descriptions
in the notes (about half white; mostly white; two white spots; all black with one white spot) match the coat key, and
we confirmed them on the overlay video at three times of day. The last stretch, 22:49--24:00, is excluded because the
notes are ambiguous there. In the main text Day 5 is reported by its events, like Days 6--9; its minute-level
scores against these notes, as written and as revised, are given with the revision itself in
Section~\ref{sec:s_test24}.

\subsection{Days 6--9: expert review}

These days have no reference chain; Section~\ref{sec:s_review} describes the veterinarian's end-to-end review of the
final system's overlay videos and its findings. The review records events in free text, and how many wrong labels a
review at 50$\times$ misses was not measured, so it yields an error audit, not a minute score.

\subsection{Who did what}

The veterinarian, a co-author, made the identity judgements of Table~\ref{tab:s_tiers}, except the check of the
overnight join of Days 3$\to$4 and the two corrections of the revised reference, which the first author made.
The first author built the overlay videos and transcribed
every note from video time to clock time. The first author also watched the final system's output of Days 3--9; these
watches form a separate tier that never entered any reference.

\subsection{What each split informed}\label{sec:s_splituse}

Table~\ref{tab:s_splituse} lists what touched each split and, for every design choice that Day 5 also touched, the
evidence from the validation days alone; Section~\mainref{sec:partition} gives the role of each split.
Before the split was fixed,
Day 5 was scored during development: in a study of pool feedback (Section~\ref{sec:s_abl_loop}), which set no constant
but gave the layer its form, and in five comparisons (second block of the table). In each, the validation days support
the choice on their own, with two qualifications. For window length the validation support is weaker than the record of
the decision: on the validation days 1-min windows gave no consistent gain in coverage over 3-min windows (77--94\%
against 86--87\% in a separate run, project log), which suffices to keep 3~min, but the decision at the time also rested on
the larger number of
silent errors at 1~min on Day 5 (1,230 against 274, project log). For the backbone, one pooled result does not hold on
the validation days alone: with a self-fed pool \vitG\ fell below \vitS\ on Day 3 but scored above it on Day 4, so the
pooled difference of Table~\ref{tab:s_bb_paired} is carried by Day 5. The final configuration (the anchor weight and
the colour filter) was fixed on the validation days before it was first scored on Day 5, and no setting was changed
afterwards. No reference identity or expert review of Days 6--9 informed any choice; the system's output on those days,
read without any reference, entered the development studies in the last block of the table.

\clearpage%
{\footnotesize
\setlength{\tabcolsep}{4pt}
\setlength{\LTcapwidth}{\textwidth}
\begin{longtable}{@{}Q{3.0cm}Q{1.4cm}Q{2.5cm}Q{3.45cm}Q{2.2cm}@{}}
\caption{What touched each split, and the evidence from the validation days alone for each design choice that Day 5
also touched.}\label{tab:s_splituse}\\
\toprule
Item & Days used & What it decided & Evidence from Days 3--4 alone & Day 5 \\
\midrule
\endfirsthead
\multicolumn{5}{@{}l}{\emph{Table~\ref{tab:s_splituse}, continued}} \\
\toprule
Item & Days used & What it decided & Evidence from Days 3--4 alone & Day 5 \\
\midrule
\endhead
\bottomrule
\endlastfoot
\multicolumn{5}{@{}l}{\emph{Training and validation days only}} \\
Front-end training and thresholds\textsuperscript{a} & Days 1--2 & every front-end constant except two position-link
thresholds & -- & not used \\
Anchor pool & Days 1--2 & frozen exemplars (Section~\ref{sec:s_anchors}) & -- & not used \\
Matcher, parts, exemplars per score, closed-pen rules, anchor weight, re-linking on or off & Days 3--4 & each compared
setting (Sections~\ref{sec:s_abl_matcher}, \ref{sec:s_abl_rules}, \ref{sec:s_abl_reopen}, \ref{sec:s_abl_anchor}) &
the comparisons themselves & not used\textsuperscript{b} \\
Front-end checks\textsuperscript{c} & Days 3--4 & position-link thresholds 0.60 and 0.10, set on Day 4
(Table~\ref{tab:s_trackerrules}); nothing else tuned & -- & not used \\
Coat key & Day 3 & link of training to week labels & -- & independent test \\
Final configuration (anchor weight, colour filter) & Days 3--4 & fixed before its first Day 5 score & -- & scored once,
afterwards; nothing changed \\
\midrule
\multicolumn{5}{@{}l}{\emph{Development uses of the Day 5 reference, before the split was fixed}} \\*
Study of pool feedback (Section~\ref{sec:s_abl_loop}) & Day 5 & no constant; the layer's form (periodic windows, pool
not fed in disturbed periods, external reference) & correct vs self-fed pool, same protocol, \vitS: 99.26 vs 92.00\% of
5-min windows (Tables~\ref{tab:s_bb_day}, \ref{tab:s_bb_self}); anchors on identical final tracks 94.87 $\to$ 99.97\%
(Day 3, Table~\ref{tab:s_finaltracks}) & only source of the pool-restriction and same-day-anchor results \\
Decide once per segment vs periodic (Section~\ref{sec:s_abl_periodic}) & Days 3, 5 & periodic layer & Day 3: once per
segment 85.56\% of frames, night 46.5\%; periodic: no silent error on either day, every unflagged crop correct & agreed
(silent errors 454\textsuperscript{d} $\to$ 102) \\
Window length, 1 vs 3~min (Section~\ref{sec:s_abl_cadence}) & Days 3--5 & 3~min & 3 vs 5~min: coverage 95.3 / 96.8
vs 77.1 / 80.5\%; 1~min: no consistent coverage gain (a separate run)\textsuperscript{d} & more silent errors at
1~min\textsuperscript{d}; part of the decision \\
Crop density, 15 vs 60~s (Section~\ref{sec:s_abl_density}) & Days 3--5 & 15~s & wrong track time 168.6 vs 351.6~min,
no silent error\textsuperscript{d} & agreed\textsuperscript{d} \\
Pool rebuilt per day vs accumulated over the week (Section~\ref{sec:s_abl_week}) & Days 3--9 & week pool & identical
final tracks: 90.66 / 91.56 $\to$ 94.87 / 99.90\%; silent wrong 121.37 / 139.03 $\to$ 0.83 / 4.21 calf-min
(Table~\ref{tab:s_finaltracks}) & agreed\textsuperscript{d} \\
Backbone (Section~\ref{sec:s_backbone}) & Days 3--5, pooled & no change; \vitS\ kept & per crop 87.92\% (\vitS) vs
84.87--86.75\%, \vitS\ ahead on each day (the interval against \vitL\ on Day 4 includes 0); correct-pool windows
98.97--99.34\%; self-fed:
\vitB\ lower on both days, \vitG\ lower on Day 3 and higher on Day 4 (Tables~\ref{tab:s_bb_day},
\ref{tab:s_bb_self}) & pooled; the \vitG\
self-fed difference rests on it \\
Week pass of the layer before anchors (Table~\ref{tab:s_negative}) & Days 3--9 & nothing; superseded & -- &
scored\textsuperscript{d} \\
Two rejected proposals: identity inside the tracker; tracking by day only (Section~\ref{sec:s_hist_other}) & Day 5 &
nothing & the first also rests on a design argument (an online decision cannot aggregate, use the future or abstain) &
notes consulted \\
\midrule
\multicolumn{5}{@{}l}{\emph{After the final configuration was scored on Day 5}} \\*
Bijection (one-to-one) rule & Day 5 & kept unchanged; a relaxation declined & -- & about 140 calf-min more
would have been labelled\textsuperscript{d} \\
Revised reference & Day 5 & two corrected change points & -- & reported beside the notes as written; the main
text's test-week account rests on it \\
\midrule
\multicolumn{5}{@{}l}{\emph{System output read without any reference}} \\*
Online re-anchoring measurement (Section~\ref{sec:s_hist_reanchor}) & Days 3--9 & appearance must not steer the tracker &
Days 3--4 windows: 93,814 of 197,213 frames (47.6\%) with a wrong slot label & output only \\
Linkability of reopened segments (Table~\ref{tab:s_reopen}) & Days 3--5 & re-linking off & no reopened segment
linkable at night (0 of 3, 0 of 5) & output only \\
Second detector for gaps (Table~\ref{tab:s_negative}) & Days 3--5 & not built & under-supply 1.0 and 3.0\% of
passes\textsuperscript{d} & output only \\
Memory profiling of the tracker & Day 5, four evening clips & frame-cache release; masks unchanged & -- & engineering
only \\
Per-day vs week table, overnight-stop diagnostic, pre-anchor pass vs decide-once layer (Tables~\ref{tab:s_weekpool},
\ref{tab:s_nightstops}, \ref{tab:s_negative}) & Days 3--9 & no constant & -- & output only \\
Identity pass at inference & Days 3--9 & temporal pool from the layer's own labels & -- & no reference read \\
\end{longtable}
\vspace{-0.5\baselineskip}
\begin{list}{}{\setlength{\leftmargin}{1em}\setlength{\labelwidth}{0.8em}\setlength{\labelsep}{0.2em}%
\setlength{\itemsep}{0pt}\setlength{\parsep}{0pt}\setlength{\topsep}{0pt}}
\item[\textsuperscript{a}] Tracker student, detector, area band, mask-refinement constants and colour-filter thresholds
(Sections~\ref{sec:s_frontend}--\ref{sec:s_noncalf}). An area band first computed on Days 3--4 was discarded before the
detector was trained, and the band was re-derived on Days 1--2.
\item[\textsuperscript{b}] Except the linkability count of reopened segments, listed below.
\item[\textsuperscript{c}] Detector replacement, colour filter, and a parameter-free refinement rule added after a trial
run on Day 3 (Day 4 is held out for it).
\item[\textsuperscript{d}] From the project log; the result file was not retained.
\end{list}
\par}

\section{Scoring rules}\label{sec:s_scoring}

\subsection{Matching system masks to reference masks}

Scoring runs per aligned frame (same clip and frame index; on Day 5 all 327,854 frames aligned). In each frame the
system's masks and the reference masks are paired by the Hungarian algorithm \citep{kuhn1955hungarian} on intersection
over the smaller mask (IoS), with intersection over union (IoU) breaking ties; a pair counts when IoS $\geq$ 0.60, and
the system mask then inherits the reference mask's calf. On Days 3--4 the reference masks are those of the earlier
tracker (filled from the original-model tracks where it had lost a calf; Section~\ref{sec:s_reference}). On Day 5
the matching has two steps: the final system's masks are matched to the previous pipeline's masks by the same rule, and
each previous-pipeline mask carries the calf that the notes give for its displayed label at that time.

\subsection{Classes and measures}

The classes and the accuracy of labelled calf-time are defined in Section~\mainref{sec:scoring} (Eq.~\mainref{eq:accuracy}).
Each calf-frame with a reference identity counts 0.2~s (one 5-fps frame). A wrong label counts as flagged when its run
carries a review flag of the re-identification layer or its window was contested (the flags are listed in
Section~\ref{sec:s_identity_window}), and as silent otherwise. Scores are in calf-time, not counts of crops, because a
count depends on how densely crops are sampled.

\subsection{Trusted time and exclusions}

A reference calf-frame is trusted when all of the following hold:
(i) its reference mask has non-zero area and belongs to a reference segment with an identity;
(ii) it lies outside the identity exclusions;
(iii) no merge of reference masks was resolved within $\pm$5~s;
(iv) it is not in the late stratum of Day 4 (below);
(v) on Day 5, the notes define the calf: the frame is more than 180~s from every interval boundary, before 22:49,
in an interval that maps the label to a calf, and in a previous-pipeline segment that carries a label.
Two further rules keep artefacts of the reference out of the score. An unlabelled reference mask smaller than a fixed
fraction of a typical calf (0.44 of the reference area in daylight, 0.43 in the dark; reference area 89,075~px on
Day 3, 91,200~px on Day 4 and 87,137~px, derived from the training days, on Day 5) is not an animal. These
areas only decide whether a reference mask is an animal and are never applied to system masks. A reference mask shared
by two non-overlapping system masks (a merge of two calves in the reference) names no identity for either.

The identity exclusions are Day 3 14:00:54--14:02:56 and 20:59:51--21:27:09, two known defects of the reference
chain (a merge, and the exchange around 21:00); Days 4 and 5 have none. Geometry-only exclusions (one track on Day 3
13:47--15:58; $\pm$30~s around seven known defects on Day 4) do not affect identity.

\paragraph{Late stratum of Day 4} The last half hour of Day 4, 23:30--24:00, is scored as a stratum of its own and
kept out of the day's main score. A disturbance that involved the whole pen from about 23:43 left the tracks without
masks at times, and the original-model reference lost one animal from 23:28:20 (project log). The stratum holds 86.07
trusted calf-minutes: 55.06 correct, 3.95 wrong, all flagged, 3.02 unlabelled and 24.05 uncovered, so that 93.31\% of
labelled time was correct (Table~\mainref{tab:identity}, note~b).

\subsection{Phases}\label{sec:s_phases}

Three phase definitions occur, all clock rules; the time at which the camera switched to infrared was not recorded, so
no phase is a measured lighting state.
\begin{description}
\item[A, the scorer's strata (validation days).] Night, clock hour $\geq$ 21 or $<$ 6; dusk, 20:00--21:00; day,
06:00--20:00; and a dawn stratum, 05:44--08:00, reported in addition and overlapping the others.
\item[B, disjoint phases (Day 5, Table~\ref{tab:s_test24} and Fig.~\ref{fig:s_test}).] Also used for the week's
shares (Table~\ref{tab:s_shares}). Dawn, from the day's first frame (05:48 on Day 5) to 08:00; day,
08:00--20:00; dusk, 20:00--21:00; night, 21:00--24:00. On Day 5 the reference ends at 22:49, so night covers
21:00--22:49 in practice.
\item[C, training-day verified time and detector data.] Night, hour $\geq$ 21 or $<$ 6; dawn, 06:00--08:00; dusk,
20:00--21:00; day, 08:00--20:00.
\end{description}

\subsection{Mask basis of the identity scores}

All identity scores of Days 3, 4 and 5 were computed on the final tracker's masks before mask refinement
(Section~\ref{sec:s_refine}). Refinement changes mask outlines, not segment labels, and we did not re-score identity on
the refined masks. The week's label shares (Fig.~\mainref{fig:week}) and the review videos of Days 6--9 use the
refined masks.

\section{Tracking front end in detail}\label{sec:s_frontend}

This section documents the parts of the system that produce the anonymous segments: the two distilled students, the
versions of the tracker, the final tracker's decision rules, the detector and the compute. The tracker has four
\emph{slots}, one per SAM~3 object; a slot carries a sequence of segments, and a segment never carries an identity.
The teacher is the original SAM~3 model with its own backbone.
Table~\ref{tab:s_trackerrules} gives the origin of every constant; none was fitted on the test days. The public code
holds the tracker in \texttt{code/Tol\_47\_track\_v5.py}; the rules added in the final tracker are in
\texttt{code/tol\_v5\_core.py} (Table~\ref{tab:s_codemap}).

\subsection{Distilled students for the calf pen}\label{sec:s_students}

Both calf students were distilled with the recipe of \citet{yang2026lightweight} from frames of Days~1--2 only.
The final tracker uses the second, night-mined student; the first, evenly spaced student is described because its
failure at night is the reason for the mining.
The \emph{evenly spaced student} was distilled from 3,846 frames taken every 30~s from the 46 readable training-day clips;
341 of them, from four whole clips held out for checkpoint selection (Day~1 19:16 and 22:49; Day~2 08:03 and
12:58), chose the checkpoint. For the \emph{night-mined student}, candidates were taken every 5~s from the same clips
(22,934 frames) and ranked by the per-patch cosine between the evenly spaced student's features and SAM~3's backbone
features. The 8,000 with the lowest cosine were selected, 45\% of them at night (21:00--06:00) and at most 400 per clip;
dropping those in the four checkpoint clips left 6,668, for 10,514 frames in all (Table~\ref{tab:s_students}).

\begin{table}[htbp]
\centering
\caption{The two calf students: distillation frames, held-out feature fidelity on the training days, and night masks on
Day~3 (validation). The guard treats a mask smaller than 35\% of its slot's rolling median area for about 1~s
as absent.}
\label{tab:s_students}
\footnotesize
\begin{threeparttable}
\setlength{\tabcolsep}{4pt}
\begin{tabular}{@{}Q{0.36\linewidth}ccc@{}}
\toprule
 & Evenly & Evenly spaced & Night-mined \\
 & spaced & + guard & + guard \\
\midrule
\multicolumn{4}{@{}l}{\emph{Distillation (Days 1--2)}} \\
Frames, training + checkpoint & 3,505 + 341 & -- & 10,173 + 341 \\
Epochs run / best & 81 / 66 & -- & 76 / 61 \\
A100-hours & 4.11 & -- & 10.58 \\
\multicolumn{4}{@{}l}{\emph{Held-out fidelity, 341 frames of 4 whole clips}\tnote{a}} \\
Cosine & 0.8013 $\pm$ 0.0109 & -- & 0.8121 $\pm$ 0.0110 \\
Scale ratio & 0.9536 $\pm$ 0.0076 & -- & 0.9586 $\pm$ 0.0084 \\
Mean squared error & 0.9493 & -- & 0.8971 \\
\multicolumn{4}{@{}l}{\emph{Day 3 at night, the calf with the weakest masks}\tnote{b}} \\
Night mask coverage & 4.92\% & 3.06\% & 87.06\% \\
Night mask IoU & 0.360 & 0.369 & 0.802 \\
Lowest night coverage, other three calves & 82.82\% & 90.59\% & 86.02\% \\
Segments on Day 3 & 33 & 40 & 27 \\
\bottomrule
\end{tabular}
\begin{tablenotes}[flushleft]
\footnotesize
\item[a] Per-patch cosine and scale ratio (mean $\pm$ standard deviation) and mean squared error between student and
SAM~3 backbone features, exponential-moving-average weights.
\item[b] Tracked with the anonymous-segment tracker (Section~\ref{sec:s_trackers}) and scored against the
identity-verified teacher tracks that served as the reference for Day~3 at the time (project log). Coverage: share of
the calf's night reference frames matched by a student mask (IoU $\geq$ 0.3). IoU, intersection over union.
\end{tablenotes}
\end{threeparttable}
\end{table}

The night-mined student was designed after a whole-day diagnostic on Day~3. With the evenly spaced student, one calf's
night masks collapsed to slivers while its segments stayed on the right animal; the tracker's detector passes did not
notice, because a sliver inside a detection still matches it by intersection over the smaller mask (IoS). A guard that
treats a collapsed mask as absent did not help on its own (Table~\ref{tab:s_students}), whereas the night-mined student
raised that calf's night coverage from 4.92\% to 87.06\% and needed fewer segments. Its held-out cosine rose by only
0.011, so for this pair of students held-out feature fidelity did not reflect the difference in night masks. The fidelity
values come from 341 frames of the training days; they say nothing about how either student compares with SAM~3 at night
on other days.

\subsection{Tracker versions}\label{sec:s_trackers}

Table~\ref{tab:s_trackers} lists the trackers that preceded the final one; Section~\ref{sec:s_history} gives the history
of the first two. The \emph{earlier tracker} (in the main text, an earlier version of the tracker) is the
anonymous-segment tracker with the night-mined student and the area-collapse guard; on Days~5--9 it also ran the
second revision of a night repair. It was re-seeded by SAM~3's own detector, with fewer checks on its detections than
the final tracker applies (Table~\ref{tab:s_trackerrules}). The validation reference chains
(Section~\ref{sec:s_reference}) come from its tracks. With a re-identification layer that decided each segment's identity once
(Section~\ref{sec:s_abl_periodic}), it formed the \emph{previous pipeline}, whose overlay video of Day~5 carried the
veterinarian's interval notes and which is scored against the final system on that day in
Section~\ref{sec:s_test24}. In a regression mode (SAM~3 detector, dark step off, 300-s night cadence, vetoes off),
the final tracker reproduced the anonymous-segment tracker bit for bit on four clips of Day~4 (masks equal on 41,001
of 41,001 frames; segments and all 171 events equal).

\begin{table}[htbp]
\centering
\caption{Tracker versions, in order. Each row adds to the row above unless stated.}
\label{tab:s_trackers}
\footnotesize
\begin{threeparttable}
\begin{tabular}{@{}Q{0.20\linewidth}Q{0.43\linewidth}Q{0.29\linewidth}@{}}
\toprule
Version & What changed & Outcome and use \\
\midrule
Re-anchoring tracker & Mask-first SAM~3 tracking; every 300~s the four tracked masks were re-assigned to fresh
detections by appearance (Hungarian matching on embedding similarity). & Masks stayed on the calves, labels were scrambled
(Section~\ref{sec:s_history}); withdrawn. \\
Spatial re-anchoring & Appearance removed from the re-anchor; stale masks were re-seeded into SAM~3 and the stream ran
at 2~fps instead of 5. & Masks drifted onto the floor (project log); withdrawn. \\
Anonymous-segment tracker & Slot, segment and identity separated; seeds only from SAM~3's own mask at most 2~s old or a
detection on the current frame; a slot without a mask emits none; detector strikes close drifting slots; a merge closes
only the slot that jumped; SAM~3 detector every 120~s by day and 300~s by night; evenly spaced student. & Masks on the
calves through the day and the infrared night of Day~3 (project log). \\
+ guard, night-mined student & Area-collapse guard (Table~\ref{tab:s_students}); night-mined student. & Earlier tracker on
Days~3--4; source of the validation reference chains. \\
+ night repair, revision 2 & A fragment is replaced by a detection that contains it, only in a settled night scene (mask
stationary for 300~s, no pen-wide event for 5~min), and every repair starts a new segment. & Earlier tracker on
Days~5--9. Revision~1 repaired at any time of day and turned fragment-hopping at dusk into unbroken segments, which
caused a silent identity switch found on review (project log). \\
Final tracker & RF-DETR detector in place of SAM~3's; dark step; area-band, conflict and pen-count vetoes; refresh by
IoU only; night detector cadence 120~s; frame-cache release. & All of Days~3--9. \\
\bottomrule
\end{tabular}
\end{threeparttable}
\end{table}

\subsection{Decision rules of the final tracker}\label{sec:s_trackerrules}

Table~\ref{tab:s_trackerrules} gives every decision rule of the final tracker with its constant and origin. Times of day
split into a \emph{daylight} pool (06:00--20:00) and a \emph{dark} pool (20:00--06:00). The calf area band uses a
reference area $A_{\mathrm{ref}} = 87{,}137$~px, the mean over the two training days of the median area of the largest
daylight mask (86,500 and 87,774~px). Its upper bound (1.32~$A_{\mathrm{ref}}$) comes from a derivation on the training
days alone (Table~\ref{tab:s_splituse}, note~a); its lower bound is the 1st percentile of the area ratios of training-day masks accepted as whole calves on review.

\FloatBarrier
{\footnotesize
\setlength{\LTcapwidth}{\textwidth}
\begin{longtable}{@{}Q{0.18\linewidth}Q{0.59\linewidth}Q{0.15\linewidth}@{}}
\caption{Decision rules of the final tracker. IoU, intersection over union; IoS, intersection over the smaller mask.
Origin: \emph{earlier}, carried over from the anonymous-segment tracker; \emph{final}, added in the final tracker;
\emph{training}, derived from Days~1--2.}\label{tab:s_trackerrules}\\
\toprule
Rule & Definition and constants & Origin \\
\midrule
\endfirsthead
\multicolumn{3}{@{}l}{\emph{Table~\ref{tab:s_trackerrules}, continued}} \\
\toprule
Rule & Definition and constants & Origin \\
\midrule
\endhead
\bottomrule
\endlastfoot
Frame rate & 5~fps, checked at start; the run stops otherwise. & earlier \\
Slot states & Tracking: a SAM~3 mask at most 2~s old. Occluded: no mask for more than 2~s, or a mask below 35\% of
the slot's rolling median area for about 1~s. Closed: occluded for 10~min, displaced, closed by strikes or a merge, or not
re-seedable at a session rebuild. & earlier \\
Segment breaks & A slot that reappears after more than 60~s, or after at least 2~s with IoU below 0.20 to its last
mask, starts a new segment; so does every seed or re-seed. & earlier \\
Seeds & Only SAM~3's own mask at most 2~s old, or a detection on the current frame. & earlier \\
Scheduled pass & Detector every 120~s, day and night. Association: Hungarian matching on $\max(\mathrm{IoU},
\mathrm{IoS}) \geq 0.30$. & earlier; night cadence final \\
Strikes & A tracking slot whose best overlap with every detection is below 0.10 gets a strike; 2 consecutive strikes
close it by day and 6 at night, which keeps the earlier tracker's time from first strike to close (3 strikes 300~s
apart). & earlier; counts final \\
Reopen & An unmatched detection opens a closed slot (by day at once; at night after two sightings at IoU $\geq$ 0.5) or
displaces the longest-occluded slot. Vetoed if its area is outside the band, if its IoS with a live mask is $\geq$ 0.10,
or if the frame holds more than four in-band detections. & earlier; vetoes final \\
Merge & Two masks with IoU $>$ 0.50 or IoS $>$ 0.80 for about 1~s: the slot whose own consecutive masks broke over the
last 3~s is closed (both if unclear), and the detector runs at once. & earlier \\
Refresh & By day, at most every 600~s: a detection replaces a healthy mask only if IoU $\geq$ 0.60, IoS with every other
live mask $<$ 0.10 and its area is in band (earlier: the larger of IoU and IoS $\geq$ 0.60). & final \\
Dark step & The detector fires 10~s after a slot goes dark (occluded or closed) and every 10~s after; at most 6 actions
per slot and clip, at least 120~s apart. & final \\
Position link & A detection re-seeds a dark slot if it is unclaimed ($\max(\mathrm{IoU}, \mathrm{IoS}) < 0.30$ with every
live mask), in band, has IoS $<$ 0.10 with every live mask, contains $\geq$ 0.60 (IoS) of the slot's last healthy mask
(in band, not collapsed, at most 60~s old; the slot went dark by collapse or loss) and is unique both ways; no link when
the frame holds more than four in-band detections. & final; 0.60 and 0.10 set on Day~4 \\
Daylight fast-open & Daylight only: unclaimed in-band candidates open closed slots, then the longest-occluded; refused if
candidates outnumber targets. At dusk and night a moved calf waits for the scheduled pass. & final \\
Night repair & Revision~2 (Table~\ref{tab:s_trackers}): a mask below 0.6 of its slot's daytime area for 30~s is replaced
by a containing detection (IoS $\geq$ 0.60, IoS $<$ 0.10 with other slots, area 0.5--1.25 of the daytime area, growth
$\geq$ 1.4), only in a settled night scene, as a segment boundary. & earlier \\
Area band & 0.44 (daylight) or 0.43 (dark) to 1.32 $\times A_{\mathrm{ref}}$, i.e.\ 38,340 or 37,469 to 115,021~px. &
training \\
Detector output & Score $>$ 0.35; area $\geq$ 8,000~px; sorted by area; greedy de-duplication at $\max(\mathrm{IoS},
\mathrm{IoU}) < 0.50$; at most 6 detections. & threshold training; rest earlier \\
Session memory & Pruned to the 8 newest per-frame outputs per object every 25 frames \citep{yang2026lightweight}; each
frame's cached pixels released after its forward pass, with an explicit frame index; one garbage collection per session
teardown. & final (pruning earlier) \\
Observations & Per slot, a DINOv3 embedding every 10~s and a crop every 60~s; the 15-s crops of the re-identification layer are
regenerated offline from the stored masks. & earlier \\
\end{longtable}
}

\subsection{Final versus earlier tracker on the validation days}\label{sec:s_trackercmp}

Table~\ref{tab:s_trackercmp} compares the two trackers on Days~3--4, scored against the same reference chains, which
were built from the earlier tracker's masks; the earlier tracker's mask IoU is therefore 1 by construction. The final
tracker had far fewer night fragments, mask merges and overlap episodes, and less time without a mask on Day~4, but
more segments on Day~3 and more daylight fragments on both days. A likely cause of the daylight fragments, not tested
by re-tracking, is the stricter refresh: a fragment that lies inside a whole-calf detection has a low IoU with it even
though the detection contains it, so the final tracker refuses most such fixes. The offline refinement of
Section~\ref{sec:s_refine} removes most of these fragments. Neither tracker switched identity within a segment.

\begin{table}[htbp]
\centering
\caption{Final versus earlier tracker on the validation days (Day~3 12:45--24:00, Day~4 05:44--24:00), against the
same reference chains.}
\label{tab:s_trackercmp}
\footnotesize
\begin{threeparttable}
\begin{tabular}{@{}Q{0.44\linewidth}cccc@{}}
\toprule
 & \multicolumn{2}{c}{Day 3} & \multicolumn{2}{c}{Day 4} \\
\cmidrule(lr){2-3}\cmidrule(lr){4-5}
 & Final & Earlier & Final & Earlier \\
\midrule
Slot-hours without a mask & 0.80 & 0.63 & 1.01 & 2.01 \\
Segments & 41 & 27 & 82 & 136 \\
Segments shorter than 1~min & 16 & 5 & 14 & 66 \\
Mask merges resolved & 1 & 7 & 10 & 74 \\
Scheduled reopens & 3 & 12 & 13 & 95 \\
Session rebuilds per hour & 5.77 & 5.24 & 7.44 & 9.35 \\
Slot-overlap episodes $\geq$ 1~s & 2 & 4 & 6 & 36 \\
\quad their total duration (s) & 3.2 & 7.2 & 18.8 & 141.9 \\
Night fragment share (\%)\tnote{a} & 2.1 & 7.9 & 6.5 & 41.7 \\
Daylight fragment share (\%)\tnote{b} & 8.7 & 2.4 & 5.9 & 2.9 \\
Mask IoU vs reference chains, day & 0.904 & 1\tnote{c} & 0.919 & 1\tnote{c} \\
\quad dusk & 0.930 & 1\tnote{c} & 0.905 & 1\tnote{c} \\
\quad night & 0.883 & 1\tnote{c} & 0.871 & 1\tnote{c} \\
Identity switches within a segment & 0 & 0 & 0 & 0 \\
\bottomrule
\end{tabular}
\begin{tablenotes}[flushleft]
\footnotesize
\item[a] Night masks smaller than half the reference chains' median daytime mask area.
\item[b] Daytime masks below $0.44\,A_{\mathrm{ref}}$ (Section~\ref{sec:s_trackerrules}).
\item[c] By construction: the reference chains were built from the earlier tracker's masks. Dawn on Day~4 (final
tracker): 0.943.
\end{tablenotes}
\end{threeparttable}
\end{table}

On the validation days the dark step acted 41 times: on Day~3 with 1 position link and 11 daylight opens, on
Day~4 with 2 and 27. Each action was checked against the reference identities. Thirty-eight opened on the right calf,
2 could not be adjudicated because the reference over their first 10~s was ambiguous, and 1 opened a slot on a non-calf
object (a person) on Day~4; Section~\ref{sec:s_noncalf} describes how the colour filter removes that segment. The
pen-count rule refused detections only on Day~4 (21 times on dark passes and 6 times on scheduled passes).

\subsection{Detector}\label{sec:s_detector}

\paragraph{Choice} Until the final tracker, the detector inside the tracker was the original SAM~3 detector (840.4~M
parameters, 1.61~GB in bfloat16), run on every scheduled pass. Two alternatives were rejected on Day~4, a day the
detector never saw. LocateAnything-3B returns boxes, not masks; on 29 frames it found 79.3\% of the tracked calves (box
IoU $\geq$ 0.5) and took 13.08~s per frame on an A100. SAM~3's detector with the distilled student as its backbone matched the teacher's
masks on 55 stratified frames (mean mask IoU 0.899), but failed the replacement check below. We therefore fine-tuned
RF-DETR-Seg-Small \citep{robinson2025rfdetr}, an Apache-2.0 detector with instance masks that runs in the same process.

\paragraph{Training labels} The training days had never been tracked, so labels were made by tracking all 46 playable
clips of Days~1--2 (572,902 frames) with the anonymous-segment tracker and the original SAM~3 (one clip was tracked
with the student after the teacher run ran out of memory; project log). Rows near mask faults were removed: a
veterinarian (a co-author) marked 26 faults on the two training-day overlay videos (missing, partial, merged, overlapping or doubled masks),
each excluded with a margin of 90~s, and two further stretches with visibly over-extended masks were excluded, removing
9,636 rows in all. A candidate frame was admitted only if it held exactly four masks that were mutually disjoint (IoU
$\leq$ 0.02, IoS $\leq$ 0.05), in the area band and stable (area within 0.846--1.155 of the slot's median over
$\pm$10~s), at least 60~s from any tracker event, and outside any block in which the median area of the largest mask
fell below 0.75 of the daytime reference.
Frames were sampled every 5~s by day and every 2.5~s otherwise, towards quotas of 35\% night, 8\% dusk, 8\% dawn and 15\%
active scenes with at most 8\% from any hour; night and dusk frames were too few to fill their quotas (achieved: night
26.3\%, dusk 7.0\%, dawn 15.3\%, active 29.9\%; one hour reached 8.03\%). These gates admitted 5,928 training and 591
validation images; a final veto then removed 24 training images that held an unlabelled animal (a SAM~3 detection of at
least 0.3~$A_{\mathrm{ref}}$ that the four masks did not cover). The export holds 5,904 training images from 66
distinct 10-min blocks and 591 validation images from four whole clips at least 10~min from any training frame (350
night, 143 dusk, 98 day).

\paragraph{Training} RF-DETR-Seg-Small (rfdetr 1.10.1) was trained for one class at 624-px input, batch 8 with 2 accumulation steps, learning rate $10^{-4}$
($1.5 \times 10^{-5}$ for the encoder), weight decay $10^{-4}$, bfloat16, multi-scale input 552--720~px, model-weight
averaging (decay 0.993), early stopping after 8 epochs without improvement, at most 40 epochs, seed 0. It stopped after
22 epochs (best epoch 13) and took 5.46 A100-hours (peak 16.52~GB). The operating threshold, 0.35, lies on a plateau of
F1 = 0.9998 between 0.35 and 0.60 on the 591 validation images. Validation mAP measures agreement with labels derived
from SAM~3 tracks and served only to select the checkpoint.

\paragraph{Replacement check} Before the final tracker was run, the new detector replaced SAM~3's in a replay of the 854
detector calls that the earlier tracker had made on Days~3--4 (852 scheduled passes and 2 seedings), and each call
was compared with the 3,006 calves that had reference identities at that moment (Table~\ref{tab:s_detector}). This is an
engineering acceptance check against verified tracks, not a measure of detector quality: the reference masks come from
the tracker, not from annotation. RF-DETR missed fewer calves than SAM~3 (difference \mn{21}, 95\% CI [\mn{38},
\mn{5}], bootstrap clustered by 53 clips), split far fewer (\mn{24} [\mn{36}, \mn{13}]) and added slightly more extras
(\pl{4} [0, \pl{9}]), but missed more at dusk and night (10 vs 6; \pl{4} [\mn{2}, \pl{11}]). With RF-DETR the tracker's
decision at a pass (matched set and strikes) would have been the same on 92.6\% of the 852 scheduled calls. The student
backbone in SAM~3's detector failed the check: 89 misses against 48 (41 more; the tolerance fixed before the check was
1\% of the calves, here 30), a calf missed at a seeding call, 16 misses at dusk and night against 6, and a median IoU at
dusk and night of 0.883 against 0.914. Inside the final
tracker on the A10, RF-DETR took 35.9--42.3~ms per call (per-clip medians) and at most 0.322~GiB of GPU memory. Its known weaknesses are misses in
the dark and occasional detections of people.

\begin{table}[htbp]
\centering
\caption{Replacement check on the earlier tracker's 854 detector calls of Days~3--4. T, SAM~3 detector (teacher);
R, RF-DETR-Seg-Small; S, SAM~3 detector with the distilled student backbone. Counts are per calf with a reference
identity at the call.}
\label{tab:s_detector}
\footnotesize
\begin{threeparttable}
\setlength{\tabcolsep}{4pt}
\begin{tabular}{@{}lrrcccc@{}}
\toprule
Stratum & Calls & Calves & Misses & Splits & Extras & Median IoU \\
 & & & T / R / S & T / R / S & T / R / S & T / R \\
\midrule
All & 854 & 3,006 & 48 / 27 / 89 & 27 / 3 / 8 & 1 / 5 / 3 & 0.942 / 0.950 \\
Day & 651 & 2,325 & 39 / 15 / 70 & 17 / 3 / 7 & 1 / 5 / 3 & 0.944 / 0.952 \\
Dawn & 59 & 227 & 3 / 2 / 3 & 4 / 0 / 0 & 0 / 0 / 0 & 0.954 / 0.957 \\
Dusk & 62 & 222 & 5 / 4 / 13 & 3 / 0 / 1 & 0 / 0 / 0 & 0.936 / 0.946 \\
Night & 82 & 232 & 1 / 6 / 3 & 3 / 0 / 0 & 0 / 0 / 0 & 0.886 / 0.898 \\
Dusk + night & 144 & 454 & 6 / 10 / 16 & 6 / 0 / 1 & 0 / 0 / 0 & 0.914 / 0.923 \\
\bottomrule
\end{tabular}
\begin{tablenotes}[flushleft]
\footnotesize
\item Miss: a calf that no detection matched; split: a calf covered by two or more detections; extra: a detection on no
calf. Median IoU over calves matched by both T and R. Median latency per call (detector forward pass and
post-processing, image decoding excluded; GPU type not recorded): T 162.6~ms, R 58.9~ms, S 147.7~ms. Peak GPU memory:
T 2.35~GB, R 0.57~GB, S 2.86~GB.
\end{tablenotes}
\end{threeparttable}
\end{table}

\subsection{Compute and memory}\label{sec:s_compute}

\begin{figure}[htbp]
\centering
\includegraphics{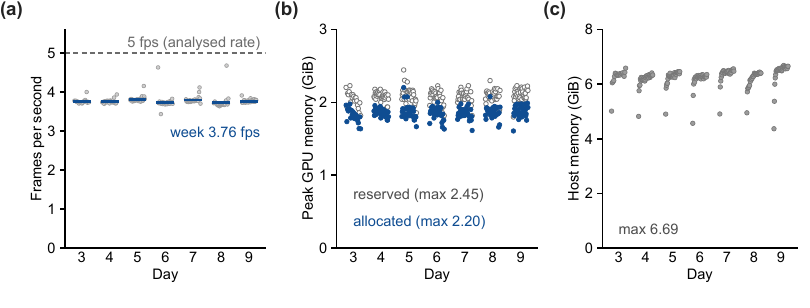}
\caption{Tracking telemetry of the final tracker on one NVIDIA A10, Days~3--9. (a) Frames per second per clip (grey
points) and per day (blue bars, the day's frames divided by its tracking time); the dashed line marks the analysed rate
of 5 fps. (b) Peak GPU memory per clip,
allocated (filled) and reserved (open). (c) Host memory (resident set) per clip.}
\label{fig:s_telemetry}
\end{figure}

The final tracker ran each day on one NVIDIA A10 (24~GB) (Table~\ref{tab:s_telemetry}; Fig.~\ref{fig:s_telemetry}). Over
the week it processed 2,159,944 frames in 159.56 A10-hours of tracking, 3.76~fps or 0.75 times real time, which is 1.33
A10-hours per hour of video; including the copying of clips to local disk (3.64~h) it is 1.36. Throughput stayed between
3.72 and 3.81~fps on every day. Averaged over the 217 clips, a frame cost about 258~ms: 139~ms in SAM~3's tracker
(memory attention and mask decoder), 70~ms in the student backbone, 21~ms in the DINOv3 observations, about 9~ms in the
tracker's guards and less than 6~ms in each remaining step; the detector added 0.5~ms per frame on average. The
checks that stop a run when tracking collapses never fired: in no clip did the share of slots matched at a pass fall
below 0.822 or the median accepted overlap below 0.965.

\begin{table}[htbp]
\centering
\caption{Tracking telemetry per day on one NVIDIA A10 (Days~3--4 validation, Days~5--9 test). Hours of video are
frames $\div$ 18,000; A10-hours count tracking time without the copying of clips. Week totals are computed from
unrounded values.}
\label{tab:s_telemetry}
\footnotesize
\begin{threeparttable}
\setlength{\tabcolsep}{4pt}
\begin{tabular}{@{}lrrrrrrrrc@{}}
\toprule
Day & Clips & Frames & Video & A10 & fps & \multicolumn{2}{c}{Peak GPU GiB} & Host & Dark step\tnote{a} \\
\cmidrule(lr){7-8}
 & & & h & h & & alloc. & res. & GiB & \\
\midrule
Day 3 & 20 & 202,630 & 11.26 & 14.98 & 3.76 & 1.98 & 2.23 & 6.59 & 1 / 11 \\
Day 4 & 33 & 329,093 & 18.28 & 24.37 & 3.75 & 1.96 & 2.18 & 6.41 & 2 / 27 \\
Day 5 & 33 & 327,854 & 18.21 & 23.91 & 3.81 & 2.20 & 2.45 & 6.46 & 6 / 26 \\
Day 6 & 32 & 318,619 & 17.70 & 23.74 & 3.73 & 2.00 & 2.23 & 6.35 & 5 / 18 \\
Day 7 & 32 & 318,939 & 17.72 & 23.36 & 3.79 & 1.98 & 2.23 & 6.56 & 5 / 15 \\
Day 8 & 33 & 331,886 & 18.44 & 24.78 & 3.72 & 2.08 & 2.30 & 6.44 & 4 / 17 \\
Day 9 & 34 & 330,923 & 18.38 & 24.42 & 3.77 & 1.99 & 2.23 & 6.69 & 5 / 24 \\
\midrule
Week & 217 & 2,159,944 & 120.00 & 159.56 & 3.76 & 2.20 & 2.45 & 6.69 & 28 / 138 \\
\bottomrule
\end{tabular}
\begin{tablenotes}[flushleft]
\footnotesize
\item alloc., allocated; res., reserved by the allocator; Host, peak resident memory of the process.
\item[a] Position links / daylight opens.
\end{tablenotes}
\end{threeparttable}
\end{table}

\paragraph{The frame cache} The memory budget rests on one finding. SAM~3's streaming session keeps the preprocessed
pixels of every frame it has processed in a frame cache, besides the per-frame outputs that the pruning of
\citet{yang2026lightweight} removes; pruning does not touch this cache. We profiled the earlier tracker on an A100 over
four evening clips of Day~5 (19:46--22:02, 40,938 frames; profiling only, no identity was computed). At the end of the
last clip, a single 10,261-frame session without a rebuild, 62,172~MiB (60.7~GiB) was allocated, of which 59,657~MiB
(96.0\%) were the 10,261 cached frames ($3 \times 1008 \times 1008$ pixels in bfloat16, 5.81~MiB each). Memory therefore grew
by one cached frame per frame until the session was rebuilt, and the earlier tracker ran out of memory on a 24~GB A10
(project log). The final tracker gives every frame an explicit index, deletes the frame's cached pixels after its forward
pass and collects garbage once at each session teardown. On a 900-frame check on an A100, masks, scores and run-length
codes were identical with and without the release, while the memory slope fell from 5.814 to 0.0~MiB per frame and the
peak from 3,780 to 1,169.6~MiB. In the week no cached frame was left after any forward pass, and the peak allocation
stayed at or below 2.20~GiB on every day (Table~\ref{tab:s_telemetry}).

\section{Mask refinement and merge audit}\label{sec:s_refine}

\paragraph{Why} When the validation days were reviewed on overlay video, identities looked stable but many masks
covered only part of a calf, such as its head. A census at 1~Hz of the final tracker's masks put fragments (area below
0.44~$A_{\mathrm{ref}}$ by daylight and 0.43~$A_{\mathrm{ref}}$ in the dark) at 6.4\% of mask rows on Day~3 and 5.4\%
on Day~4. A typical fragment was the student locking onto one body part of a visible calf for 10--47~min, until the
segment broke (project log). A fresh RF-DETR call on the same frame usually found the whole calf: at frames with a
detector call it returned a clean whole-calf detection in 91.9\% (Day~3) and 71.3\% (Day~4) of the fragment cases,
with a median IoU of 0.957 against the teacher's mask, whereas stored calls within $\pm$2~s covered only 3.1\% and 3.5\%
of fragment rows. Refinement therefore calls the detector afresh.

\begin{figure}[htbp]
\centering
\includegraphics{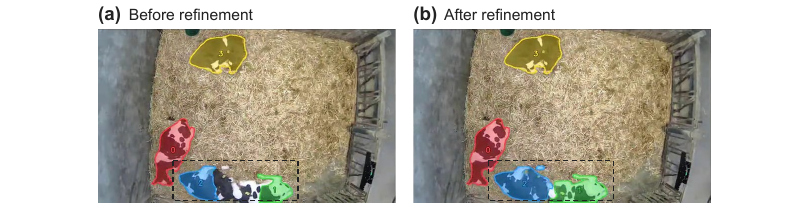}
\caption{Mask refinement on one validation frame (Day 3, 17:17:49). (a) Before refinement, the blue and green masks
(dashed box) each cover only part of their calf, and the heads and fore-bodies between them are unmasked. (b) After
refinement, both masks cover the whole calf; a small detached piece of the blue mask appears above the left calf. The
other two masks are unchanged. Overlays are tracker output as rendered for the review videos. Mask colours and numbers
are those of the review videos and carry no error meaning (that video's own labels, not mapped to the coat names).}
\label{fig:s_refine}
\end{figure}

\paragraph{Method} Refinement runs offline on the stored masks of each day. For a slot whose mask on a frame is below a
trigger area (0.68~$A_{\mathrm{ref}}$ by daylight, 0.65 in the dark), RF-DETR runs on that frame, and a detection $d$
replaces the mask only if (i) $d$ contains at least $\tau_{\mathrm{contain}}$ of the mask (0.72 by daylight, 0.69 in the
dark); (ii) no other detection does; (iii) $d$'s area is in the calf band; (iv) $d$'s IoS with every other slot's mask is
below $\tau_{\mathrm{conflict}}$ (0.10 by daylight, 0.07 in the dark); and (v) the result, $d$ minus the other slots'
pixels, is larger than the original mask. Pairs of replacements that conflict, and replacements that shrink after the
subtraction, are reverted. Refinement never adds a mask to a slot that has none, never changes a frame list, slot key or
segment, and never reads identity, so the identity labels carry over unchanged (Section~\ref{sec:s_scoring} states which
masks the identity scores use). The crops that the re-identification layer reads are cut from the tracker's masks before
refinement, so refinement cannot change a label.
Where two slots claim one calf, the replacement is refused as a conflict. All constants
were derived from 28 clips of Days~1--2 that the detector had not been trained on: $\tau_{\mathrm{contain}}$ is the
1st percentile of containment over synthetic body-part fragments, and $\tau_{\mathrm{conflict}}$ the 99.5th percentile of
IoS between touching calves in SAM~3 teacher tracks; carrying a replacement to neighbouring frames was switched off,
because the 5th percentile of the mask IoU between frames 0.2~s apart (0.814) was below the 0.85 required. A variant that
also grew masks by colour failed its pre-set false-fill limit (95th percentile 6,792~px against 0.05~$A_{\mathrm{ref}}$ =
4,357~px) and was dropped. Rule (v) was added after a dry run on Day~3, so only Day~4 tests it
unseen (project log). The public code
is \texttt{code/Tol\_55\_mask\_refine.py} with \texttt{code/tol\_refine\_core.py}. Fig.~\ref{fig:s_refine} shows one
validation frame before and after refinement.

\paragraph{Validation} Table~\ref{tab:s_refine} gives the validation results. RF-DETR was trained on labels derived
from SAM~3 tracks, so IoU against the teacher favours detection geometry, and on Day~4 the teacher's tracks cover
18:00--24:00 only. Before refinement was run, eight acceptance criteria were fixed. On Day~3 it passed four (all
stored detector calls reproduced exactly; changed-row IoU gain $\geq$ 0.30; unchanged rows bit-identical; daylight
fragment share cut by at least half, here by 86.8\%) and failed four: harm 2.20\% of changed rows (limit 1\%), one
catastrophic row (limit 0), calf false fill 1.69\% (limit 0.2\%) and one identity flip (limit 0). On Day~4 it failed
two: an IoU gain of 0.299 (limit 0.30) and calf false fill of 1.53\%. Most of the harm on Day~3 lay in one night
stretch of one slot (21:38--21:45), and the false fill mostly in boundary strips between touching calves (project log).
The flip, on Day~3 at 20:58:22, arose when a slot's fragment was replaced by a detection that merged its calf with half
of a neighbour whose own slot had no mask at that moment: the conflict test sees only tracked masks. A test of temporal
consistency was proposed but not implemented. We accepted refinement as it was and ran it on the test days; the
flicker it introduces (frequent changes between tracker and detector masks, with a median accepted run of 0.2--0.4~s;
Table~\ref{tab:s_refine}) was judged acceptable for review videos.

\begin{table}[htbp]
\centering
\caption{Mask refinement on the validation days, before $\rightarrow$ after. IoU against the SAM~3 teacher's tracks
(Day~4: 18:00--24:00 only) and against the reference chains.}
\label{tab:s_refine}
\footnotesize
\begin{threeparttable}
\begin{tabular}{@{}Q{0.50\linewidth}cc@{}}
\toprule
 & Day 3 & Day 4 \\
\midrule
\multicolumn{3}{@{}l}{\emph{Fragments}} \\
Fragment slot-hours & 2.81 $\rightarrow$ 0.37 & 3.87 $\rightarrow$ 1.52 \\
Mask rows below the fragment bound, all (\%) & 6.35 $\rightarrow$ 0.84 & 5.37 $\rightarrow$ 2.11 \\
Mask rows below the fragment bound, day (\%) & 8.45 $\rightarrow$ 1.11 & 5.29 $\rightarrow$ 2.26 \\
Fragment episodes $\geq$ 60~s & 24 $\rightarrow$ 4 & 30 $\rightarrow$ 5 \\
Fragment episodes $\geq$ 10~min & 3 $\rightarrow$ 0 & 5 $\rightarrow$ 2 \\
\multicolumn{3}{@{}l}{\emph{Geometry}} \\
Changed rows scored against the teacher & 80,991 & 8,961 \\
\quad their mean IoU vs teacher & 0.558 $\rightarrow$ 0.929 & 0.542 $\rightarrow$ 0.841 \\
All rows at 1~Hz: mean IoU vs teacher & 0.876 $\rightarrow$ 0.923 & 0.878 $\rightarrow$ 0.888 \\
Changed rows scored against the reference chains\tnote{a} & 3,834 & 34,259 \\
\quad their mean IoU vs reference chains & 0.530 $\rightarrow$ 0.894 & 0.460 $\rightarrow$ 0.910 \\
\multicolumn{3}{@{}l}{\emph{Harm and stability}} \\
Harm: IoU drop $>$ 0.02 (\% of changed rows) & 2.20 & 0.48 \\
Catastrophic rows & 1 & 0 \\
Calf false fill $\geq 0.05\,A_{\mathrm{ref}}$ (\% of changed rows) & 1.69 & 1.53 \\
Identity flips & 1 & 0 \\
Changes of mask source per slot-hour & 280.9 & 288.0 \\
Median accepted run (s) & 0.4 & 0.2 \\
Trigger rows refused & 25,621 of 137,278 & 84,062 of 184,344 \\
\bottomrule
\end{tabular}
\begin{tablenotes}[flushleft]
\footnotesize
\item[a] Weak reference: the chains' geometry was never certified; only rows where the chain holds a whole calf.
\end{tablenotes}
\end{threeparttable}
\end{table}

\paragraph{Test days} On Days~5--9 no mask reference exists, so only fragments, stability and invariants could be
measured (Table~\ref{tab:s_refineweek}). Fragment time fell from 24.56 to 3.90 slot-hours, episodes of at least 60~s
from 222 to 25, and episodes of at least 10~min from 19 to 0. Frame lists, slot keys and every unchanged row stayed
bit-identical on all frames, no changed mask overlapped another slot's mask (0 of 2,959,454 slot pairs checked over
Days~3--9), and the refinement's detector reproduced all 3,166 stored detector calls of these days exactly. One long
episode was not refined (Day~7, slot 2 from 22:21:33, 784~s; 94.2\% of it still below the fragment bound after 3,701
refusals). The largest frame-to-frame area changes grew on every day (99th percentile on Day~6 0.083 $\rightarrow$
0.143~$A_{\mathrm{ref}}$), which is the flicker noted above. The evaluator skipped the first frame of each clip (164
frames over the five days); the invariants were re-checked separately on those frames. Re-detection for the five test
days took 992.1~min on the A10 (16.5 A10-hours, 827,989 planned calls); on Days~3--4 it took 109.9 and 139.8~min.

\begin{table}[htbp]
\centering
\caption{Mask refinement on the test days, before $\rightarrow$ after, and the merge-risk audit. Totals are computed
from unrounded values.}
\label{tab:s_refineweek}
\footnotesize
\begin{threeparttable}
\setlength{\tabcolsep}{3.5pt}
\begin{tabular}{@{}lccccrc@{}}
\toprule
Day & Fragment & Rows below & \multicolumn{2}{c}{Episodes} & Replaced & Merge-risk\tnote{a} \\
\cmidrule(lr){4-5}
 & slot-h & bound (\%) & $\geq$ 60~s & $\geq$ 10~min & rows\tnote{b} & rows / s / events \\
\midrule
Day 5 & 3.68 $\rightarrow$ 0.62 & 5.14 $\rightarrow$ 0.86 & 40 $\rightarrow$ 1 & 1 $\rightarrow$ 0 & 141,671 & 33 / 6.6 / 9 \\
Day 6 & 6.56 $\rightarrow$ 0.87 & 9.41 $\rightarrow$ 1.24 & 52 $\rightarrow$ 4 & 8 $\rightarrow$ 0 & 199,180 & 47 / 9.4 / 6 \\
Day 7 & 4.16 $\rightarrow$ 0.70 & 5.98 $\rightarrow$ 1.01 & 36 $\rightarrow$ 7 & 3 $\rightarrow$ 0 & 151,378 & 124 / 24.8 / 21 \\
Day 8 & 6.39 $\rightarrow$ 0.85 & 8.88 $\rightarrow$ 1.17 & 52 $\rightarrow$ 6 & 5 $\rightarrow$ 0 & 180,653 & 151 / 30.2 / 25 \\
Day 9 & 3.77 $\rightarrow$ 0.87 & 5.18 $\rightarrow$ 1.20 & 42 $\rightarrow$ 7 & 2 $\rightarrow$ 0 & 128,144 & 33 / 6.6 / 11 \\
\midrule
Total & 24.56 $\rightarrow$ 3.90 & & 222 $\rightarrow$ 25 & 19 $\rightarrow$ 0 & 801,026 & 388 / 77.6 / 72 \\
\bottomrule
\end{tabular}
\begin{tablenotes}[flushleft]
\footnotesize
\item[a] Flagged replaced rows, their duration and the events they form (rows of one slot at most 30~s apart joined).
\item[b] Refused trigger rows per day: 43,420; 88,432; 46,986; 73,639; 51,255 (303,732 in all).
\end{tablenotes}
\end{threeparttable}
\end{table}

\paragraph{Merge-risk audit} A replacement can wrongly cover two calves when the neighbour's slot has no mask, as in the
Day~3 flip. The audit flags a replaced row when fewer than four slots have a tracker mask on that frame and either the
row jumps against the nearest replaced row of the same slot within 1~s (IoU below 0.6, at least 0.15~$A_{\mathrm{ref}}$
of new pixels and area at least 1.1 times the slot's own size) or its area is at least 1.35 times that size. The
thresholds were set on Day~3 only. There, 36 flagged rows had a teacher frame: 11 were strict merges (IoU with another
teacher calf $\geq$ 0.25 or a teacher identity change; precision 0.306) and 33 at least partial merges (precision 0.917),
and the rule caught 11 of the 12 strict-merge rows, all of which lay on frames with fewer than four tracked masks. The
teacher window held out on Day~4 contained no strict merge, so it could not test the rule. On Days~5--9 the audit
flagged 388 rows (77.6~s) in 72 events (flagged rows of one slot at most 30~s apart joined), the longest 176.5~s
(Day~8, 21:02:28--21:05:24) and 124.5~s (Day~7, 23:04:30--23:06:34). Without a reference none can be confirmed;
they are candidates for review, and the 20 that last at least 4~s enter the candidate-event sheet of
Section~\ref{sec:s_review_cev}, which was not
reconciled with the expert review of Days~6--9; that review logged one mask merge, on Day~6
(Section~\ref{sec:s_review_found}).

\section{Non-calf filter}\label{sec:s_noncalf}

\paragraph{Why} On Day~4, while one calf's slot had no usable mask, the final tracker's dark step opened a slot on a person in
the pen (15:38:51--15:49:20): an RF-DETR false positive that the pen-count rule did not stop, because the frame did not
hold more than four calf-sized detections (Section~\ref{sec:s_trackercmp}). Even without a filter, the re-identification layer left this
segment unlabelled (\qmark), flagged as contested, so it carried no wrong label; but it occupied a slot, contested a
neighbouring segment and appeared in the review video. Rather than re-track, we removed such segments offline, before
the re-identification layer: a hidden segment opens no run, feeds no pool and takes no part in any decision of the layer, and it
is shown as having no mask.

\paragraph{A filter by anchor similarity failed} The first filter scored each gated crop (Section~\ref{sec:s_identity})
by its similarity to the anchor pool: the maximum over the four calves of the mean of its five highest three-part
similarities to that calf's anchors. A segment was to be hidden when at least 10 of its crops were gated and at least half
of them scored below 0.6181: the lowest 0.1th percentile, pooled or per phase (here the night one), of the
leave-one-day-out scores of 31,713 verified training crops, rounded down. The person's segment had a median score of 0.6632 (10th percentile 0.6139); only 16.7\%
of its 48 gated crops fell below the threshold, so nothing was hidden. The person's crops scored within the calves' own
lower tail (training crops: 0.5th percentile 0.674, 1st percentile 0.702), so appearance similarity to the anchors could
not separate them.

\paragraph{Colour rule} All four coats are black, white or both, so a segment whose crops are coloured is not a calf.
A pixel of a canonical crop is
coloured when its HSV saturation is at least 0.35 and its value at least 0.50; the coloured fraction of a crop is the
share of its foreground pixels (those that do not match the background fill, eroded by 3~px) that are coloured. The
brightness condition is needed because the contrast stretch of the canonical crop can give dark coat pixels a high
saturation with a blue hue, the hue of blue work clothing, so hue alone cannot separate them. A crop counts as coloured
when its fraction exceeds 0.07: twice the largest 99.9th percentile of the fraction among the 31,713 verified training
crops (pooled 0.0321; per phase, the binding one by day, 0.0333), rounded up to two decimals. A segment is hidden when it
has at least 18 gated crops and at least half of them are coloured. The half was fixed in advance; 18 is twice one more
than the longest run of consecutive gated crops, within any training segment, of which at least half were coloured
(8 crops). With thresholds of 0.04, 0.05 and 0.10 instead of 0.07, 15, 7 and 4 training crops would have exceeded the
threshold. All constants come from Days~1--2, and the re-identification layer refuses a filter file derived from any other day.

\paragraph{Effect} On the training days, 4 of the 33,112 gated crops of the 102 training segments exceeded 0.07 and no
segment was hidden; on the earlier tracker's validation tracks, none was hidden either. Over Days~3--9, 86 of 129,477
gated crops exceeded the threshold and exactly one segment was hidden: the person's segment on Day~4, with 48 of 48
gated crops coloured (median fraction 0.876). The next-highest segments had 13\% (of 15 crops), 3\% (of 35) and 3\% (of
39) of their crops above the threshold. The test days thus offered no positive case, and there the filter showed
specificity only. The margin is not wide: on Day~4, 24 crops of segments other than the person's exceeded the
threshold (maximum 0.61), some of them of calves under a bluish light (project log). The rule assumes coats without colour and would not catch a person in black, white or grey clothing.

\paragraph{Knock-on on Day~4} Hiding the person's segment changed one other label. A 221.3-s segment of another slot
(15:44:51--15:48:32), which the person's segment had contested, went from \qmark{} to Black. Its crops show a mostly
black calf for the first 1.5~min, then dark, blue-tinted crops, and at the end largely the person's clothing. In the
validation scores this moved 0.47~\calfmin{} from \qmark{} to wrong and flagged: on Day~4 wrong, flagged time rose from
0.07 to 0.54~\calfmin{} and \qmark{} time fell from 4.36 to 3.89~\calfmin{}, correct time was unchanged (4,049.02~\calfmin{}),
and the accuracy of labelled calf-time went from 99.90\% (99.896) without the filter to 99.88\% (99.8846) with it; Day~3
was identical. The filter therefore does not improve the validation score. It is kept because it removes a non-calf track
from the record and the review videos, and we accepted the knock-on label.
\FloatBarrier

\section{Re-identification layer specification}\label{sec:s_identity}

This section specifies the re-identification layer as it produced the reported labels; Section~\mainref{sec:identity} gives the
rationale. The layer is the program \nolinkurl{code/Tol_30_periodic_identity.py} of the public repository, run in its
final configuration through \nolinkurl{code/prod_relabel_v5.py}, which fixes the settings of Table~\ref{tab:s_constants}
and refuses to start if any reference-identity file is passed to it. The public copies differ from the files that
produced the labels only in comments, messages and local paths. Table~\ref{tab:s_codemap} maps every stage to its
files. File names carry the working name of the camera (Tol).

\subsection{Scores and decision rule}\label{sec:s_identity_scores}

Every crop carries eight L2-normalised 384-dimensional DINOv3 \vitS\ embeddings \citep{simeoni2025dinov3}:
the whole canonical crop and its
top, middle and bottom thirds, each upright and rotated by $180^{\circ}$. For a query crop $q$ and an exemplar $x$, with
part embeddings $e_{q,p}$ ($p = 1,2,3$, upright) and $e_{x,p}$, $e^{180}_{x,p}$,
\begin{equation}
  \begin{gathered}
  \sigma(q,x) = \tfrac{1}{3}\max\Bigl(\textstyle\sum_{p=1}^{3}\langle e_{q,p}, e_{x,p}\rangle,\;
  \sum_{p=1}^{3}\langle e_{q,p}, e^{180}_{x,p}\rangle\Bigr),\\
  \phi(q, P_g) = \tfrac{1}{5}\textstyle\sum_{x\in \mathrm{top5}(q, P_g)} \sigma(q,x),
  \end{gathered}
  \label{eq:s_sim}
\end{equation}
where $\mathrm{top5}(q,P_g)$ are the five exemplars of calf $g$'s pool $P_g$ most similar to $q$. For run $r$ in window
$k$ with usable crops $Q_{r,k}$ (crops that pass the crop gates of Table~\ref{tab:s_constants}; at least two, which
makes the run live in that window), the pool score is the mean of $\phi$ over $Q_{r,k}$, and the window
score blends the two pools as in Eq.~(\mainref{eq:blend}): $s_{r,g}(k) = w\, s^{\mathrm{A}}_{r,g}(k) + (1 - w)\,
s^{\mathrm{T}}_{r,g}(k)$ with anchor weight $w = 0.6$. The anchor term is precomputed once per crop, because the
anchors never change. Each run keeps
the mean $\bar{a}_{r,g}$ of its window scores. A joint proposal that changes the labels of a set $C$ of live runs is
accepted only if
\begin{equation}
  \sum_{r\in C} \Delta_r \ge 0.015\,|C|,
  \qquad
  \bar{a}_{r,\mathrm{new}(r)} > \max_{g\neq \mathrm{new}(r)} \bar{a}_{r,g}\ \ \text{for every } r\in C,
  \label{eq:s_gain}
\end{equation}
and the window is not in a disturbed period, where $\Delta_r =
\bar{a}_{r,\mathrm{new}(r)} - \bar{a}_{r,\mathrm{old}(r)}$ for a labelled run and the margin of the new calf over the
best alternative for an unlabelled run. The second condition stops a joint gain from relabelling runs that do not
themselves prefer their new labels (Table~\ref{tab:s_rules}).

\paragraph{Why the temporal pool may feed on the layer's labels} The temporal pool is fed by the layer's own labels,
which was harmful without anchors on the validation days (Table~\ref{tab:s_bb_self}) and in the loop study on Day 5,
a development comparison (Section~\ref{sec:s_abl_loop}); there, every rule that restricted what entered a self-fed pool
made it worse. The final layer restricts feeding in similar ways (only settled runs, outside disturbed periods),
and this combination with the anchors was not compared with unrestricted feeding. The anchors bound
the drift: at weight 0.6 the temporal pool can overturn the anchors' choice only where the anchors' margin is less than
two-thirds of the temporal pool's opposing margin. Neither pool alone was right at every dawn
(Section~\ref{sec:s_review_dawn}).

\subsection{Constants}\label{sec:s_identity_constants}

Table~\ref{tab:s_constants} lists every constant of the final configuration with its role and origin. Constants marked
$\ddagger$ were never varied in any comparison; they were set by design while the layer was built on the validation
days, or inherited from the decide-once layer of the previous pipeline. Settings marked ``compared'' were chosen on the
validation days (Section~\mainref{sec:partition}); three of these comparisons (window length, crop interval, embedding)
also scored Day 5 during development (Section~\ref{sec:s_splituse}); the anchor pool passes the crop gates of the table and, in
addition, an area band derived from the training days
(Section~\ref{sec:s_anchors_build}). The canonical crop is described in
Section~\mainref{sec:frontend}; its constants are listed here because exemplars and queries must share them. The colour
non-calf filter, which removes a segment before the layer runs, is specified in Section~\suppref{sec:s_noncalf}.

{\footnotesize
\setlength{\tabcolsep}{4pt}
\begin{longtable}{Q{0.20\textwidth}Q{0.22\textwidth}Q{0.24\textwidth}Q{0.24\textwidth}}
\caption{Constants of the re-identification layer in its final configuration. ``Compared'' = varied in a design comparison on
the validation days (Section~\suppref{sec:s_ablation}); ``previous pipeline'' = inherited from its decide-once layer;
$\ddagger$ = never varied. IoS = intersection over the smaller mask.}\label{tab:s_constants}\\
\toprule
Constant & Value & Role & Origin \\
\midrule
\endfirsthead
\multicolumn{4}{l}{\textit{Table~\ref{tab:s_constants} continued}}\\
\toprule
Constant & Value & Role & Origin \\
\midrule
\endhead
\midrule
\multicolumn{4}{r}{\textit{continued on the next page}}\\
\endfoot
\bottomrule
\endlastfoot
\multicolumn{4}{l}{\textit{Decisions}}\\
Calves & 4 & closed-set rules & the pen \\
Window length & 3~min; one grid from the first crop (Day 3 12:45:16) through all nights & decision unit &
compared: 1, 3, 5~min \\
Crops to score a run & $\geq 2$ usable crops in the window & scoring & dense-query protocol; $\ddagger$ \\
Exemplars per crop score & 5 (both pools) & top-5 mean, Eq.~\eqref{eq:s_sim} & compared: 5, 10, 20 \\
Matcher & three body thirds, orientation maximum, Eq.~\eqref{eq:s_sim} & similarity & compared: 1--6 parts, whole
crop, test-time augmentation \\
Margin & 0.015 & confident window; naming an unlabelled run; joint gain per changed run, Eq.~\eqref{eq:s_gain} &
previous pipeline; $\ddagger$ \\
Hop & 3 consecutive confident windows toward the same calf, held by no other live run, outside disturbed periods &
splits a run when its mask has moved to another calf & design; $\ddagger$ \\
Settling & 2 confident windows agreeing with the label, after the last contest & a run may
feed the pool & design; $\ddagger$ \\
Disturbed period & $\geq 3$ tracker events in the last 5 clock minutes (mask-area collapse, resolved merge, occlusion,
segment opened or closed, detector strike) & blocks hops and label changes; crops are not fed & design; $\ddagger$; see
Section~\ref{sec:s_identity_prov} \\
\midrule
\multicolumn{4}{l}{\textit{Pools}}\\
Anchor weight & 0.6 (temporal pool 0.4) & blend, Eq.~(\mainref{eq:blend}) & compared: 0, 0.5--0.9, 1; 0.6 chosen by the
authors \\
Anchor pool & 7,647 crops per calf from Days 1--2 & frozen reference & Section~\ref{sec:s_anchors} \\
Correspondence & Black $\to$ 3, White $\to$ 1, Half-and-half $\to$ 0, Two-dots $\to$ 2 & training names to week
identities & Section~\ref{sec:s_anchors_pi} \\
Anchor-only fallback & while any calf has $< 5$ visible temporal exemplars & start of the week & follows from the
top-5 score \\
Pool lag & 30~min & no near-duplicate self-matches; causal pool & mirrors the $\pm 30$~min exclusion of the
dense-query protocol; $\ddagger$ \\
Temporal pool sampling & all fed exemplars older than the lag, whole history; 24 clock-hour bins pooled over days,
equal quota per bin, evenly spaced in time within a bin; deterministic & what the temporal score sees & design;
compared with a recency pool \\
Temporal pool cap & 4,000 exemplars per calf & equal pool size (no calf favoured) & $\ddagger$ \\
Pool feeding & settled runs not created by a hop; their usable crops, except those of windows in which the run's
confident choice was another calf or that lie in a disturbed period & which crops enter the pool & design; not compared
with unrestricted feeding \\
Pool floor & removing a run's crops never leaves a calf with $< 5$ exemplars & every calf stays scorable & design;
$\ddagger$ \\
Seed bootstrap & none & the first day is named from the anchors & design; not compared on its own
(Section~\ref{sec:s_abl_anchor}) \\
\midrule
\multicolumn{4}{l}{\textit{Crop gates (a crop that fails is neither scored nor stored)}}\\
Mask area & $\geq 20{,}000$~px & excludes fragments & previous pipeline; $\ddagger$ \\
Neighbour overlap & IoS with every other mask $< 0.10$ & excludes touching calves & previous pipeline; $\ddagger$ \\
Over-extension & area $\leq 1.5\times$ the track's rolling 2-h median area (if $\geq 30$ reference crops) & excludes
two-calf blobs & design; $\ddagger$ \\
Merge guard & $\pm 5$~s around a resolved merge & excludes merge transients & previous pipeline; $\ddagger$ \\
Detector strikes & crops after the first strike of a segment closed by a detector contradiction & excludes masks the
detector disputed & previous pipeline; $\ddagger$ \\
Observation match & $\pm 5$~s & a crop takes the area and overlap of the nearest tracker observation & design; $\ddagger$ \\
\midrule
\multicolumn{4}{l}{\textit{Rules after the pass}}\\
Modal vote & $\geq 3$ confident windows, $\geq 60\%$ agreement, calf free throughout the run & names a run with an
ambiguous mean & compared: with and without \\
Elimination rule & the other three tracks leave one calf free in $\geq 80\%$ of the run's minutes; assign and flag &
names the remaining calf & compared: assign or abstain; the 80\% share $\ddagger$ \\
Short-gap inheritance & self-recovered segment starting $\leq 120$~s after its predecessor, label free & bridges
brief losses & previous pipeline; $\ddagger$ \\
Bijection (one-to-one rule) & two runs on different tracks with the same calf for $> 1$~min: the weaker becomes \qmark;
evidence ranks
appearance $>$ vote or inheritance $>$ other, then confident agreeing windows, then windows & withdraws labels that
cannot all be true & design; $\ddagger$ \\
Spatial re-link of reopened segments & off & -- & compared: on or off \\
\midrule
\multicolumn{4}{l}{\textit{Crops and embedding}}\\
Crop interval & 15~s & exemplar density & compared: 15 or 60~s \\
Canonical crop & mask rotated so that its principal axis is vertical; fill (124, 116, 104) outside the mask; 2nd--98th
percentile contrast stretch on calf pixels; 10-px margin; $224\times224$~px; masks $< 8{,}000$~px refused & one crop
definition for exemplars and queries & design; $\ddagger$ \\
Embedding & DINOv3 \vitS, LVD-1689M weights, 384-dimensional, bfloat16 & features & compared: \vitS, \vitB, \vitL,
\vitG\ (Section~\suppref{sec:s_backbone}) \\
\end{longtable}
}

\paragraph{Scene-dependent constants} Several constants probably depend on the pen, the camera and the coats and would
need re-validation elsewhere: the crop gates (mask area, neighbour overlap, over-extension), the calf area band of the
tracker (Section~\ref{sec:s_trackerrules}), the colour-filter thresholds (Section~\ref{sec:s_noncalf}) and the 0.015
margin, which is of the same order as the matcher's decision margins on dense queries (mean margin of correct decisions
0.0595, 10th percentile 0.0116, three-part exemplars on Day 3; Section~\ref{sec:s_abl_matcher}). None of them was
varied in a design comparison.

\subsection{One decision window}\label{sec:s_identity_window}

The layer walks along the grid of 3-min windows $[t, t + 3~\text{min})$. In each window it performs the following
steps; the thresholds are those of Table~\ref{tab:s_constants}.
\begin{enumerate}
  \item \emph{Stability.} Count the tracker events in the clock minutes before $t$ and decide whether the window lies
  in a disturbed period.
  \item \emph{New runs.} Open an unlabelled run for every segment that starts in the window. A segment removed by the
  colour non-calf filter opens no run and feeds no pool.
  \item \emph{Visible pools.} For each calf, take the temporal exemplars older than the pool lag and sample them evenly
  by clock hour up to the cap, so that a dawn query meets earlier dawns, not only last night's infrared crops.
  \item \emph{Scores.} For every live run, compute the four scores $s_{r,g}$;
  use the anchor term alone during the anchor-only fallback.
  \item \emph{Window assignment.} Solve the Hungarian assignment on the window's score matrix. For each run record the
  assigned calf, its margin over the runner-up, and whether the window is confident. Add the run's scores to its
  accumulated mean.
  \item \emph{Hop check.} For a labelled run whose confident window points to another calf: if that calf is held by
  another live run, or the window lies in a disturbed period, reset the run's dissent count and change nothing.
  Otherwise count the
  dissent; when the hop rule is met, split the run at the first dissent. The tail becomes a new run with the new calf
  and a review flag, and the head's crops after the split leave the old calf's pool.
  \item \emph{Joint re-decision.} Solve the Hungarian assignment on the accumulated means of all live runs. If the
  proposal changes some labels and passes Eq.~\eqref{eq:s_gain} outside a disturbed period, relabel every changed run
  over its whole span, backward and forward, remove its crops from the old calf's pool, flag it as reassigned and mark
  it unsettled, so that its crops enter the new calf's pool only once it settles again.
  Otherwise flag the labelled runs concerned as contested and unsettled; they keep their labels.
  \item \emph{Naming.} An unlabelled run whose accumulated margin reaches the margin for a calf held by no other live
  run takes that calf.
  \item \emph{Settling and feeding.} A labelled run that meets the settling rule, except one created by a hop, adds its
  usable crops to its calf's temporal pool, except those of windows in which its confident choice was another calf or
  that lie in a disturbed period.
  \item \emph{Closing.} Runs whose segments ended in the window are closed.
\end{enumerate}

After the last window, the rules for a closed pen are applied to the whole timeline. (a) The bijection rule demotes the
weaker of any two runs on different tracks that hold the same calf. (b) Up to four sweeps over the unlabelled runs
apply, in this order, the modal vote, the elimination rule and short-gap inheritance; a run named here never feeds a
pool, because the pass over the windows is complete. (c) The bijection rule runs again, and every labelled run that
never settled is flagged as provisional, unless it already carries a short-gap, hop, contested or reassigned flag or
was named by the elimination rule in agreement with its appearance scores.
Runs with any review flag (elimination rule, short-gap
inheritance, hop, contested, reassigned, modal vote, bijection conflict, provisional) are listed for review; runs left
unlabelled are \qmark. The output is a label, or \qmark, for every frame of every segment, written per day.

\subsection{Week mode}\label{sec:s_identity_week}

The layer runs on one merged timeline of all days it is given, so that the temporal pool accumulates across days and
the window grid continues through the overnight recording stops. No seed bootstrap, seam link or composed day-to-day
map is used: the first windows of Day 3, from 12:45:16 to 13:21:16 (52 run-windows), were scored on the anchors
alone, and every later morning is named by the same windows as any other time of day. The seven-day pass read 470
segments and 139,235 crops, of which 129,477 passed the crop gates (4,159 were rejected as over-extended); the colour
filter removed one segment, and before the rules after the pass the bijection rule had demoted three runs. Of 9,268
scored run-windows, 72.9\% were confident. The pass logged 42 short-gap inheritances, 24 elimination-rule assignments that
agreed with appearance and 9 that did not, 16 contested episodes, 6 modal votes, 3 bijection conflicts, 2
reassignments and 1 hop.

\subsection{Provenance of the reported labels}\label{sec:s_identity_prov}

The validation scores of Days 3 and 4 come from a two-day pass of the layer over those two days; the labels of the test days, Days 5 to 9, come from a seven-day pass over Days 3 to 9. Both passes used the
same program version and configuration and read no reference identities. On the validation days the two passes differ in
the label of no segment on Day 3 and of 10 of 81 segments on Day 4:
two short segments at 12:04, unlabelled in the two-day pass
and labelled Black in the seven-day pass, and eight segments between 23:43 and 24:00, inside the separately scored late
stratum (Section~\suppref{sec:s_scoring}). The review flags differ on a few further runs of both days. On Days 3 and 4 the labels drawn in
Fig.~\mainref{fig:week}, counted in the label and review-flag shares of the week (Table~\ref{tab:s_shares}), released in
the label files and shown in the Supplementary Videos are those of the two-day pass; on Days 5 to 9 they are those
of the seven-day pass.

The two passes also differ in how often they treat a window as disturbed. The layer counts tracker events by clock
minute, but keys the counts by hour and minute only, so a pass over several days adds up the events of every loaded day
at the same clock time. In the two-day pass 31.6\% (Day 3) and 27.3\% (Day 4) of run-windows were treated as
disturbed; in the seven-day pass it was 72.8--77.1\% per day. In disturbed windows hops and label changes are blocked and
no crops enter the temporal pool, so the seven-day pass changed labels less readily and fed its temporal pool from fewer
windows than the configuration validated on Days 3 and 4, and its decisions on one day depend on the tracker events
of the other days. We did not measure the effect of this on test-day accuracy; the test results describe the system as
it ran. Correcting the key changes the outputs, so the reported labels keep it.

The running time of the final configuration was not logged. In the anchor-weight comparison
(Section~\suppref{sec:s_ablation}), an earlier version of the layer with anchors, on tracks of the earlier tracker,
needed about 38~min of single-threaded laptop CPU for the two validation days.

\subsection{Code map}\label{sec:s_identity_code}

Table~\ref{tab:s_codemap} maps each stage of the pipeline to the files of the \nolinkurl{code/} folder of the public
repository (Data availability statement of the main article). The scripts were written as cloud notebooks and read and
write a cloud volume; the paths at the top of each file must be adapted. The detector checkpoint and the tracker
backbone are on Hugging Face (Data availability statement of the main article); not included are the anchor pool and
the frame caches.

\begin{table}[htbp]
\centering
\footnotesize
\caption{Pipeline stages and the files of the public repository's \nolinkurl{code/} folder, in run order.}
\label{tab:s_codemap}
\begin{tabular}{@{}Q{0.24\textwidth}Q{0.30\textwidth}Q{0.38\textwidth}@{}}
\toprule
Stage & Output & Files \\
\midrule
Decoding & frames at 5 fps & \nolinkurl{Tol_00e_decode_frames.py} \\
Detector & calf mask labels from the training days; trained RF-DETR-Seg & \nolinkurl{Tol_41_derive_healthy_band.py},
\nolinkurl{Tol_42_export_seg_coco.py}, \nolinkurl{Tol_43_train_rfdetr_seg.py}, \nolinkurl{Tol_44_detector_eval.py} \\
Tracker & anonymous segments, one mask per frame & \nolinkurl{Tol_47_track_v5.py}, \nolinkurl{tol_v5_core.py},
\nolinkurl{Tol_03_track_v4.py} (shared base), \nolinkurl{Tol_47b_launcher.py} \\
Crops and embeddings & canonical crops every 15~s; eight-band DINOv3 \vitS\ embeddings & \nolinkurl{Tol_32_dense_crops.py},
\nolinkurl{Tol_28_build_bands.py} \\
Anchor pool & frozen pool; training-to-week correspondence & \nolinkurl{Tol_50_build_anchor_pool.py},
\nolinkurl{Tol_51_anchor_correspondence.py} \\
Colour non-calf filter & thresholds from the training days; hidden segments & \nolinkurl{Tol_54_crop_colour.py} \\
Re-identification layer & labels, \qmark\ and review flags per frame & \nolinkurl{Tol_30_periodic_identity.py},
\nolinkurl{prod_relabel_v5.py} (final configuration) \\
Mask refinement & repaired fragment masks; identity unchanged & \nolinkurl{Tol_55_mask_refine.py},
\nolinkurl{tol_refine_core.py} \\
Review videos & overlay videos at 50$\times$ speed & \nolinkurl{Tol_17_overlay_video.py},
\nolinkurl{Tol_18_compress_videos.py}, \nolinkurl{Tol_57_side_by_side.py} \\
\bottomrule
\end{tabular}
\end{table}

\FloatBarrier
\section{Frozen anchor pool and label correspondence}\label{sec:s_anchors}

\subsection{Construction}\label{sec:s_anchors_build}

The anchor pool was built once from the two training days, Days 1 and 2, and from nothing else: its manifest
records the training days as its only source and the validation and test days as excluded, and the re-identification layer
refuses a pool whose checksum differs from the manifest. The source was the 15 tracked stretches of the training days,
all tracked by the original SAM~3 except one 43-min stretch on Day 1 (21:23--22:06) tracked by the distilled
student, which contributes 631 crops to the pool. Crops were cut every 15~s from the stored masks, giving 34,328 crops,
and each took its identity from the training-day labels that a veterinarian verified on overlay video
(Section~\suppref{sec:s_reference}). Table~\ref{tab:s_anchorfunnel} shows the filters in order. They are the crop
gates of the re-identification layer (Table~\ref{tab:s_constants}); the exclusion of $\pm 90$~s around each of the 20 mask
faults that the veterinarian listed, for the calves involved; the same exclusion around further mask problems visible
in the tracker output but not listed; and an
area band of $0.44\times$ (day) or $0.43\times$ (dawn, dusk, night) to $1.32\times$ the day's reference calf area, the
median area of the largest daylight mask (86,500~px on Day 1, 87,774~px on Day 2). Every calf was then subsampled
without replacement (fixed random seed) to the smallest count of any calf in each phase (definition~C of
Section~\ref{sec:s_phases}), so that no calf and no phase dominates the pool. Deliberately not done were temporal thinning, removal of near-duplicates, up-weighting of night crops
and calibration or centring of similarities.

\begin{table}[htbp]
\centering
\footnotesize
\caption{Construction of the anchor pool from the training days: crops remaining after each filter, per calf (coat
names). The first row counts all crops before identities were attached; the other totals are sums over calves. The
last two rows give the balanced pool and its quota per phase.}
\label{tab:s_anchorfunnel}
\begin{tabular}{@{}Q{0.37\textwidth}rrrrr@{}}
\toprule
Step & Black & White & Half-and-half & Two-dots & Total \\
\midrule
Crops every 15~s & & & & & 34,328 \\
Crop gates passed, identity verified & 8,183 & 8,153 & 8,382 & 8,356 & 33,074 \\
Outside listed mask faults ($\pm 90$~s) & 7,833 & 7,873 & 8,029 & 8,090 & 31,825 \\
Outside unlisted mask faults ($\pm 90$~s) & 7,808 & 7,861 & 7,984 & 8,060 & 31,713 \\
Inside the area band & 7,727 & 7,742 & 7,966 & 8,009 & 31,444 \\
Balanced pool & 7,647 & 7,647 & 7,647 & 7,647 & 30,588 \\
\quad day / dawn / dusk / night & \multicolumn{4}{c}{5,629 / 376 / 434 / 1,208 per calf} & \\
\bottomrule
\end{tabular}
\end{table}

Each pool entry stores the eight band embeddings of its crop (whole crop and three thirds, upright and rotated), copied
from the training-day embedding files, with the calf, phase, day, time, track and mask area. A check on 200 cached
anchor scores reproduced them to within $1.8\times10^{-7}$. Because the anchors never change, the layer
computes each week crop's anchor score (Eq.~\eqref{eq:s_sim}, against every calf's anchors) once.

As a preview on the training days alone, a pool built from one training day and queried with the other in 3-min
windows assigned 95.7\% (pool from Day 1, queries from Day 2) and 96.0\% (the reverse) of the windows correctly by
Hungarian assignment,
and the whole-day assignment was correct in both directions (smallest margins 0.0188 and 0.0133).

\subsection{Correspondence between training names and week identities}\label{sec:s_anchors_pi}

The training-day labels are in the veterinarian's coat key (Black, White, Half-and-half, Two-dots). The week's
identities are the indices of the reviewed Day 3 chains, the first validation reference. The two were tied together
in three steps, with an acceptance rule fixed before the second step.
\begin{enumerate}
  \item \emph{Automatic match, sealed first.} All 11,815 usable Day 3 crops with a reviewed identity were scored
  against the anchors, and the whole-day matrix of four coat names by four week identities was solved by the
  Hungarian method. It gave Black $\to$ 3, White $\to$ 1, Half-and-half $\to$ 0 and Two-dots $\to$ 2. No other
  validation or test day was read.
  \item \emph{Blind coat key.} The veterinarian named the four calves on a sheet of Day 3 stills labelled A to D,
  without the automatic result: A Two-dots, B Half-and-half, C Black, D White. Night stills of two Day 3 segments
  whose identities had been corrected in the validation review were named consistently with the daylight stills.
  Fig.~\mainref{fig:calves} shows four of the six stills of each calf.
  \item \emph{Acceptance.} The rule was: accept if the blind key equals the automatic match and at least 90\% of
  bootstrap resamples return it; accept as weak if they agree with less support; stop if they differ. The two agreed,
  and all 1,000 resamples of 68 ten-minute blocks returned the same correspondence.
\end{enumerate}

The automatic match was nevertheless thin for one pair. Its best and second-best whole-day solutions differ only by
swapping Half-and-half and Two-dots (mean gap 0.0094 per calf); the margins of the week identities over their
runners-up were 0.0149 to 0.0428, and Two-dots led on the anchor side by only 0.0002. Ten of 12 hourly blocks returned
the accepted correspondence, the two exceptions (22:00 and 23:00) again swapping Half-and-half and Two-dots. In 3-min
windows, the anchors' choice agreed with the accepted correspondence in 96.2\% of day, 88.8\% of dusk and 54.3\% of
night windows (Hungarian assignment: 99.7, 100 and 60.1\%); Table~\ref{tab:s_anchordiag} gives the corresponding values
from the anchor-weight comparison (96.4, 88.8 and 54.3\%). This is why the correspondence rests on the veterinarian's
coat key, with the automatic match able only to veto it, and why the layer relies on the anchors alone only at start-up.

The correspondence is not circular. The labels on both sides come from people; it is one discrete choice among 24
permutations, set by the veterinarian's recognition of the coats and fixed before any anchor-weight comparison was run;
and a wrong choice would show as a consistent permutation error on every scored day. One dependence remains: the
automatic match used Day 3 crops that are later scored, so the permutation on Day 3 is right by construction,
and Days 4 and 5 are its independent tests.

\subsection{Anchor age and the balance of the two pools over the week}\label{sec:s_anchors_age}

Measured from the last training frame, at the midnight that ends Day 2, the anchors were 60.75~h old at the first
validation frame, 101.81~h old at the first test frame and 216~h old at the last (crops of Day 1 were older). In the
seven-day pass, the
label the layer chose agreed more and more with the temporal pool's own first choice, from 79.2\% of the run-windows
scored with both pools on Day 3 to 94.8\% on Day 9, while agreement with the anchors' first choice stayed between 81.5\% and 89.0\%. Over
the same days the mean best temporal similarity rose from 0.768 to 0.821, the mean best anchor similarity stayed between
0.800 and 0.812, and the median anchor margin of the chosen label was 0.024--0.026 on Days 3--5 and 7 and 0.020--0.021
on Days 6, 8 and 9, without a steady decline.
The anchors thus kept their level while the temporal pool, fed with the week's own crops,
became the closer match, which is what the blend in Eq.~(\mainref{eq:blend}) is meant to allow.

\subsection{Storage and one-time cost}\label{sec:s_anchors_cost}

The pool file holds 30,588 crops and is 213.9~MB including metadata; the embeddings take 47.0~MB per calf at this crop
density. The one-time human cost of the pool is listed in Table~\ref{tab:s_cost}.
\FloatBarrier
\providecommand{\plog}{\textsuperscript{\dag}}   %

\section{Re-identification ablations in full}\label{sec:s_ablation}

This section reports every design study of the re-identification layer that was run on verified identity chains. Values marked
\plog\ survive only in the project log (Section~\ref{sec:s_inventory}); all unmarked values were read from retained
result files. The studies used the identity chains verified for Days 3 and 4 (validation). Some of them also scored
Day 5 against its interval notes as written, before that day was set aside for testing; these development comparisons
are marked \emph{Day 5, development}, and Section~\ref{sec:s_splituse} lists each of them with the evidence of the
validation days alone. The main text reports only the validation-day results. Unless a table says otherwise, the
studies ran on the earlier tracker (Section~\ref{sec:s_trackers}), before the final tracker and the anchor pool
existed: they fixed the matcher and the decision rules that the final system uses, but they are not measurements of
the final system. Earlier studies whose labels were later found to be permuted are reported as history in
Section~\ref{sec:s_history}.

Accuracy is measured in different units across studies, and each table names its unit: per query window (matcher
studies), per crop (agreement of a crop's label with the reference identity; a crop counts as wrong whether or not its
run is flagged), per track-minute (one dense crop stands for 0.25 track-minutes) or per labelled calf-minute (the scorer
of the main text). \emph{Silent} errors are wrong labels without a review flag; \emph{coverage} is the share of crops
with a reference identity that received a label; \emph{flagged crops} is the share of all crops of the day that lie on
runs carrying a review flag (in Table~\ref{tab:s_anchor}, the stored share of labelled crops); \emph{unflagged accuracy} is the accuracy on the remaining crops. Table~\ref{tab:s_codes} defines the
codes used in the tables.

\begin{table}[htb]
\centering
\caption{Codes used in the tables of Sections~\ref{sec:s_ablation} and~\ref{sec:s_backbone}.}
\label{tab:s_codes}
\footnotesize
\begin{tabular}{@{}Q{3.0cm}Q{10.2cm}@{}}
\toprule
Code & Meaning \\
\midrule
arm & one configuration in a comparison (one row of a table) \\
earlier / final tracker, slot & as defined in Section~\ref{sec:s_trackers} \\
parts-3 / whole & three-part embedding of the canonical crop (Eq.~\eqref{eq:s_sim}) / one embedding of the whole crop \\
dense / sparse & one canonical crop per 15~s / per 60~s per slot \\
$T$ & length of the decision window (min) \\
top-$k$ & number of nearest exemplars averaged per query crop \\
per-day / week mode & temporal pool rebuilt each morning / accumulated across all days processed. With the recency-ordered pool (A0), a
  window is matched against the exemplars of the last 3~h before the pool lag in per-day mode and of the last 36~h in week
  mode; the even pool (A0e, B50--B90) draws on the whole history \\
A0 & layer without anchors: temporal pool in order of recency, first day started from seed segments \\
A0e & as A0 with the temporal pool sampled evenly over the hours of the day (the pool used in B50--B90) \\
A1 & anchor pool only ($w = 1$) \\
B50 \ldots\ B90 & blended score $w \cdot s_{\mathrm{anchor}} + (1 - w) \cdot s_{\mathrm{temporal}}$ with $w = 0.5 \ldots
  0.9$; B60 is the final configuration \\
\bottomrule
\end{tabular}
\end{table}

\subsection{Matcher families, part granularity and augmentation}\label{sec:s_abl_matcher}

The matcher families were compared on Day 3 on tracks of the SAM~3 teacher, with labels from the verified identity
chain, under two protocols. The \emph{dense} protocol scored 536 query windows of 5~min (140 at night, 396 by day),
each matched against exemplars from the rest of the day with a gap of $\pm$30~min around the query excluded, at least two
crops per query and the mean of the top five exemplar similarities. The \emph{breaks} protocol scored the 21 real
tracker breaks of the day, 19 of which can be decided forward, with the matcher seeing only the crops before the break.
Table~\ref{tab:s_matcher} gives the dense results, Table~\ref{tab:s_breaks} the breaks and Table~\ref{tab:s_parts}
the number of body parts.

Four details add to the account in Section~\mainref{sec:res_ablation}. The appearance families separate only at
breaks, at night and in their margins, and whole crops are numerically ahead of the three-part split at night (90.71
against 88.57\%). The three-part mean margin of correct decisions is the largest of any number of parts, an inverted U
that peaks at three, but its 10th-percentile margin is smaller than the whole crop's (0.0116 against 0.0141), and the
margins of different features lie on different similarity scales. Test-time augmentation changes accuracy by at most
1.4 points and the three-part margin by $+$0.0001, so the final matcher (Eq.~\eqref{eq:s_sim}) uses none. Whole
crops were compared with three parts on query windows and tracker breaks, inside an earlier version of the layer
(Section~\ref{sec:s_abl_density}) and in the backbone study (Table~\ref{tab:s_bb_whole}), but not inside the final
layer.

\begin{table}[htbp]
\centering
\begin{threeparttable}
\caption{Matcher families, dense protocol, Day 3 (validation; teacher tracks). Accuracy per query window (all
$n = 536$, day 396, night 140) with Wilson 95\% confidence intervals \citep[CIs;][]{wilson1927probable}; margin = mean
margin of correct decisions. Lower block: paired differences on the 536 common queries with paired-bootstrap 95\% CIs.}
\label{tab:s_matcher}
\footnotesize
\begin{tabular}{@{}Q{4.6cm}ccccc@{}}
\toprule
Family & All & 95\% CI & Day & Night & Margin \\
\midrule
Exemplars, parts-3 (final) & 94.59\% & [92.34, 96.21] & 96.7\% & 88.6\% & 0.0595 \\
Exemplars, whole crop & 95.34\% & [93.21, 96.82] & 97.0\% & 90.7\% & 0.0469 \\
Hourly banks, parts-3 & 88.43\% & [85.45, 90.87] & 89.7\% & 85.0\% & 0.0444 \\
Hourly banks, whole crop \citep{yang2026lightweight} & 94.40\% & [92.12, 96.05] & 97.0\% & 87.1\% & 0.0381 \\
Colour histogram & 83.21\% & [79.81, 86.13] & 92.2\% & 57.9\% & 0.0474 \\
Position (last seen) & 69.78\% & [65.76, 73.51] & 63.6\% & 87.1\% & 1,526 px \\
Trajectory & 70.34\% & [66.34, 74.05] & 64.4\% & 87.1\% & 1,640 px \\
\midrule
\multicolumn{6}{@{}l}{\emph{Paired difference, points [95\% CI]}} \\
\multicolumn{3}{@{}l}{Exemplars vs hourly banks (both parts-3)} & \multicolumn{3}{l}{$+$6.16 [$+$3.73, $+$8.77]} \\
\multicolumn{3}{@{}l}{Exemplars parts-3 vs hourly banks whole crop} & \multicolumn{3}{l}{$+$0.19 [\mn{2.05}, $+$2.43]} \\
\multicolumn{3}{@{}l}{Parts-3 vs whole crop (both exemplars)} & \multicolumn{3}{l}{\mn{0.75} [\mn{2.80}, $+$1.12]} \\
\multicolumn{3}{@{}l}{Exemplars parts-3 vs colour histogram} & \multicolumn{3}{l}{$+$11.38 [$+$8.20, $+$14.93]} \\
\multicolumn{3}{@{}l}{Exemplars parts-3 vs position} & \multicolumn{3}{l}{$+$24.81 [$+$20.71, $+$28.92]} \\
\bottomrule
\end{tabular}
\end{threeparttable}
\end{table}

\begin{table}[htbp]
\centering
\begin{threeparttable}
\caption{Matcher families, breaks protocol, Day 3 (validation): 21 tracker breaks, 19 decidable forward. Correct =
breaks decided correctly going forward; margin = mean forward margin; bidirectional = breaks where the forward and
backward decisions agree, and the accuracy among them.}
\label{tab:s_breaks}
\footnotesize
\setlength{\tabcolsep}{4pt}
\begin{tabular}{@{}Q{4.0cm}ccc Q{2.8cm}@{}}
\toprule
Matcher & Correct & 95\% CI\textsuperscript{a} & Margin & Bidirectional \\
\midrule
Exemplars, parts-3 (final) & 19/19 & [82.4, 100] & 0.0379 & 9/15; 100\% \\
Exemplars, parts-3 + augmentation & 19/19 & [82.4, 100] & 0.0384 & 9/15; 100\% \\
Exemplars, two parts & 18/19 & [74.0, 99.9] & 0.0369 & 8/15; 100\% \\
Exemplars, whole crop\textsuperscript{b} & 19/19; 18/19 & -- & 0.0346; 0.0302 & 9/15, 100\%; 11/15, 90.9\% \\
Hourly banks, whole crop \citep{yang2026lightweight} & 17/19 & [66.9, 98.7] & 0.0330 & 12/15; 83.3\% \\
Colour histogram & 14/19 & [48.8, 90.9] & 0.0443 & 10/15; 90\% \\
Position (last seen) & 11/19 & [33.5, 79.7] & 210 px & 4/6; 25\% \\
Trajectory & 11/19 & [33.5, 79.7] & 199 px & 1/6; 0\% \\
\bottomrule
\end{tabular}
\begin{tablenotes}\footnotesize
\item[a] Exact binomial interval, computed from the counts.
\item[b] Two runs that differ in the source of the whole-crop embedding (pooled crop embedding; band embedding).
\end{tablenotes}
\end{threeparttable}
\end{table}

\begin{table}[htbp]
\centering
\caption{Number of body parts and test-time augmentation, exemplar matching on Day 3 (validation). Dense accuracy per
query window ($n = 536$; night $n = 140$), breaks correct out of 19, and mean margin of correct dense decisions; each
cell gives no augmentation / augmentation.}
\label{tab:s_parts}
\footnotesize
\setlength{\tabcolsep}{4pt}
\begin{tabular}{@{}ccccc@{}}
\toprule
Parts & Dense accuracy (\%) & Night accuracy (\%) & Breaks correct & Mean margin \\
\midrule
1 (whole) & 95.34 / 95.90 & 90.71 / 92.14 & 18 / 18 & 0.0469 / 0.0471 \\
2 & 94.03 / 94.96 & 87.86 / 87.86 & 18 / 18 & 0.0567 / 0.0573 \\
3 (final) & 94.59 / 94.40 & 88.57 / 89.29 & 19 / 19 & 0.0595 / 0.0596 \\
4 & 93.28 / 94.03 & 89.29 / 89.29 & 18 / 19 & 0.0558 / 0.0540 \\
5 & 92.35 / 93.10 & 88.57 / 88.57 & 18 / 18 & 0.0516 / 0.0493 \\
6 & 91.23 / 91.60 & 86.43 / 87.86 & 19 / 19 & 0.0477 / 0.0451 \\
\bottomrule
\end{tabular}
\end{table}

\subsection{Deciding once per segment versus periodic re-decision}\label{sec:s_abl_periodic}

The previous re-identification layer decided each segment once, chaining tracker breaks forward and filling the remaining segments
in a relaxed second pass. On Day 3 (earlier tracker) it labelled 85.56\% of calf-frames correctly but only 46.5\% at
night and left seven segments unassigned. Its night error was a two-identity swap over 98,443 frames, 46.9\% of that
night\plog, which began with a second-pass label at a margin of 0.0075 and an elimination-rule assignment\plog; with one review
touch the day would have reached 97.5\%\plog. The periodic layer re-decides every 3~min over all concurrent runs, holds
and flags contested labels, and may relabel backwards. On both validation days it made no silent error, and every crop
it left unflagged was correct (Table~\ref{tab:s_decide}). On Day 5 (development), with the same sparse crops and
frozen embeddings, its accuracy was within 0.6 points of the decide-once layer's (87.65\% against 88.25\%\plog), but it turned silent errors into flagged ones: 102 instead of
454\plog\ silent errors, and 342 of its 444 errors (77\%) flagged.

\begin{table}[htbp]
\centering
\begin{threeparttable}
\caption{Deciding once per segment versus periodic re-decision every 3~min (earlier tracker, sparse parts-3 crops).
Accuracy per calf-frame (Day 3, once per segment) or per crop (all other rows).}
\label{tab:s_decide}
\footnotesize
\setlength{\tabcolsep}{3pt}
\begin{tabular}{@{}Q{0.9cm}Q{1.8cm}Q{0.9cm}Q{2.8cm}Q{0.9cm}Q{1.25cm}Q{1.25cm}Q{1.9cm}@{}}
\toprule
Day & Layer & Crops & Accuracy (day / dusk / night) & Silent & Flagged errors & Flagged crops & Unflagged accuracy
  (n) \\
\midrule
Day 3 & once per segment & -- & 85.56\% (night 46.5\%) & -- & -- & -- & -- \\
Day 3 & periodic & 2,454 & 97.68\% (100 / 100 / 91.0) & 0 & 57 & 35.5\% & 100\% (1,642) \\
Day 4 & periodic & -- & 90.86\% & 0 & 378 & 27.0\% & 100\% (2,997) \\
\multicolumn{8}{@{}l}{\emph{Day 5, development}} \\
Day 5 & once per segment & 3,864 & 88.25\%\plog\ (96.6 / 47.7 / 46.0)\plog & 454\plog & 0 & 0 & -- \\
Day 5 & periodic & 3,595 & 87.65\% (96.85 / 44.55 / 36.77) & 102 & 342 & 40.3\% & 95.49\% (2,262) \\
\bottomrule
\end{tabular}
\end{threeparttable}
\end{table}

\subsection{What the pool is fed: the validation days and the loop study}\label{sec:s_abl_loop}

On the validation days the effect of feeding the pool with the layer's own decisions was measured in the backbone study
(Section~\ref{sec:s_backbone}): 5-min windows of the earlier tracker's sparse crops, embedded with \vitS, were assigned one
to one against a pool of correct identities or against a self-fed pool, which started from the first 2~h of correct
labels and then took every decision. With the correct pool, 99.81\% (Day 3) and 98.93\% (Day 4) of windows were
named correctly, 99.26\% of 1,355 together; with the self-fed pool, 88.65\% and 94.07\%, 92.00\% of 1,363 together
(Tables~\ref{tab:s_bb_day} and~\ref{tab:s_bb_self}). At night on Day 3, 99.22\% of windows were named correctly with
the correct pool and 54.26\% with the self-fed pool. Anchors alone are no substitute at night
(Table~\ref{tab:s_anchordiag}).

The loop study (Day 5, development), run before these comparisons, asked whether the embedding or the way the pool is
fed limits windowed re-identification. It used Day 5 against the interval notes as written: 4,285 per-minute crops, 3,864 of them with a reference identity,
16.6~h scored, with $\pm$3~min around each noted change of identity and 22:49--24:00 excluded\plog. Each window was
decided by a one-to-one Hungarian assignment of the live tracks to four pools, with the frozen matcher. Most values exist
only in the project log (Table~\ref{tab:s_loop}); two were later reproduced from retained files of the backbone study
(Section~\ref{sec:s_backbone}): 97.87\% for the correct pool ($T = 5$, 750 windows) and 93.2\% for the self-fed pool.

With correct identities in the pool, the embedding identifies about 98\% of windows. Fed with its own decisions, the
pool locks in its first error: one wrong decision during a busy period (feeding, about 08:00--09:20, and the dusk
activity of 19:30--21:00) enters the pool and turns into a lasting, self-consistent swap of two identities. Every rule
that restricted what entered the pool made matters worse; only external, verified exemplars repaired it. This is the
reason for the frozen anchor pool built once from the expert-verified training days (Section~\ref{sec:s_anchors}),
which replaces the two daily human inputs that the anchored variants of this study needed.

\begin{table}[htbp]
\centering
\begin{threeparttable}
\caption{Loop study on Day 5 (development, before the day was set aside for testing): windowed re-identification
with different sources of pool exemplars, $T = 5$~min unless stated. Accuracy per window.}
\label{tab:s_loop}
\footnotesize
\setlength{\tabcolsep}{4pt}
\begin{tabular}{@{}Q{5.2cm}Q{2.2cm}Q{1.6cm}Q{1.6cm}Q{1.6cm}@{}}
\toprule
Pool fed with & All & Day & Dusk & Night \\
\midrule
Correct identities & 97.9\%\textsuperscript{a} & 99.0\plog & 85.1\plog & 96.2\plog \\
Correct identities, $T = 10$ / 20 min & 98.1 / 98.8\%\plog & 99.3 / 98.6\plog & 83.3 / 100\plog & 97.3 / 100\plog \\
Cold start (first 2~h only) & 75.2\%\plog & 78.9\plog & 70.2\plog & 48.1\plog \\
Own decisions (self-fed) & 93.2\% & 100\plog & 68.1\plog & 54.4\plog \\
Self-fed, only decisions with margin $\geq$ 0.02 / 0.03 / 0.05 & 83 / 78 / 74\%\plog & & & \\
Self-fed, confirmation delay of 2 / 3 windows & 86 / 82\%\plog & & & 46\plog \\
Self-fed, no pool input during busy periods & 62--69\%\plog & & & \\
Self-fed, joint re-solve of the whole day & unchanged\plog & & & \\
Self-fed, human anchor of both busy periods (08:00--09:30, 19:30--21:00) & 98.7\%\plog & 100\plog & -- & 90.1\plog \\
Self-fed, hold during busy periods, 15-min human anchor at each end & 97.7\%\plog\ ($T = 10$: 98.4\%\plog) & 100\plog &
  77--88\plog & 90.1--90.9\plog \\
Self-fed, hold during busy periods, one 5-min human check at each end & 96.8\%\plog & 99.6\plog & 72.1\plog & 90.1\plog \\
Self-fed, dusk anchor ending at 20:30 & 92\%\plog & & & \\
\bottomrule
\end{tabular}
\begin{tablenotes}\footnotesize
\item[a] Project log; reproduced as 97.87\% ($n = 750$ windows) from the retained backbone results.
\end{tablenotes}
\end{threeparttable}
\end{table}

\subsection{Decision window length}\label{sec:s_abl_cadence}

At $T = 5$~min the layer kept zero silent errors but abstained much more, because margins over fewer, longer windows
were thinner (mean 0.017--0.028\plog\ against 0.032--0.037\plog\ at $T = 3$) and fewer runs settled
(Table~\ref{tab:s_cadence}). Shorter windows were worse in another way. An early sweep on 10-s whole-crop observation
embeddings gave, at $T = 1$, 2, 3 and 5~min, 15.7\%\plog\ (coverage 18\%\plog), 95.1, 100 and 100\%\plog\ on Day 3
and 69.4, 70.1, 78.7 and 60.8\%\plog\ on Day 4, with 2,591, 1,658 and 4,545 silent errors on Day 4 at $T = 2$, 3
and 5\plog; these Day 4 counts are partly an artefact of a pool-truncation bug (Section~\ref{sec:s_abl_rules}). After
the bug was fixed, $T = 1$ no longer deadlocked (Day 3 100.00\%\plog) but covered only 77--94\%\plog\ of crops against
86--87\% at $T = 3$\plog. On Day 5 (development),
$T = 1$ produced 1,230 silent errors against 274 at $T = 3$\plog, including a noted exchange of two calves at 20:00
that became silent; the log does not state the feature set or crop density of that comparison, and its crop set differs
from that of Table~\ref{tab:s_decide}. More decisions per hour turned weak labels into settled ones; $T = 3$~min was
kept; against 1~min the choice rested partly on Day 5 (Section~\ref{sec:s_splituse}).

\begin{table}[htbp]
\centering
\caption{Decision window length on the validation days (earlier tracker, sparse parts-3 crops). Agreement per crop,
including flagged errors.}
\label{tab:s_cadence}
\footnotesize
\setlength{\tabcolsep}{4pt}
\begin{tabular}{@{}llccccc@{}}
\toprule
Day & $T$ & Agreement & Silent & Unflagged acc. (n) & Coverage & Flagged crops \\
\midrule
Day 3 & 3 min & 97.68\% & 0 & 100\% (1,642) & 95.3\% & 35.5\% \\
Day 3 & 5 min & 91.58\% & 0 & 100\% (1,173) & 77.1\% & 50.3\% \\
Day 4 & 3 min & 90.86\% & 0 & 100\% (2,997) & 96.8\% & 27.0\% \\
Day 4 & 5 min & 96.31\% & 0 & 100\% (2,329) & 80.5\% & 31.1\% \\
\bottomrule
\end{tabular}
\end{table}

\subsection{Crop density and embedding}\label{sec:s_abl_density}

Dense crops (one per 15~s per slot) were regenerated offline from the stored masks; they are a strict superset of the
sparse crops (one per 60~s), and on Day 3 gave 12,150 crops against 2,577\plog\ (the count used by the layer at the
time). Feature and density interact (Table~\ref{tab:s_density}): the whole-crop embedding made no error on
Day 3 (27 segments) but, without averaging over augmentations, produced silent errors on the fragmented Day 4
(136 segments) at both densities, so it was rejected; with augmentation-averaged observation embeddings it made no
silent error on Day 4 (98.47\%). The three-part embedding made no silent error in any arm on the validation days.
Counted in track time
(Table~\ref{tab:s_density_time}), dense parts-3 crops halved the wrong time over the two validation days. On Day 3
both arms made a single error, on the same flagged segment\plog; in track time the dense arm's wrong label covers more
of that segment (151.1 against 58.1~min)\plog. On Day 5 (development), dense crops gave 89.45\%\plog\ agreement with 54\plog\
silent errors and 99.33\%\plog\ unflagged accuracy at 93.0\%\plog\ coverage, against 86.79\%, 61, 96.05\% and 85.2\%
for sparse crops\plog. Density did not widen the
margins at the overnight recording stops (Section~\ref{sec:s_abl_night}).

\begin{table}[htbp]
\centering
\begin{threeparttable}
\caption{Feature and crop density on the validation days (earlier tracker, $T = 3$~min, before the modal-vote and
elimination rules unless stated). Agreement per crop.}
\label{tab:s_density}
\footnotesize
\setlength{\tabcolsep}{3pt}
\begin{tabular}{@{}Q{0.95cm}Q{2.3cm}Q{0.8cm}Q{1.7cm}Q{2.4cm}Q{0.9cm}Q{2.4cm}@{}}
\toprule
Day & Feature & Crop every & Agreement & Day / dusk / night & Silent & Coverage \\
\midrule
Day 3 & parts-3 & 60 s & 97.68\% & 100 / 100 / 91.0 & 0 & 95.3\% \\
Day 3 & parts-3 & 15 s & 94.31\%\plog & 100 / 100 / 77.5\plog & 0\plog & 97.6\%\plog \\
Day 3 & whole & 60 s & 100.00\%\plog & 100 / 100 / 100\plog & 0\plog & 87.0\%\plog \\
Day 3 & whole & 15 s & 100.00\%\plog & 100 / 100 / 100\plog & 0\plog & 99.2\%\plog \\
Day 3 & whole, augmentation-averaged\textsuperscript{a} & 10 s & 100.00\% & 100 / 100 / 100 & 0 & 86.9\% \\
Day 4 & parts-3 & 60 s & 92.44\%\plog\textsuperscript{b} & 97.9 / 73.4 / 63.3\plog & 0\plog & 92.2\%\plog \\
Day 4 & whole & 60 s & 65.71\%\plog & 70.8 / 43.4 / 52.4\plog & 554\plog & 84.3\%\plog \\
Day 4 & whole & 15 s & 83.24\%\plog & 89.8 / 64.4 / 52.7\plog & 285\plog & 78.4\%\plog \\
Day 4 & whole, augmentation-averaged\textsuperscript{a} & 10 s & 98.47\% & 98.0 / 100 / 100 & 0 & 86.2\% \\
Day 4 & parts-3 & 15 s & 99.43\%\plog & 99.3 / 100 / 100\plog & 0\plog & 74.1\%\plog\ (97.6\%\plog\ with both rules) \\
\bottomrule
\end{tabular}
\begin{tablenotes}\footnotesize
\item[a] Observation embeddings computed by the tracker every 10~s, averaged over augmentations.
\item[b] A later run than Table~\ref{tab:s_cadence} (90.86\%).
\end{tablenotes}
\end{threeparttable}
\end{table}

\begin{table}[htbp]
\centering
\caption{Dense versus sparse parts-3 crops counted in track time (earlier tracker, $T = 3$~min, with the modal-vote
and elimination rules). Every value in this table is from the project log\plog.}
\label{tab:s_density_time}
\footnotesize
\setlength{\tabcolsep}{3pt}
\begin{tabular}{@{}Q{1.4cm}Q{1.5cm}Q{1.4cm}Q{1.9cm}Q{1.1cm}Q{1.6cm}Q{1.4cm}Q{1.4cm}@{}}
\toprule
Day & Crops & Labelled (min) & Wrong (min) & Silent & \qmark\ (min) & Accuracy & Coverage \\
\midrule
Day 3 & sparse & 2,648 & 58.1 & 0 & 20 & 97.80\% & 99.3\% \\
Day 3 & dense & 2,649 & 151.1 & 0 & 19 & 94.29\% & 99.3\% \\
Day 4 & sparse & 3,946 & 293.5 & 0 & 345 & 92.55\% & 92.0\% \\
Day 4 & dense & 4,170 & 17.5 & 0 & 122 & 99.58\% & 97.2\% \\
Both days & dense vs sparse & & 168.6 vs 351.6 & 0 vs 0 & 141 vs 365 & & \\
\bottomrule
\end{tabular}
\end{table}

\subsection{Decision rules}\label{sec:s_abl_rules}

Table~\ref{tab:s_rules} lists the smaller rule ablations. Two results are general. Averaging more exemplars per query
dilutes the match towards a generic calf, the same failure as the averaged hourly banks, so $k$ stays at five and is not
scaled with crop density. In a closed pen of four, a run that is the only one left for one identity is assigned that
identity and flagged, rather than left unlabelled: the remaining identity is a physical fact of the pen. The constants
that were never varied are marked in Table~\ref{tab:s_constants}.

\begin{table}[htbp]
\centering
\caption{Rule ablations of the periodic layer on the validation days (earlier tracker). All values from the project log
except the joint re-decision guard, which is documented in the code.}
\label{tab:s_rules}
\footnotesize
\begin{tabular}{@{}Q{2.4cm}Q{3.0cm}Q{5.4cm}Q{1.5cm}@{}}
\toprule
Rule & Comparison & Result & Kept \\
\midrule
Exemplars per query & top-$k$, $k = 5$ / 10 / 20, dense pool & Day 3 night 77.5 / 76.6 / 50.8\%\plog; Day 4 99.57 /
  71.58 / 59.48\%\plog, with 435 and 356 silent errors at $k = 10$ and 20\plog & $k = 5$ \\
Modal vote & runs labelled by the majority of their confident windows (at least 3 windows, 60\% share) vs not &
  coverage 95.3 $\to$ 98.4\% (Day 3 sparse), 97.6 $\to$ 99.2\% (Day 3 dense), 74.1 $\to$ 78.3\% (Day 4 dense), no
  new silent error\plog; motivating run: 26 of 59 windows confident, two identities tied at 0.781 and 0.783 in the
  mean, 3~h unlabelled\plog & yes \\
Last identity left (elimination rule) & assign and flag vs leave unlabelled & leaving it unlabelled lost 901~min over 17 runs
  on Day 4 (dense); the reference identity was the remaining one in 16 of 17\plog; assigning raised coverage 78.3
  $\to$ 97.6\% and agreement 99.46 $\to$ 99.57\%, still 0 silent\plog & assign and flag \\
Pool cap by crop count & 240 crops vs a 3-h time cap & the count cap cut 10-s pools to their last 40~min and produced
  1,658 silent errors on Day 4\plog: a bug, not a parameter & time cap \\
Joint re-decision guard & joint gain alone vs joint gain with each run's own margin & without the guard, a joint gain
  of $+$0.0556 permuted three of four runs whose own margins were \mn{0.0027}, \mn{0.0116} and \mn{0.0507}, and the
  pools never recovered & guard \\
Relaxed second pass (decide-once layer) & fill of remaining segments at half the margin & produced the Day 3 21:00 swap
  at a margin of 0.0075\plog & removed \\
\bottomrule
\end{tabular}
\end{table}

\subsection{Spatial re-linking of reopened segments}\label{sec:s_abl_reopen}

When the tracker reopens a slot on a calf it had lost, the new segment can sometimes be linked to the old one by mask
overlap alone. A re-link was counted as possible when the new segment's first mask overlapped the same slot's last mask
by an intersection over union (IoU) of at least 0.20 within 120~s. No reopened segment at night was linkable on any day
(Table~\ref{tab:s_reopen}): after a merge the calves have moved, so re-acquisition at night is an appearance problem by
construction. The re-link would also have missed the Day 3 21:00 swap it was designed to catch (link IoU 0.0945 and
0.0\plog). Switched on at sparse density, it raised coverage on Day 4 from 92.2 to 96.8\% for 0.65 points of agreement
and about 10 points more flagged crops (Table~\ref{tab:s_reopen}); it is off in the final system.

\begin{table}[htbp]
\centering
\caption{Spatial re-linking of reopened segments (earlier tracker). Upper block: linkability (IoU $\geq$ 0.20 with the
slot's last mask within 120~s). Lower block: the layer without and with re-linking, sparse crops.}
\label{tab:s_reopen}
\footnotesize
\setlength{\tabcolsep}{4pt}
\begin{tabular}{@{}Q{1.1cm}Q{1.7cm}Q{1.75cm}Q{1.6cm}Q{1.6cm}Q{1.7cm}Q{1.6cm}@{}}
\toprule
Day & Split & Reopened & Linkable & Median IoU & Night reopened & Night linkable \\
\midrule
Day 3 & validation & 14 & 4 (29\%) & 0.074 & 3 & 0 \\
Day 4 & validation & 101 & 66 (65\%) & 0.907 & 5 & 0 \\
Day 5 & test (development) & 37 & 13 (35\%) & 0.011 & 6 & 0 \\
\midrule
Day & Re-linking & Agreement & Silent & Coverage & Flagged crops & \\
\midrule
Day 3 & without & 97.68\% & 0 & 95.3\% & 35.5\% & \\
Day 3 & with & 97.56\%\plog & 0\plog & 95.3\%\plog & 55.0\%\plog & \\
Day 4 & without & 92.44\%\plog & 0\plog & 92.2\%\plog & 36.1\%\plog & \\
Day 4 & with & 91.79\%\plog & 0\plog & 96.8\%\plog & 46.5\%\plog & \\
\bottomrule
\end{tabular}
\end{table}

\subsection{Pool rebuilt each day versus accumulated over the week}\label{sec:s_abl_week}

A temporal pool rebuilt each morning starts empty after every overnight recording stop. The two
modes also differ in how far back a window looks into the recency-ordered pool: to the exemplars of the last 3~h before
the pool lag in per-day mode and of the last 36~h in week mode, a span set to cover the overnight stop; while fewer than
five exemplars of a calf fall in that span, the window is matched against all earlier exemplars of the pool. Accumulating the pool across days
improved the balance of labelled time between the calves on four of the seven days and reduced the unassigned time on
five (Table~\ref{tab:s_weekpool}, earlier tracker and layer\plog). Against the reference identities, week mode reached
95.29\%\plog\ with no silent error\plog\ on Day 5 (development), against 92.15\%\plog\ with 32 silent errors\plog\ in per-day mode
(the log does not record how this week-mode run differed from the dense run of Section~\ref{sec:s_abl_density}, which
scored 89.45\%\plog); on the validation days, against a reference made from the same tracks, the week-mode run scored
89.11\% on Day 3 (no silent error; the flagged night block, with a cold pool on the first day) and 99.94\% on
Day 4. The same comparison on the final tracker (first two rows of Table~\ref{tab:s_finaltracks}) cut silent wrong
time from 121.37 and 139.03 to 0.83 and 4.21 calf-minutes; at night, per-day mode reached only 59.80 and 56.99\%, week
mode 74.52 and 100\%. Day 3 is the first day of both runs, so its part of this gain cannot come from an earlier
day; it reflects settings that differ within the day, among them the 36-h instead of the 3-h span of exemplars and the
count of tracker events, which a pass over more than one day adds up by clock minute
(Section~\ref{sec:s_identity_prov}); their effects were not separated. The anchors then closed most of the remaining gap (Section~\ref{sec:s_abl_final}).

\begin{table}[htbp]
\centering
\caption{Temporal pool rebuilt per day versus accumulated over the week, all seven days (earlier tracker, layer without
anchors). Balance = labelled time of the least-labelled calf divided by that of the most-labelled calf. Every value in
this table is from the project log\plog.}
\label{tab:s_weekpool}
\footnotesize
\begin{tabular}{@{}Q{1.6cm}Q{2.4cm}Q{2.4cm}Q{2.4cm}Q{2.4cm}@{}}
\toprule
Day & Balance, per-day & Balance, week & Unassigned, per-day (h) & Unassigned, week (h) \\
\midrule
Day 3 & 0.95 & 0.95 & 0.7 & 0.3 \\
Day 4 & 0.98 & 0.89 & 2.0 & 6.0 \\
Day 5 & 0.59 & 0.81 & 15.6 & 11.2 \\
Day 6 & 0.76 & 0.95 & 7.7 & 1.5 \\
Day 7 & 0.94 & 0.96 & 4.4 & 2.2 \\
Day 8 & 0.88 & 0.98 & 3.6 & 0.7 \\
Day 9 & 0.85 & 0.85 & 4.0 & 6.0 \\
\bottomrule
\end{tabular}
\end{table}

\subsection{Overnight recording stops: density of exemplars}\label{sec:s_abl_night}

\begin{figure}[htbp]
\centering
\includegraphics{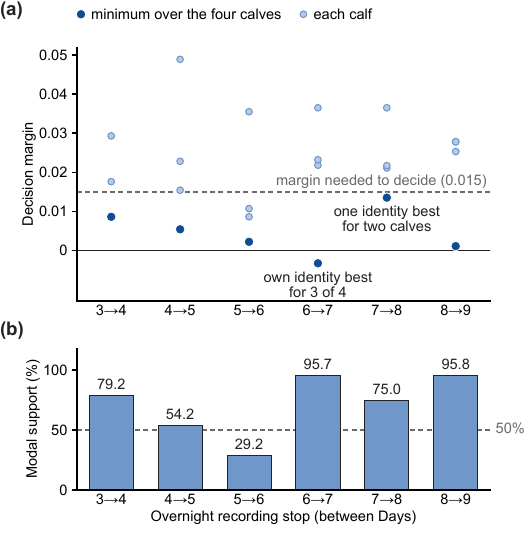}
\caption{The six overnight recording stops (Days 3$\to$4 to 8$\to$9) under the pairwise diagnostic of the earlier
tracker with dense exemplars (Table~\ref{tab:s_nightstops}). (a) Decision margin of each calf (light) and the minimum
per stop (dark); dashed line, the 0.015 margin needed to decide. (b) Modal support of the permutation over 10-min
blocks; dashed line, 50\%. Labels mark the stop that failed the hub check (7$\to$8; all four calves still scored highest
on their own identity) and the stop where only three calves scored highest on their own identity (6$\to$7).}
\label{fig:s_nightmargins}
\end{figure}

Before the anchors existed, each of the six overnight recording stops of the week was tested with a pairwise
diagnostic: the first 240~min after the stop were split into 10-min blocks, each block voted for a one-to-one assignment
against the exemplars of the last 240~min before the stop, and the stop counted as decided only if the modal and the
pooled assignment agreed, the modal support was at least 50\% with at least three votes, every margin reached 0.015, the
similarity matrix passed a hub check (the standard deviations of its row means and of its column means differed by less
than a factor of two) and all four identities were observable. Dense crops gave about 670--960 exemplar crops and 900--985
query crops per identity and stop, against about 200--250 with sparse crops\plog. All six permutations were identical
for sparse and dense exemplars\plog, but none of the six stops reached the 0.015 margin, so every stop stayed flagged
(Table~\ref{tab:s_nightstops}; Fig.~\ref{fig:s_nightmargins}). On the final tracker the same diagnostic returned the
correct assignment at the Days 3--4 stop with a minimum margin of \mn{0.0105} and 60\% support, and flagged it as
well; this matcher differs from the re-identification layer, whose own decisions at the stops are reported in
Section~\mainref{sec:res_nights}.

\begin{table}[htbp]
\centering
\caption{The six overnight recording stops under the pairwise diagnostic (earlier tracker, 240-min windows, parts-3
exemplars). Sparse values from the project log, dense values from the retained result files.}
\label{tab:s_nightstops}
\footnotesize
\setlength{\tabcolsep}{4pt}
\begin{tabular}{@{}Q{1.7cm}Q{1.5cm}Q{1.4cm}Q{1.3cm}Q{2.0cm}Q{3.6cm}@{}}
\toprule
Stop & Min margin, sparse\plog & Min margin, dense & Own argmax (dense) & Modal support, sparse\plog\ / dense & Outcome
  (dense) \\
\midrule
Days 3$\to$4 & $+$0.003 & $+$0.0086 & 4/4 & 79 / 79.2\% & flagged: margin \\
Days 4$\to$5 & $+$0.0004 & $+$0.0054 & 4/4 & 42 / 54.2\% & flagged: margin \\
Days 5$\to$6 & $+$0.0033 & $+$0.0022 & 4/4 & 36 / 29.2\% & flagged: margin and support \\
Days 6$\to$7 & \mn{0.0026} & \mn{0.0033} & 3/4 & 91 / 95.7\% & flagged: margin \\
Days 7$\to$8 & $+$0.0088 & $+$0.0135 & 4/4 & 71 / 75.0\% & flagged: margin and hub \\
Days 8$\to$9 & $+$0.0064 & $+$0.0011 & 4/4 & 79 / 95.8\% & flagged: margin \\
\bottomrule
\end{tabular}
\end{table}

\subsection{Anchor weight}\label{sec:s_abl_anchor}

The anchor arms were run on the earlier tracker's verified tracks of Days 3 and 4 in a two-day week mode, with the
frozen anchor pool of the training days (30,588 crops), the correspondence of training-day to week identities fixed
beforehand by the blind coat key (Section~\ref{sec:s_anchors}), and every other part of the layer unchanged (hysteresis
0.015, top five exemplars, $T = 3$~min, modal vote, elimination and bijection rules). A0 used the recency-ordered
temporal pool and started the first day from seed segments; A1 and the B arms started without seeds, so the first day
start was also decided from the anchors. The B arms therefore differ from A0 in two settings besides the
anchors: the even sampling of the temporal pool and the start without seed segments. The even pool was run on its own
(A0e); the start without seeds was not. Scores count dense crops (one crop = 0.25 track-minutes); 12,071 (Day 3) and
16,688 crops (Day 4) had both a reference identity and a label.

The comparison is at ceiling for accuracy (Table~\ref{tab:s_anchor}): every arm agreed with the reference on 100\% of
crops, with no silent error, coverage 99.4\% (Day 3) and 98.2\% (Day 4), 1.88 calf-hours of \qmark\ over both days and
56.25 track-minutes of \qmark\ where a reference identity existed; paired 10-min block bootstraps against A0 (178 blocks)
gave differences of 0 [0, 0] in wrong, silent and \qmark\ time for every arm. The known hard periods (the Day 3 night
block from 21:00, feeding on Day 4 from 08:00 to 09:20 and dusk from 19:30 to 21:00) had no wrong crop in any arm, and
the pen-wide disturbance of Day 4 23:30--24:00 had 35.25 track-minutes of \qmark\ in every arm. The arms differ only in
review load, stability and margins. The even temporal pool alone (A0e) behaves exactly like A0, so the differences of
the B arms are due to the anchors and the start without seeds, which were not separated. Anchors alone (A1) are weak at night (54.3 and 60.6\% of windows by their own argmax;
Table~\ref{tab:s_anchordiag}): they come from the teacher's masks of the training days, 60.75~h before the first
validation frame, whereas the queries come from the student's masks, so they need the recent appearance supplied by the
temporal pool.

No rule for choosing the weight was fixed in advance; the authors chose $w = 0.6$ after seeing all arms. At this weight
the share of flagged crops was lowest (1.9\% over both days) and no run was contested or reassigned, and 0.6 is the
smallest non-zero weight whose margin at the Days 3--4 stop (\pl{0.0155}) clears the 0.015 hysteresis ($w = 0.5$
gives \pl{0.0124}; without anchors, \pl{0.0151}). Three planned checks were not run: the arms on the final tracker over the seven-day week, a confirmatory run of
A0 against B60 on Day 5, and runs started cold without any day-start information. The review load of the final
system is a different quantity, the share of labelled time carrying a flag (Table~\ref{tab:s_shares}), and is not
comparable with these crop shares. In a seven-day run, A0 scored 89.11\% on
Day 3 rather than 100\%, also against a reference made from the same tracks (Section~\ref{sec:s_abl_week}), so the
pool mode matters as well.

\begin{table}[htbp]
\centering
\begin{threeparttable}
\caption{Anchor weight on the validation days (earlier tracker, two-day run). Every arm agreed with the reference
identities on 100\% of dense crops on both days, with no silent error. Margin = minimum aggregate margin at the decision
of the Days 3--4 overnight recording stop (all arms 4/4 correct).}
\label{tab:s_anchor}
\footnotesize
\setlength{\tabcolsep}{3pt}
\begin{tabular}{@{}Q{1.5cm}Q{0.7cm}Q{3.0cm}Q{1.3cm}Q{1.65cm}Q{1.65cm}Q{1.1cm}@{}}
\toprule
Arm & $w$ & Flagged crops Days 3 / 4 / both & Margin & Contested runs Days 3 / 4 & Confident windows Days 3 / 4 & CPU
  time (min)\textsuperscript{a} \\
\midrule
A0 & 0 & 40.1 / 12.2 / 23.9\% & $+$0.0151 & 2 / 1 & 72 / 74\% & 44 \\
A0e & 0 & 40.1 / 12.2 / 23.9\% & $+$0.0151 & 2 / 1 & 72 / 74\% & 35 \\
A1 & 1 & 20.4 / 4.5 / 11.1\% & $+$0.0280 & 4 / 0 & 73 / 71\% & 2 \\
B50 & 0.5 & 3.2 / 2.0 / 2.5\% & $+$0.0124 & 0 / 0 & 78 / 80\% & 38 \\
B60 (final) & 0.6 & 1.7 / 2.0 / 1.9\% & $+$0.0155 & 0 / 0 & 78 / 79\% & 38 \\
B70 & 0.7 & 6.8 / 3.5 / 4.9\% & $+$0.0187 & 1 / 0 & 75 / 77\% & 38 \\
B80 & 0.8 & 6.9 / 3.7 / 5.1\% & $+$0.0218 & 1 / 0 & 75 / 76\% & 38 \\
B90 & 0.9 & 7.4 / 3.8 / 5.3\% & $+$0.0249 & 1 / 0 & 75 / 74\% & 37 \\
\bottomrule
\end{tabular}
\begin{tablenotes}\footnotesize
\item[a] Single-threaded run time for both days on a laptop CPU, rounded to the minute. Reassigned runs: A0 and A0e 0 / 1,
all other arms 0 / 0.
\end{tablenotes}
\end{threeparttable}
\end{table}

\begin{table}[htbp]
\centering
\caption{How the anchors act (validation days). Anchor-only accuracy: share of 3-min windows whose anchor-only argmax
matches the reference identity. Anchor-only day start: the pairwise diagnostic of Section~\ref{sec:s_abl_night} with the
anchors as the only pool.}
\label{tab:s_anchordiag}
\footnotesize
\begin{tabular}{@{}Q{4.6cm}Q{3.8cm}Q{4.0cm}@{}}
\toprule
Measure & Day 3 & Day 4 \\
\midrule
Anchor-only accuracy, all (day / dusk / night) & 85.0\% (96.4 / 88.8 / 54.3) & 85.7\% (90.5 / 88.5 / 60.6) \\
Windows decided on anchors only (blended arms) & 5.9\% (start-up) & 0.0\% \\
Hub among the anchors & no & no \\
Runs where anchor and temporal pools disagreed (B60) & 1 run (613 crops), 0 wrong & none \\
Anchor-only day start (240 min) & 12:45: 4/4, min margin $+$0.0265, support 100\% (8 votes), decided & 05:44: 4/4, min
  margin \mn{0.0076}, support 100\% (7 votes), flagged \\
Temporal pool at the same stop (reference) & -- & $+$0.0086, support 79\%, flagged \\
\bottomrule
\end{tabular}
\end{table}

\subsection{The re-identification layer on identical final tracks}\label{sec:s_abl_final}

Table~\ref{tab:s_finaltracks} completes the comparison on the final tracks of the validation days. The anchored rows of
Table~\ref{tab:s_finaltracks} differ from its A0 rows in the same two settings (Section~\ref{sec:s_abl_anchor}); neither
was run on its own on the final tracks. Of the two A0 rows, the per-day row used the 3-h span of exemplars and the
week-pool row the 36-h span (Section~\ref{sec:s_abl_week}); Day 3 is the first day processed in both, so the difference
between these two rows on Day 3 does not come from an earlier day. With anchors at
$w = 0.6$, 98.45\% (Day 3) and 98.10\% (Day 4) of trusted calf-time was labelled correctly; the remainder was mostly
time without a mask (38.1 and 69.9 calf-minutes). Accuracy of labelled time (phases as defined by the scorer;
Section~\ref{sec:s_scoring}) was 99.95\% by day, 100\% at dusk and 100\% at night on Day 3, and 99.85\% by day, 100\% at dusk, 100\% at night and 99.99\% at dawn on Day 4. All wrong minutes fell in
daylight, almost all at the start of segments that the detector had opened. The rows with and without the colour
filter differ only on Day 4 (Section~\ref{sec:s_noncalf}). The scores of the final system on Day 5, and its
comparison there with the previous pipeline, are in Section~\ref{sec:s_test24}.

\begin{table}[htbp]
\centering
\caption{Re-identification layer on identical final tracks, validation days (two-day run; the per-day row, one run per day). Accuracy of labelled calf-time; in
brackets wrong flagged / wrong silent / \qmark\ (calf-minutes). Trusted calf-time: 2,557.9 (Day 3) and 4,127.5
calf-minutes (Day 4).}
\label{tab:s_finaltracks}
\footnotesize
\begin{tabular}{@{}Q{4.6cm}Q{3.9cm}Q{3.9cm}@{}}
\toprule
Layer & Day 3 & Day 4 \\
\midrule
Per-day pool (A0) & 90.66\% (113.9 / 121.4 / 0.6) & 91.56\% (165.2 / 139.0 / 450.7) \\
Week pool (A0) & 94.87\% (123.4 / 0.8 / 99.7) & 99.90\% (0.0 / 4.2 / 36.9) \\
Week pool + anchors, no colour filter (B60) & 99.97\% (0.00 / 0.83 / 0.63) & 99.90\% (0.07 / 4.14 / 4.36) \\
Week pool + anchors + colour filter (final) & 99.97\% (0.00 / 0.83 / 0.63) & 99.88\% (0.54 / 4.14 / 3.89) \\
\bottomrule
\end{tabular}
\end{table}

\section{Backbone ablation in full}\label{sec:s_backbone}

The backbone ablation replaced the embedding model and kept everything else fixed. Four DINOv3 models pretrained on
LVD-1689M \citep{simeoni2025dinov3}, \vitS, \vitB, \vitL\ and \vitG, embedded the same saved canonical crops, one per minute
per slot from the earlier tracker: 2,683, 4,275 and 4,303 crops on Days 3, 4 and 5 (each protocol scores the subset
with a reference identity; see its $n$).
Each crop was embedded in the same eight bands (Section~\ref{sec:s_identity_scores}) in bfloat16 precision. Labels
came from the verified identity chains of Days 3 and 4 and from the interval notes of Day 5 as written (Day 5,
development). Every backbone was compared with \vitS\ by a paired bootstrap over 10-min blocks (1,000 resamples), so
that near-duplicate neighbouring crops do not narrow the intervals, pooled over the three days and per day. Five
protocols were run with a top-5 exemplar mean, an abstention margin of 0.015 and a 30-min exclusion gap:
\begin{itemize}
\item P1, per-crop rank-1 accuracy with exemplars within $\pm$30~min of the query excluded ($n = 10{,}678$ over the three
days, 6,814 on the validation days);
\item P2, periodic re-identification: a one-to-one Hungarian assignment per window, with a pool holding the correct
identities or the layer's own decisions (self-fed, started from the first 2~h of correct labels), at $T = 5$ and 10~min
($n = 2{,}105$ windows at $T = 5$ over the three days, 1,355 on the validation days);
\item P3, whole-day cross-day matching;
\item P4, the overnight recording stops with 240-min windows and 10-min blocks;
\item P5, a closed-set linear head trained on Day 3 before 21:00 ($n = 1{,}919$ crops).
\end{itemize}
The main text reports the validation days alone (Tables~\ref{tab:s_bb_day} and~\ref{tab:s_bb_self};
Fig.~\mainref{fig:backbone}); the pooled
estimates of Tables~\ref{tab:s_bb_main} and~\ref{tab:s_bb_paired} include Day 5. On the validation days the per-crop
lead of \vitS\ excluded zero on both days except against \vitL\ on Day 4, and in 5-min windows against a correct pool
every per-day difference from \vitS\ included zero. With a self-fed pool
\vitB\ fell about 9 points below \vitS\ on both validation days, whereas \vitG\ was 9.23 points below on Day 3 and
4.39 points above on Day 4; the pooled deficit of \vitG\ in Table~\ref{tab:s_bb_paired} comes from Day 5, where it
was \mn{16.13} points [\mn{22.66}, \mn{9.80}].

Tables~\ref{tab:s_bb_main}--\ref{tab:s_bb_self} give the main results; the whole-crop variant, the cross-day and
night-stop detail and the linear head follow in Tables~\ref{tab:s_bb_whole}--\ref{tab:s_bb_head}. On the per-crop
measure, the advantage of \vitS\ comes from daylight: at night all four models identify about 85\% of crops. With whole
crops the pooled per-crop order inverts and \vitG\ is best, by 1.14 points pooled and 4.32 points at night, yet with
aggregation into windows all four remain at 98.9--99.2\%. On the validation days alone, with whole crops, \vitL\ and
\vitG\ were as accurate per crop as \vitS\ (89.13 and 89.10 against 88.74\%; \vitB\ 86.98\%), \vitG\ led only on
Day 3, and windows reached 98.89--99.56\%. The three-part split did not help \vitS\ per crop (88.0 against 88.2\%
with whole crops, pooled; 87.92 against 88.74\% on the validation days, with no paired interval stored) and costs the
larger models 1.5--4 points. The linear head trained to 100\% on its training crops for all four models; on clean labels it reached 85.4--91.1\% on Day 4 (92.6--96.2\% with whole crops on Day 5,
Table~\ref{tab:s_bb_whole}), far above the 67--69\% measured earlier on permuted labels
(Section~\ref{sec:s_history}). Tested on the night of Day 3 itself (from 22:00), the head reached 62.9--77.4\%
(Table~\ref{tab:s_bb_head}); its training crops, taken before 21:00, include no night crop, and the accuracy fell as the
model grew.

\begin{table}[htbp]
\centering
\caption{Backbone ablation, parts-3 features, pooled over Days 3--5: per-crop rank-1 (P1) and windowed
re-identification (P2) with 95\% confidence intervals (CIs); differences in points.}
\label{tab:s_bb_main}
\footnotesize
\setlength{\tabcolsep}{3pt}
\begin{tabular}{@{}Q{3.4cm}Q{2.35cm}Q{2.35cm}Q{2.35cm}Q{2.35cm}@{}}
\toprule
Measure & \vitS & \vitB & \vitL & \vitG \\
\midrule
Parameters & 22 M & 86 M & 303 M & 6,716 M \\
Weights, 16-bit (MB) & 43 & 172 & 606 & 13,432 \\
Embedding dimension & 384 & 768 & 1,024 & 4,096 \\
Stored per exemplar, 16-bit (bytes)\textsuperscript{a} & 6,144 & 12,288 & 16,384 & 65,536 \\
\addlinespace
P1 rank-1 ($n = 10{,}678$) & 88.0\% & 86.2\% & 87.1\% & 85.5\% \\
\quad 95\% CI & [86.6, 89.3] & [84.8, 87.5] & [85.8, 88.3] & [84.1, 86.8] \\
\quad day / dusk / night (\%) & 89.4 / 78.5 / 85.3 & 87.3 / 77.0 / 84.9 & 88.2 / 78.2 / 85.5 & 86.4 / 75.2 / 85.4 \\
\quad difference from \vitS & -- & \mn{1.78} & \mn{0.93} & \mn{2.51} \\
\quad 95\% CI & -- & [\mn{2.42}, \mn{1.16}] & [\mn{1.77}, \mn{0.18}] & [\mn{3.36}, \mn{1.66}] \\
\addlinespace
P2 correct pool, $T = 5$~min ($n = 2{,}105$) & 98.8\% & 98.6\% & 98.9\% & 98.6\% \\
\quad 95\% CI & [98.1, 99.3] & [97.9, 99.2] & [98.2, 99.4] & [97.9, 99.3] \\
\quad accuracy when decided; abstained & 99.4\%; 9.9\% & 99.4\%; 10.5\% & 99.4\%; 10.8\% & 99.2\%; 9.5\% \\
P2 correct pool, $T = 10$~min & 99.1\% & 98.7\% & 99.3\% & 98.7\% \\
P2 self-fed pool, $T = 5$~min & 92.4\% & 86.5\% & 92.8\% & 86.2\% \\
\bottomrule
\end{tabular}
\par\smallskip
\parbox{0.92\textwidth}{\footnotesize \textsuperscript{a}\,Eight bands (the whole crop and its three thirds, each at
0$^{\circ}$ and 180$^{\circ}$) of 16-bit values; 1~MB = $10^{6}$ bytes. Only the \vitS\ anchor pool was built
(Section~\ref{sec:s_anchors_cost}).}
\end{table}

\begin{table}[htbp]
\centering
\caption{Paired differences from \vitS, parts-3 features, pooled over Days 3--5 (points, 95\% CI).}
\label{tab:s_bb_paired}
\footnotesize
\setlength{\tabcolsep}{3pt}
\begin{tabular}{@{}Q{3.0cm}Q{3.3cm}Q{3.3cm}Q{3.3cm}@{}}
\toprule
Comparison & \vitB & \vitL & \vitG \\
\midrule
P2 correct pool, all ($n = 2{,}105$) & \mn{0.14} [\mn{0.71}, $+$0.39] & $+$0.10 [\mn{0.33}, $+$0.56] & \mn{0.14}
  [\mn{0.76}, $+$0.43] \\
P2 correct pool, night ($n = 347$) & \mn{0.86} [\mn{1.98}, 0.00] & \mn{0.29} [\mn{0.90}, 0.00] & \mn{0.29}
  [\mn{1.25}, $+$0.61] \\
P2 self-fed pool ($n = 2{,}113$) & \mn{5.96} [\mn{7.83}, \mn{3.98}] & $+$0.38 [\mn{0.33}, $+$1.12] & \mn{6.25}
  [\mn{9.40}, \mn{3.15}] \\
P1 day & \mn{2.10} [\mn{2.87}, \mn{1.33}] & \mn{1.22} [\mn{2.18}, \mn{0.22}] & \mn{3.00} [\mn{3.94}, \mn{1.98}] \\
P1 dusk & \mn{1.43} [\mn{3.58}, $+$0.68] & \mn{0.29} [\mn{4.10}, $+$3.29] & \mn{3.30} [\mn{6.34}, \mn{0.55}] \\
P1 night & \mn{0.45} [\mn{2.01}, $+$0.92] & $+$0.17 [\mn{1.49}, $+$1.72] & $+$0.06 [\mn{2.01}, $+$2.28] \\
\bottomrule
\end{tabular}
\end{table}

\begin{table}[htbp]
\centering
\caption{Backbone ablation per day, parts-3 features: per-crop rank-1 (P1) and 5-min windows against a correct pool (P2)
on the validation days (Days 3 and 4), on the two together, and on Day 5 (development). Difference: from \vitS, in
points, with 95\% confidence intervals (CIs) from paired 10-min block bootstraps per day; no interval exists for the
two validation days together. The self-fed pool is in Table~\ref{tab:s_bb_self}.}
\label{tab:s_bb_day}
\footnotesize
\setlength{\tabcolsep}{3pt}
\begin{tabular}{@{}Q{3.2cm}Q{1.6cm}Q{2.6cm}Q{2.6cm}Q{2.6cm}@{}}
\toprule
Measure & \vitS & \vitB & \vitL & \vitG \\
\midrule
\multicolumn{5}{@{}l}{\emph{P1, per-crop rank-1}} \\
Day 3 ($n = 2{,}555$) & 90.72\% & 88.06\% & 88.61\% & 87.20\% \\
\quad difference & -- & \mn{2.66} & \mn{2.11} & \mn{3.52} \\
\quad 95\% CI & -- & [\mn{3.94}, \mn{1.26}] & [\mn{3.39}, \mn{0.84}] & [\mn{5.04}, \mn{1.91}] \\
Day 4 ($n = 4{,}259$) & 86.24\% & 84.62\% & 85.63\% & 83.47\% \\
\quad difference & -- & \mn{1.62} & \mn{0.61} & \mn{2.77} \\
\quad 95\% CI & -- & [\mn{2.74}, \mn{0.58}] & [\mn{1.90}, $+$0.67] & [\mn{4.04}, \mn{1.44}] \\
Days 3--4 ($n = 6{,}814$) & 87.92\% & 85.91\% & 86.75\% & 84.87\% \\
Day 5 ($n = 3{,}864$) & 88.12\% & 86.75\% & 87.63\% & 86.57\% \\
\quad difference & -- & \mn{1.37} & \mn{0.49} & \mn{1.55} \\
\quad 95\% CI & -- & [\mn{2.51}, \mn{0.29}] & [\mn{2.08}, $+$0.89] & [\mn{3.14}, \mn{0.11}] \\
\addlinespace
\multicolumn{5}{@{}l}{\emph{P2, correct pool, $T = 5$~min}} \\
Day 3 ($n = 516$) & 99.81\% & 99.61\% & 99.42\% & 99.61\% \\
\quad difference & -- & \mn{0.19} & \mn{0.39} & \mn{0.19} \\
\quad 95\% CI & -- & [\mn{0.60}, 0.00] & [\mn{1.19}, 0.00] & [\mn{0.60}, 0.00] \\
Day 4 ($n = 839$) & 98.93\% & 98.57\% & 99.28\% & 98.69\% \\
\quad difference & -- & \mn{0.36} & $+$0.36 & \mn{0.24} \\
\quad 95\% CI & -- & [\mn{1.53}, $+$0.71] & [\mn{0.24}, $+$1.17] & [\mn{1.17}, $+$0.59] \\
Days 3--4 ($n = 1{,}355$) & 99.26\% & 98.97\% & 99.34\% & 99.04\% \\
Days 3--4, $T = 10$~min ($n = 674$) & 99.70\% & 99.11\% & 99.41\% & 99.41\% \\
Day 5 ($n = 750$) & 97.87\% & 98.00\% & 98.00\% & 97.87\% \\
\quad difference & -- & $+$0.13 & $+$0.13 & 0.00 \\
\quad 95\% CI & -- & [\mn{0.66}, $+$0.93] & [\mn{0.66}, $+$0.93] & [\mn{1.43}, $+$1.31] \\
\bottomrule
\end{tabular}
\end{table}

\begin{table}[htbp]
\centering
\caption{Backbone ablation per day, parts-3 features: 5-min windows against a self-fed pool (P2), started from the first
2~h of correct labels, on the validation days (Days 3 and 4), on the two together, and on Day 5 (development).
Difference: from \vitS, in points, with 95\% CIs from paired 10-min block bootstraps per day.}
\label{tab:s_bb_self}
\footnotesize
\setlength{\tabcolsep}{3pt}
\begin{tabular}{@{}Q{3.2cm}Q{1.6cm}Q{2.6cm}Q{2.6cm}Q{2.6cm}@{}}
\toprule
Measure & \vitS & \vitB & \vitL & \vitG \\
\midrule
Day 3 ($n = 520$) & 88.65\% & 79.42\% & 89.42\% & 79.42\% \\
\quad difference & -- & \mn{9.23} & $+$0.77 & \mn{9.23} \\
\quad 95\% CI & -- & [\mn{14.51}, \mn{4.70}] & [0.00, $+$1.94] & [\mn{14.51}, \mn{4.70}] \\
Day 4 ($n = 843$) & 94.07\% & 84.82\% & 94.90\% & 98.46\% \\
\quad difference & -- & \mn{9.25} & $+$0.83 & $+$4.39 \\
\quad 95\% CI & -- & [\mn{12.74}, \mn{5.89}] & [\mn{0.36}, $+$2.34] & [$+$1.68, $+$7.68] \\
Days 3--4 ($n = 1{,}363$) & 92.00\% & 82.76\% & 92.81\% & 91.20\% \\
Day 5 ($n = 750$) & 93.20\% & 93.20\% & 92.80\% & 77.07\% \\
\bottomrule
\end{tabular}
\end{table}

\begin{table}[htbp]
\centering
\caption{Whole-crop features instead of parts-3, pooled over Days 3--5 unless stated. Differences from \vitS\ with whole crops in
points with 95\% confidence intervals (CIs). Linear head trained on Day 3, tested on another day; on Day 5 its
reference identities assume that the Days 4--5 overnight join was correct.}
\label{tab:s_bb_whole}
\footnotesize
\setlength{\tabcolsep}{3pt}
\begin{tabular}{@{}Q{3.4cm}Q{2.35cm}Q{2.35cm}Q{2.35cm}Q{2.35cm}@{}}
\toprule
Measure & \vitS & \vitB & \vitL & \vitG \\
\midrule
P1 rank-1 & 88.2\% & 87.7\% & 88.9\% & 89.4\% \\
\quad 95\% CI & [87.0, 89.3] & [86.6, 88.7] & [87.9, 89.9] & [88.3, 90.4] \\
\quad difference from \vitS & -- & \mn{0.54} & $+$0.69 & $+$1.14 \\
\quad 95\% CI & -- & [\mn{1.49}, $+$0.38] & [\mn{0.28}, $+$1.66] & [$+$0.16, $+$2.18] \\
P1 night & 86.3\% & 88.7\% & 86.4\% & 90.6\% \\
\quad difference from \vitS & -- & $+$2.47 & $+$0.17 & $+$4.32 \\
\quad 95\% CI & -- & [$+$0.54, $+$4.57] & [\mn{2.39}, $+$2.55] & [$+$1.11, $+$7.46] \\
\addlinespace
P2 correct pool, $T = 5$~min & 99.2\% & 99.1\% & 99.2\% & 98.9\% \\
Days 3$\to$4 stop: min margin; support & $+$0.0138; 92\% & $+$0.0143; 100\% & $+$0.0127; 96\% & $+$0.0014; 84\% \\
Linear head, Days 4 / 5 & 88.8 / 92.6\% & 88.6 / 92.8\% & 90.1 / 95.3\% & 91.1 / 96.2\% \\
\addlinespace
\multicolumn{5}{@{}l}{\emph{Validation days only (Days 3 and 4)}} \\
P1 rank-1 ($n = 6{,}814$) & 88.74\% & 86.98\% & 89.13\% & 89.10\% \\
\quad difference from \vitS, Day 3 & -- & \mn{0.78} [\mn{2.16}, $+$0.43] & $+$0.27 [\mn{1.18}, $+$1.55] & $+$2.00
  [$+$0.28, $+$3.71] \\
\quad difference from \vitS, Day 4 & -- & \mn{2.35} [\mn{3.72}, \mn{1.00}] & $+$0.45 [\mn{1.20}, $+$2.07] &
  \mn{0.63} [\mn{2.44}, $+$1.19] \\
P2 correct pool, $T = 5$~min ($n = 1{,}355$) & 99.56\% & 99.56\% & 99.56\% & 98.89\% \\
\bottomrule
\end{tabular}
\end{table}

\begin{table}[htbp]
\centering
\caption{Cross-day matching (P3) and overnight recording stops (P4), parts-3 features. Every backbone returned the
expected assignment of all four calves at every pair of days; per-crop matching across the night is weak, so
aggregation carries the decision.}
\label{tab:s_bb_cross}
\footnotesize
\setlength{\tabcolsep}{3pt}
\begin{tabular}{@{}Q{3.4cm}Q{2.35cm}Q{2.35cm}Q{2.35cm}Q{2.35cm}@{}}
\toprule
Measure & \vitS & \vitB & \vitL & \vitG \\
\midrule
P4 Days 3$\to$4: correct; min margin; support & 4/4; $+$0.0029; 80\% & 4/4; $+$0.0061; 84\% & 4/4; $+$0.0098; 96\% &
  4/4; $+$0.0004; 84\% \\
P4 Days 4$\to$5: min margin; support; own argmax & $+$0.0012; 71\%; 4/4 & \mn{0.0016}; 75\%; 3/4 & \mn{0.0062}; 75\%;
  3/4 & \mn{0.0014}; 50\%; 3/4 \\
P4 Days 3$\to$5 (29.8~h): min margin; support & $+$0.0109; 79\% & $+$0.0137; 71\% & $+$0.0085; 92\% & $+$0.0116;
  79\% \\
P3 Days 3$\to$4 per crop (night) & 77.3\% (48.4\%) & 73.6\% (48.5\%) & 76.9\% (52.0\%) & 74.7\% (40.9\%) \\
P3 Days 4$\to$5 per crop & 81.2\% & 76.6\% & 74.5\% & 75.2\% \\
\bottomrule
\end{tabular}
\end{table}

\begin{table}[htbp]
\centering
\begin{threeparttable}
\caption{Closed-set linear head (P5) and embedding rate. Head trained on Day 3 before 21:00 ($n = 1{,}919$ crops).}
\label{tab:s_bb_head}
\footnotesize
\setlength{\tabcolsep}{3pt}
\begin{tabular}{@{}Q{5.6cm}Q{1.7cm}Q{1.7cm}Q{1.7cm}Q{1.7cm}@{}}
\toprule
Measure & \vitS & \vitB & \vitL & \vitG \\
\midrule
Head, parts-3, other day (Day 4) & 85.9\% & 86.5\% & 85.4\% & 86.9\% \\
Head, whole crop, other day (Day 4) & 88.8\% & 88.6\% & 90.1\% & 91.1\% \\
Head, parts-3 reduced to 384 dimensions, other day (Day 4) & 85.6\% & 85.9\% & 85.1\% & 85.5\% \\
Head, parts-3, same session (Day 3 night) & 77.4\% & 68.3\% & 67.6\% & 62.9\% \\
Embedding rate, one A100, images per second (8 per crop)\textsuperscript{a} & $\approx$ 1,023 & $\approx$ 831 &
  $\approx$ 510 & $\approx$ 60 \\
Embedding rate, one A100, crops per second\textsuperscript{a} & $\approx$ 128 & $\approx$ 104 & $\approx$ 64 &
  $\approx$ 7.5 \\
Embedding time for all 11,261 crops (min) & 1.5 & 1.8 & 2.9 & 25.0 \\
\bottomrule
\end{tabular}
\begin{tablenotes}\footnotesize
\item[a] Mean of the three days. Each crop is embedded as eight images; the timing covers the whole embedding job,
including compressing and writing its results, so these are job rates rather than inference throughput. \vitS\ embeds
17 times as many images per second as \vitG. No rate was measured on an embedded device.
\end{tablenotes}
\end{threeparttable}
\end{table}

\FloatBarrier%
\section{Negative results and project history}\label{sec:s_history}

\subsection{Three phases of evidence}\label{sec:s_hist_phases}

The identity results of this work were obtained in three phases, and the phase decides whether a number can be used.
In the first, the tracker re-anchored its four outputs by appearance every 5~min, and the slot labels it stored were
later found to be permuted; accuracy values from this phase are retracted, and only qualitative lessons survive
(Section~\ref{sec:s_hist_retracted}). In the second, the re-anchoring was made purely spatial and re-seeded the tracker
with stale masks, which drifted onto the floor; nothing from this phase is reported. The third phase used identity
chains verified by the authors; every number in the main text and in Sections~\ref{sec:s_ablation}
and~\ref{sec:s_backbone} comes from it. The share of frames with a wrong label in the first phase, which supports the
fourth lesson of Section~\mainref{sec:disc_why}, was measured afterwards by re-linking its stored masks
(Section~\ref{sec:s_hist_reanchor}).

\subsection{Appearance inside the tracker}\label{sec:s_hist_reanchor}

\begin{figure}[htbp]
\centering
\IfFileExists{fig_s_relink.pdf}{\includegraphics{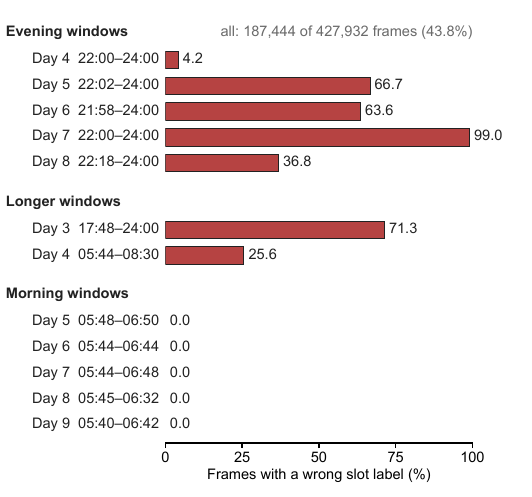}}{\fbox{\parbox{0.8\textwidth}{\centering figure file
fig\_s\_relink.pdf not yet drawn}}}
\caption{Online appearance re-anchoring in the first version of the tracker: share of frames whose stored slot label disagreed with the
identity chain restored by frame-to-frame mask matching, per tracking window (Days 3--9).}
\label{fig:s_relink}
\end{figure}

The first version of the tracker (the re-anchoring tracker of Table~\ref{tab:s_trackers})
re-assigned its four tracked masks to fresh detections by appearance every 300~s, using a Hungarian
match against its appearance pool. With single-crop margins of about 0.02 in that first phase\plog\ this reshuffled identities that the tracker had
followed correctly: in the evening window of Day 5, 18 of 20 re-anchorings permuted the slots\plog. The masks
themselves were sound, so the true identity chain could be restored afterwards by linking each frame's masks to the next
frame's by mask IoU; the median link IoU was 0.980--0.989 per window, and only 421 links fell below 0.20. Against the
restored chains, 187,444 of 427,932 frames (43.8\%) over 12 tracking windows had carried a wrong slot label
(Fig.~\ref{fig:s_relink}). All five morning windows (Days 5--9) were unaffected; the five evening windows and the
windows of Days 3 and 4 were not: 4.2, 36.8, 63.6, 66.7 and 99.0\% of frames on the evenings of Days 4, 8, 6, 5 and
7, and 25.6 and 71.3\% in the windows of Days 4 and 3. Restricted to the three windows of the validation
days (one on Day 3, two on Day 4), 93,814 of 197,213 frames (47.6\%) had carried a wrong
slot label. In the mornings the calves are settled and apart, so
even a weak match lands on the spatially obvious assignment; in the evenings they move and cluster.

Two corrections that followed also failed. Making the re-anchoring purely spatial rejected 417 of 611 assignments
(68.2\%) at a median overlap of 0.000 and re-seeded the tracker with stale masks, which then drifted onto the
floor\plog. Letting the decide-once layer flip a label whenever its forward and backward decisions disagreed made three
flips on Day 3, all wrong, and lowered frame accuracy from 85.56 to 65.24\%. A correction driven by a weak signal is
worse than none: inside the tracker, association must be spatial, and appearance is used afterwards, aggregated over
time and with the right to abstain.

\subsection{Retracted early results}\label{sec:s_hist_retracted}

Tables~\ref{tab:s_retracted} and~\ref{tab:s_retracted_b} list the first-phase results, the values as they were
measured, and what survives. Their labels came from the stored slot keys of Days 3 and 4, which were 71.3\% and
25.6\% permuted, so every accuracy in these tables is unreliable. The most consequential retraction is the identity
ceiling: on the permuted labels a closed-set linear head on frozen \vitS\ embeddings suggested that the crops could not
carry identity, whereas on the verified chains the same kind of head reached 85.9\% across days with \vitS\ and up to
91.1\% with other settings (Table~\ref{tab:s_bb_head}). Two qualitative lessons survived re-testing on clean labels:
aggregating per-frame decisions over time turns unbiased errors into a stable answer, and matching the nearest
individual exemplars beats matching an averaged prototype. The design choices of the final layer therefore rest on the
comparisons of Section~\ref{sec:s_ablation}.

\begin{table}[htbp]
\centering
\caption{Retracted first-phase results (labels later found permuted).}
\label{tab:s_retracted}
\footnotesize
\begin{tabular}{@{}Q{2.8cm}Q{5.6cm}Q{3.8cm}@{}}
\toprule
Study & As measured & Status now \\
\midrule
Single-frame matching at the Days 3--4 stop (averaged prototypes) & 2 of 4 calves correct (chance 1 of 4); one margin
  in four above 0.05; similarities 0.57--0.85\plog & real outcome; its cause was attributed to the embedding rather than
  to the labels \\
Three fixes: canonical crop, augmentation, time-of-day pools & no confident margin in four\plog & worse; not repeated \\
Crop pre-processing, 16 variants, 612 queries & best five variants 82.5--76.1\%, within noise (standard error about 3.2 points);
  a plain box crop without mask second (81.0\%); top-$k$ exemplars beat the averaged prototype in 8 of 8 pairs; per
  hour 85.5\% (19:00), 64.5\% (20:00), 94.8\% (21:00), 87.1\% (22:00), 81.5\% (23:00); modal assignment per hour
  correct in all five hours (support 38.7\% at 20:00, chance 4.2\%) & aggregation and exemplars kept; values unreliable \\
Aggregated matching at the Days 3--4 stop & 4/4 for windows of 2--120 min, minimum margins 0.006--0.027 &
  re-established 4/4 on verified tracks \\
Identity ceiling (linear head) & 77.4\% same session, 68.5\% across days\plog; 2$\times$2 and 4$\times$4 patch grids
  lower\plog & across-days value withdrawn as label noise (85.9\% on clean labels); the same-session value is also
  77.4\% on clean labels (three-part embedding; Table~\ref{tab:s_bb_head}) \\
\bottomrule
\end{tabular}
\end{table}

\begin{table}[htbp]
\centering
\caption{Retracted first-phase results (continued).}
\label{tab:s_retracted_b}
\footnotesize
\begin{tabular}{@{}Q{2.8cm}Q{5.6cm}Q{3.8cm}@{}}
\toprule
Study & As measured & Status now \\
\midrule
Backbones (linear head, same session / across days) & \vitS\ 77.2 / 68.7\%, \vitB\ 84.4 / 67.4\%, \vitL\ 79.4 / 69.0\%,
  satellite-pretrained 7B 58.2 / 54.8\% & conclusion (no gain from capacity) re-confirmed on clean labels \\
Augmentation $\times$ two-part embedding & head across days 68.7 $\to$ 76.2\% & gains attributed to label noise;
  augmentation adds nothing on clean labels (Table~\ref{tab:s_parts}) \\
\vitG\ (LVD-1689M) vs \vitS\ & across days 70.5 vs 68.7\% (pooled) to 69.9 vs 76.2\% (best configuration); embedding
  40.1 vs 2.3 min & conclusion stands on clean labels \\
Three overnight stops, nearest neighbour vs linear head & agreement at all three; support 67, 85 and 50\%\plog; margins
  $+$0.022, $+$0.028, $+$0.003\plog & the slot identity changed within the windows \\
\vitL\ in float16 & NaN embeddings scored as 25.1\%, near chance\plog & rule: bfloat16 and a check that every
  embedding is finite \\
\bottomrule
\end{tabular}
\end{table}

\subsection{Other negative results}\label{sec:s_hist_other}

Table~\ref{tab:s_negative} lists the remaining proposals that were tested or started and then dropped.

\begin{table}[htbp]
\centering
\caption{Other negative or abandoned results.}
\label{tab:s_negative}
\footnotesize
\begin{tabular}{@{}Q{3.2cm}Q{6.0cm}Q{3.0cm}@{}}
\toprule
Proposal & Finding & Consequence \\
\midrule
Move identity decisions back inside the tracker, every $\approx$ 30~s & at 5 of the 6 identity changes that the notes
  record in the previous pipeline's output on Day 5
  all four masks were healthy (32--102 thousand px), so the failure is a mask on the wrong animal, not a missing
  mask; 51.9\% of segment ends (120 of 231, Days 3--5) were caused by merges\plog & rejected: an online decision cannot
  aggregate, use the future or abstain \\
A second detector for gaps & genuine detector under-supply in 1.0, 3.0 and 1.0\% of passes (Days 3, 4, 5); degraded
  slot-time 3.78\%, of which 0.88\% could be reached by scheduling the detector differently\plog & not built \\
Track in daylight only & would not remove identity exchanges (4 of the 5 exchanges between calves in the previous
  pipeline's output on Day 5 were in daylight) and would lengthen the gap to re-acquire from $\approx$ 5.8 to
  9--10~h\plog & rejected \\
Background suppression before embedding & the comparison job stalled for 24.1~h and was cancelled\plog & question open \\
Week run of the layer before anchors & validation 94.98 / 99.57\% crop agreement with no silent error; Day 5 89.45\% with 54 silent errors (as for the
  dense-crop run of Section~\ref{sec:s_abl_density})\plog;
  on Days 6--9 it disagreed with the decide-once layer in 46 intervals of at least 5~min (1,014, 858, 680 and 471~min),
  nearly all flagged\plog & superseded by the anchored layer and the expert review \\
\bottomrule
\end{tabular}
\end{table}
\FloatBarrier
\section{Minute-level scoring of Day 5}\label{sec:s_test24}

Of the five test days, only Day 5 has reference identities, and so a score in calf-minutes; they come from the
veterinarian's interval notes (Section~\ref{sec:s_reference}). The main text reports Day 5 by its events, like Days 6--9
(Section~\mainref{sec:res_test}); this section gives its minute-level scores. The rules for trusted time on this day
are in Section~\ref{sec:s_scoring}.

\subsection{Reference versions and scores}\label{sec:s_test24_scores}

The day is scored against two versions of the reference: the notes as written, made before the final system existed,
and a revised reference that corrects two of their change points. The first author re-examined only the intervals in
which the final system disagreed with the notes and found (i) that the exchange of labels between Half-and-half and
Black happened at 20:08:40, where the video shows the hop, 8.7~min after the noted 20:00:00, and (ii) that the exchange
between White and Two-dots noted at 22:24 did not happen, because the two calves' tracks never touched at that time.
The revised reference therefore has seven intervals and 3,843.23 trusted calf-minutes. Because only disagreements were
re-examined, by one of the authors, any correction can only favour the system, so both scores are given, the notes as
written first; the main text's account of the test week (Section~\mainref{sec:res_test}) rests on the revised
reference.

Against the notes as written, the final system was wrong for 26.07~\calfmin{} (13.44 flagged, 12.63 silent), in six
episodes, and abstained for 198.70~\calfmin, 5.2\% of the 3,825.50~\calfmin{} with a reference identity
(Table~\ref{tab:s_test24}). The accuracy of labelled calf-time was 99.27\%, and 93.0\% of all calf-time with a
reference identity was labelled correctly. Against the revised reference, in which two of the six episodes are errors
of the notes, the wrong time fell to 10.68~\calfmin{} (9.84 flagged, 0.84 silent) and the accuracy rose to 99.70\%:
100\% at dawn, 99.61\% by day, 100\% at dusk and 99.91\% at night. After the overnight stop that preceded Day 5,
all four first labels agreed with the notes, and the dawn phase (512.99 trusted calf-minutes) held no wrong and no
unlabelled minute; for one calf the label came from the joint assignment of all four, while its own windows preferred
another identity by 0.003--0.012. No reference covers 22:49--24:00 (71~min of the night) or the 3~min on either
side of each noted change point, and the veterinarian did not review the final system's own video of this day, so
errors in those stretches cannot be excluded.

\begin{table}[htbp]
\centering
\begin{threeparttable}
\caption{Scores of Day 5 in calf-minutes: final system and previous pipeline (earlier tracker, identity decided once
per segment), on the same trusted calf-minutes, against the notes as written and the revised reference.}
\label{tab:s_test24}\label{tab:s_heldout}
\footnotesize
\setlength{\tabcolsep}{4pt}
\begin{tabular}{@{}Q{2.5cm}rrrrrrr@{}}
\toprule
 & & & \multicolumn{2}{c}{Wrong} & & & Accuracy\textsuperscript{a} \\
\cmidrule(lr){4-5}
Notes & Trusted\tnote{a} & Correct & flagged & silent & \qmark & Uncovered & (\%) \\
\midrule
\multicolumn{8}{@{}l}{\textit{Final system}}\\
As written & 3,825.50 & 3,558.01 & 13.44 & 12.63 & 198.70 & 42.72 & 99.27 \\
Revised\tnote{b} & 3,843.23 & 3,593.86 & 9.84 & 0.84 & 199.05 & 39.64 & 99.70 \\
\addlinespace
\multicolumn{8}{@{}l}{\textit{Previous pipeline}\tnote{c}}\\
As written & 3,825.50 & 3,382.72 & 0.00 & 442.78 & -- & -- & 88.43 \\
Revised & 3,843.23 & 3,429.05 & 0.00 & 414.18 & -- & -- & 89.22 \\
\midrule
\multicolumn{8}{@{}l}{\textit{Accuracy of labelled calf-time by phase (\%)}\tnote{d}}\\
 & Dawn & Day & Dusk & Night & & & \\
\multicolumn{8}{@{}l}{Final system}\\
\hspace{1em}As written & 100 & 99.61 & 95.77 & 96.37 & & & \\
\hspace{1em}Revised & 100 & 99.61 & 100 & 99.91 & & & \\
\multicolumn{8}{@{}l}{Previous pipeline}\\
\hspace{1em}As written & 100 & 96.01 & 47.88 & 41.87 & & & \\
\hspace{1em}Revised & 100 & 96.03 & 52.54 & 47.78 & & & \\
\bottomrule
\end{tabular}
\begin{tablenotes}\footnotesize
\item[a] Trusted: calf-minutes with a reference identity; classes and accuracy as in Section~\mainref{sec:scoring}.
Correct $\div$ trusted: final system 93.0\% (as written) and 93.5\% (revised); previous pipeline 88.43\% and 89.22\%.
\item[b] The notes with two change points corrected: one moved from 20:00 to 20:08:40, one at 22:24 removed
(Section~\ref{sec:s_test24_scores}).
\item[c] Trusted time on Day 5 requires a labelled mask of the previous pipeline (Section~\ref{sec:s_scoring}), so the
previous pipeline has no \qmark{} or uncovered time by construction; it is defined in Section~\ref{sec:s_trackers}.
\item[d] Phases~B of Section~\ref{sec:s_phases}; night ends at 22:49, where the notes end.
\end{tablenotes}
\end{threeparttable}
\end{table}

\subsection{Episodes}\label{sec:s_test24_episodes}

Table~\ref{tab:s_test24ep} lists every episode in which the final system's label disagreed with either version of the
reference. One is a clear error of the re-identification layer (E2). At the feeder, during a cycle of three calves, the tracker's
mask of the White calf hopped to Two-dots within its segment, between about 08:30 and 08:36; at 09:27 a joint
re-decision relabelled the whole segment Two-dots, including the minutes before the hop, and flagged it. The layer's own
3-min windows were right before and after the hop. The real Two-dots calf was meanwhile unlabelled, from 08:20:24 to
08:34:18, because it had lost the one-to-one contest to this segment, so the error is a one-sided wrong label, not an
exchange of two calves' labels. It lasted at least 9.75~min of clock time (9.60 scored \calfmin); its end lies in the
unscored minutes around a noted change point (08:30--08:36), so it may have lasted up to about 15.8~min. The first
author's own 50$\times$ watch of the final system's video of this day noted a calf without a label in these minutes,
but no wrong label (project log): a wrong label that does not change on screen can pass a review at that speed
unnoticed. A short episode of the same kind counts only against the revised reference: at night, just after the White
calf's own labelled run had ended, another track's mask hopped from Two-dots onto White (E7, 0.24~\calfmin, flagged).

Apart from E2 and E7, the wrong labels of this day lasted a few frames or came from the reference. E1 and E4 are blips at
fragments, merges and reopenings: E1 lasted under 2~s, and E4 is five spans of one or two frames at four instants; one
of them, at 11:11:05, is a reciprocal pair lasting one frame,
created by matching fragments. E3 is probably an artefact of the scorer: the previous pipeline's mask at that moment,
about 1.9 times the reference area, covered two calves, and the matching gave it to the White track. E5 and E6 are the
two exchanges that the notes as written imply and the revised reference removes (Section~\ref{sec:s_test24_scores}).
Against the notes as written 12.63~\calfmin{} were wrong without a flag, almost all in E5 and E6; against the revised
reference 0.84, all in E1, E3 and E4.

\begin{table}[htbp]
\centering
\begin{threeparttable}
\caption{Every episode on Day 5 in which the final system's label disagreed with the notes as written or the
revised reference: clock time of the scored spans, label shown and the calf it was on, scored calf-minutes
against each version, review flag and cause.}
\label{tab:s_test24ep}
\footnotesize
\setlength{\tabcolsep}{2pt}
\begin{tabular}{@{}Q{0.6cm}Q{1.9cm}Q{2.2cm}Q{1.2cm}Q{1.2cm}Q{1.7cm}Q{3.75cm}@{}}
\toprule
 & & Label shown & \multicolumn{2}{c}{Calf-min} & & \\
\cmidrule(lr){4-5}
Ep. & Clock time & $\to$ calf & As written & Revised & Flag & Cause \\
\midrule
E1 & 08:19:53--08:19:55 & White $\to$ Two-dots & 0.03 & 0.03 & none & the White segment's mask shrank to a fragment on
  Two-dots for under 2~s \\
E2 & 08:20:14--08:29:59 & Two-dots $\to$ White & 9.60 & 9.60 & contested, reassigned & mask hop at the feeder after
  08:30; a joint re-decision relabelled the whole segment, including the minutes before the hop \\
E3 & 11:07:14--11:08:25 & White $\to$ Two-dots & 0.79 & 0.79 & none & a reference mask covering two calves; probably
  a scorer artefact \\
E4 & four instants, 11:11:05--15:38:41 & various & 0.02 & 0.02 & none & blips of 1--2 frames at fragments, merges or
  reopenings \\
E5 & 20:03:00--20:08:26 & Black $\to$ Half-and-half; Half-and-half $\to$ Black & 5.90 & -- & none & the notes place the
  exchange at 20:00, the video at 20:08:40 \\
E6 & 22:27:00--22:33:40 & White $\to$ Two-dots; Two-dots $\to$ White & 9.74 & -- & provisional (3.85 of 9.74) & the
  notes record an exchange at 22:24 that the tracks rule out \\
E7 & 22:34:39--22:36:05 & Two-dots $\to$ White & -- & 0.24 & provisional & mask hop at night, after the White calf's
  own labelled run had ended \\
\bottomrule
\end{tabular}
\begin{tablenotes}\footnotesize
\item Label shown $\to$ calf: the label the system displayed and the calf it was on according to the reference. The
totals of Table~\ref{tab:s_test24} are computed from the unrounded spans.
\end{tablenotes}
\end{threeparttable}
\end{table}

\subsection{Comparison with the previous pipeline}\label{sec:s_test24_prev}

\begin{figure}[htbp]
\centering
\includegraphics{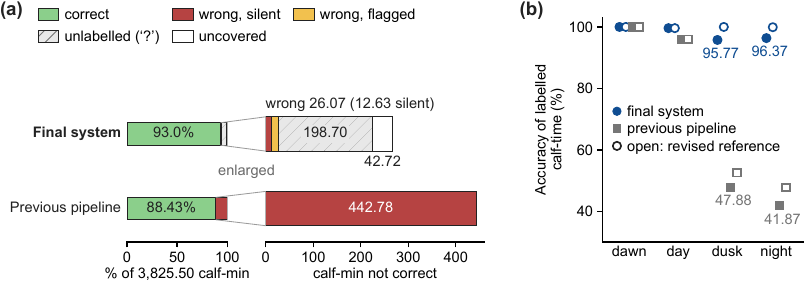}
\caption{Day 5: final system and previous pipeline. (a) The 3,825.50 calf-minutes with a reference identity under the
notes as written, by class; left, shares; right, minutes not correct, enlarged. (b) Accuracy of labelled calf-time by
phase (phases~B, Section~\ref{sec:s_phases}); filled markers, notes as written; open markers, revised reference.}
\label{fig:s_test}
\end{figure}

Because the notes were written on the previous pipeline's video, its masks carry the reference, and it can be scored on
the same calf-minutes (Table~\ref{tab:s_test24}; Fig.~\ref{fig:s_test}). All of its 442.78 wrong \calfmin{} were
silent; one swap of two calves from 20:03 to 22:21 accounted for 274.42 of them. In paired minutes against the notes
as written, where the previous pipeline was silently wrong (442.78~\calfmin) the final system was correct for 225.96,
unlabelled for 165.38, without a mask for 26.20, wrong and flagged for 13.44 and silently wrong for 11.79; where the
previous pipeline was correct, the final system was
silently wrong for only 0.84~\calfmin{} and unlabelled for 33.32. The gap lay mostly at dusk and night. As the
comparison changes tracker and re-identification layer together, it cannot apportion the gain: on identical final tracks only
the pool and the anchors were compared (Section~\ref{sec:s_abl_final}), and on the earlier tracker's crops of this day
only the periodic layer flagged its errors (Section~\ref{sec:s_abl_periodic}).

\subsection{Unlabelled time on Day 5}\label{sec:s_review_q24}

Most of the unlabelled time came from one rule. Traced run by run against the notes as written, the \qmark{} of
Day 5 comes to 198.56 calf-minutes (this count treats frame boundaries slightly differently from the scorer's
198.70): 192.51 from three runs whose labels were withdrawn by the bijection rule, which forbids two concurrent runs
from holding one calf (Section~\ref{sec:s_identity}; the one-to-one rule of Tables~\ref{tab:s_splituse}
and~\ref{tab:s_closedset}), 6.02 of segments too short to name and 0.03 never scored. Each contest began with a
hop of the tracker's mask to a neighbouring calf, at the feeder between about 08:30 and 08:36 and at dusk at 20:08:40
(Section~\ref{sec:s_test24_scores}), and the rule
withdraws the weaker run's label for the whole run. The largest was the Black calf's run of 20:04:55--22:58:55, with
153.28 unlabelled calf-minutes with a reference identity (54.6 at dusk, 98.7 at night) after a contest of only 11.5~min;
the other two were at the feeder, 08:21:53--08:59:04 (29.81) and the Two-dots calf's run of 08:20:24--08:34:18 (9.42),
during episode E2.
For the Black calf the free identity would have been right, but it was free in only 76.4\% of the run's minutes
(project log), below the 80\% that the elimination rule requires before it gives a run the one remaining calf
(Section~\ref{sec:s_identity}). We kept the rule as designed: it trades coverage for one-to-one labels, and a
relaxation that would have labelled about 140 more calf-minutes on this day (project log) was declined
(Section~\ref{sec:s_splituse}).

\section{Expert review of Days 6--9 and label shares of the week}\label{sec:s_review}

The last four test days, Days 6--9, have no reference identities and therefore no minute score; they were checked
instead by a full expert review of the final system's output (Day 5, which has interval notes, is scored in
Section~\ref{sec:s_test24}).

\subsection{Review procedure}\label{sec:s_review_procedure}

A veterinarian, the same expert who verified the training days and named the calves on the blind coat-key sheet
(Section~\ref{sec:s_reference}), watched the final system's output for Days 6, 7, 8 and 9 from the first frame of
each day to the last. The videos show the refined masks of the four tracks, each label in its identity's colour and an
unlabelled track with a grey \qmark. One frame was rendered for every 2~s of recording and played at 25 frames per
second, so the review ran at 50$\times$ real speed. We chose a review of whole days over an audit of randomly sampled
frames because the events that matter most, a wrong label after an overnight stop or two calves merged into one mask,
are short and rare, and a frame sample would most likely miss them.

The reviewer did not see the automatic candidate-event sheet (Section~\ref{sec:s_review_cev}) before his pass was
finished. He wrote a free-text log, one line per observation, giving the video time and the system's label numbers
(0--3), which we translate to coat names with the coat key (Section~\ref{sec:s_reference}). At the top of the log he described how he told the calves apart: label 3 mostly black,
label 1 mostly white, and labels 0 and 2 by the size and position of their white patches; these descriptions match
Half-and-half and Two-dots, respectively. We mapped
each video time to clock time through the frame index of the rendered video. Where the log and the released labels
describe the same change, they agree to within one second of video, i.e.\ under a minute of recording
(Section~\ref{sec:s_review_dawn}). The review checks the system's own
output; it is not an independent annotation, and it records events, not scored minutes.

\subsection{What the review found}\label{sec:s_review_found}

The log holds 52 observations (Table~\ref{tab:s_review_obs}). We sorted them into three categories; the categorisation is
our reading of the free text, not the reviewer's.

\begin{itemize}
\item \emph{A calf without a label} (50 observations): a grey \qmark{} over a calf, or a calf drawn without any label.
Forty-two have a start and an end, typically 1--20~s of video (about 1--17~min of recording); eight are described as
momentary. To the reviewer a \qmark{} and a missing mask look alike, and many of these entries coincide with
stretches in which the tracker had no mask for the calf rather than with the re-identification layer abstaining
(Section~\ref{sec:s_review_cev}).
\item \emph{A mask merge} (one observation): on Day 6 at 09:09:43 the reviewer noted that the Black calf's mask had
joined the White calf's. The candidate sheet has a mask merge starting at 09:10:53 and lasting 16~s; given the precision
of the time mapping this is the same event.
\item \emph{A wrong label} (one observation): the Half-and-half calf labelled White after the last overnight stop
(Section~\ref{sec:s_review_dawn}).
\end{itemize}
The reviewer logged no other wrong identity and no case of two labels on one calf on these four days.

The timed entries without a label (minutes per day in Table~\ref{tab:s_review_obs}) cluster at dusk and night (times
mapped by the authors from video positions): 20:45--23:40 on Day 6, 21:56--23:12
on Day 7, 20:39--24:00 on Day 8 (with up to three calves unlabelled at 21:27--21:44 and 23:41--24:00) and 20:47--21:00 and 23:25--24:00 on Day 9. In daylight the
entries are mostly short and isolated; the exceptions are the Day 9 dawn and a \qmark{} of about 15~min on Day 8
from 08:46.

\begin{table}[htbp]
\centering
\begin{threeparttable}
\caption{Observations in the expert review of Days 6--9, by day and category (categories assigned by the authors from the
free-text log).}
\label{tab:s_review_obs}
\small
\begin{tabular}{@{}lrrrrrr@{}}
\toprule
 & \multicolumn{2}{c}{Calf without a label} & Mask & Wrong & & Timed\tnote{a} \\
\cmidrule(lr){2-3}
Day & timed & momentary & merge & label & All & (min) \\
\midrule
Day 6 & 9 & 3 & 1 & 0 & 13 & 44.6 \\
Day 7 & 10 & 1 & 0 & 0 & 11 & 70.6 \\
Day 8 & 14 & 2 & 0 & 0 & 16 & 110.4 \\
Day 9 & 9 & 2 & 0 & 1 & 12 & 123.4 \\
\midrule
All & 42 & 8 & 1 & 1 & 52 & \\
\bottomrule
\end{tabular}
\begin{tablenotes}\footnotesize
\item[a] Minutes of recording covered by the timed entries without a label, mapped from video time; overlapping
entries are counted twice. Day 9 includes the 82.4-min dawn entry (Section~\ref{sec:s_review_dawn}).
\end{tablenotes}
\end{threeparttable}
\end{table}

\subsection{The wrong label after the last overnight stop (Day 9)}\label{sec:s_review_dawn}

Recording resumed on Day 9 at 05:40 after a stop of 5.67~h. At 05:40:14 four segments opened, one on each calf, and,
as on every morning, each started an unlabelled run that the re-identification layer had to name from appearance. The layer
labelled the Black calf correctly; it labelled the Two-dots calf correctly by modal vote, with a provisional flag; it
labelled the Half-and-half calf White, also flagged provisional; and it left the White calf unlabelled.

\emph{Why the first label was wrong.} We read the stored per-window scores of the wrong run. In each of its seven 3-min
windows before the correction (05:39 to 06:00), the anchor pool on its own ranked Half-and-half first, but the blended
score ranked White first, by 0.003--0.019, because the temporal pool's similarity to White was clearly higher. In the
first window, for example, the anchor similarities were 0.702 for Half-and-half and 0.693 for White, and the temporal
similarities about 0.696 and 0.739. Only one of the seven windows was confident (margin $\geq$ 0.015), so the label stayed
provisional and carried a review flag. The anchors were right here and the temporal pool misled the blend; at the
Day 4 dawn the reverse had happened, when the anchors alone preferred a wrong identity for one calf and the temporal
pool carried the decision (Table~\ref{tab:s_anchordiag}, a diagnostic on the earlier tracker's tracks). Neither pool
alone was reliable at these two dawns. On Day 9 the blend followed the temporal pool for seven windows, and it was the
layer's continued re-deciding through the morning that kept the error to 20.0~\calfmin.

\emph{How it was corrected.} At 06:00:16, 06:03:16 and 06:06:16 three consecutive windows of the run were confident
(margins 0.017, 0.041 and 0.034) for Half-and-half, an identity that no other track held. Three consecutive confident
windows toward a free identity is the layer's rule for a change of identity within a segment
(Section~\ref{sec:s_identity}): it split the run at the first of them and relabelled the rest Half-and-half from
06:00:16. No exemplar had to be removed from the pools. The White calf's track stayed unlabelled until 07:01:44
(81.5~min): in its first ten windows its scores favoured Half-and-half, never by more than 0.015, and after 06:00:16
Half-and-half was held by the corrected track.

\emph{How the review saw it.} The reviewer logged two entries: at 06:00:19 that the calf labelled White from the start
was in fact Half-and-half and that its label changed there, and from 05:40:04 to 07:02:28 that one calf had no label, which
then became White. Had Day 9 been scored, the 20.0~\calfmin{} would count as wrong and flagged, because the run carried
the provisional flag, and the White calf's 81.5~min as unlabelled (\qmark).

\subsection{Automatic candidate-event sheet}\label{sec:s_review_cev}

Before the review we built a sheet of candidate events for Days 3--9 from the refined masks and the released labels,
to direct a reviewer's attention. It has four event types: \emph{calf not drawn}, a track without a mask for at least
1~min; \emph{long unlabelled}, a track carrying \qmark{} for at least 3~min; \emph{mask merge}, rows flagged by the
merge-risk audit of the refined masks (Section~\ref{sec:s_refine}); and \emph{two identities on one calf}, a detection
kept by the refinement that contains the masks of two tracks. Events of one type on the same track less than 30~s apart
form one row and rows shorter than 4~s are dropped; rows of one type on the same track less than 5~min apart form an
episode. The sheet holds 189 rows in 155 episodes (Table~\ref{tab:s_cev}).

The reviewer, who had not seen the sheet during his pass, did not go through it afterwards: its columns for
confirmation, type as seen and notes are empty in all 189 rows. The sheet has
therefore never been reconciled with the review, and its precision and recall are unknown. As a rough indication only, we
matched the rows of Days 6--9 with log entries within $\pm$60~s (last row of Table~\ref{tab:s_cev}). Most rows of
calf not drawn, long unlabelled and mask merge overlap an entry, but only 4 of 29 rows of two identities on one calf do:
two touching calves inside one detection are not an error, and this type was built to over-report. Log entries with no
candidate within 60~s were short: momentary losses of a label, a \qmark{} of 1.7~min on Day 6 below the 3-min threshold,
and the Day 6 merge, whose candidate starts about 70~s later.

\begin{table}[htbp]
\centering
\begin{threeparttable}
\caption{Automatic candidate events, Days 3--9: rows by day and type, episodes and total duration, and the rows of
Days 6--9 that overlap an entry of the expert review.}
\label{tab:s_cev}
\small
\begin{tabular}{@{}lrrrrr@{}}
\toprule
 & Calf not & Two identities & Mask & Long & \\
 & drawn & on one calf & merge & unlabelled & All \\
\midrule
Day 3 & 8 & 7 & 1 & 0 & 16 \\
Day 4 & 15 & 16 & 9 & 1 & 41 \\
Day 5 & 14 & 9 & 2 & 4 & 29 \\
Day 6 & 8 & 5 & 2 & 1 & 16 \\
Day 7 & 10 & 5 & 9 & 1 & 25 \\
Day 8 & 16 & 7 & 5 & 5 & 33 \\
Day 9 & 12 & 12 & 2 & 3 & 29 \\
\midrule
Rows, all days & 83 & 61 & 30 & 15 & 189 \\
Episodes & 70 & 44 & 26 & 15 & 155 \\
Total duration (min) & 422.85 & 53.35 & 15.86 & 444.83 & \\
Overlap, Days 6--9\tnote{a} & 40/46 & 4/29 & 13/18 & 10/10 & \\
\bottomrule
\end{tabular}
\begin{tablenotes}\footnotesize
\item[a] Rows that overlap a log entry within $\pm$60~s, out of all rows of that type on Days 6--9. A heuristic match,
not a reconciliation; the sheet's precision is unknown.
\end{tablenotes}
\end{threeparttable}
\end{table}

\subsection{Label and review-flag shares over the week}\label{sec:s_review_shares}

Table~\ref{tab:s_shares} gives, for each day of the week and for each phase, the share of track time that carried a calf
label, was unlabelled (\qmark) or had no mask, together with the share of labelled time on runs that carry at least one
review flag. The states were computed per 5-fps frame from the released labels on the refined masks; track time is the
recorded time summed over the four tracks, so these shares describe coverage, not correctness, and are not comparable
with the scores against reference identities (Table~\mainref{tab:identity} and Table~\ref{tab:s_test24}). The week raster of Fig.~\mainref{fig:week} is drawn
from the same states. The released labels of Days 3 and 4 are those of the two-day pass of the re-identification layer,
and those of Days 5 to 9 those of the seven-day pass (Section~\ref{sec:s_identity_prov}).

The unlabelled share is largest on Day 5, where it comes from the three withdrawn runs described in
Section~\ref{sec:s_review_q24}, and next largest on Days 9 and 8, the dawn case above and the dusk and night entries
of the review. By phase, labels are almost complete by day and least complete at night, where both the unlabelled and
the no-mask shares are highest. The same identity was shown on two tracks for 0.73~min in the whole week, all of it at
rule boundaries shorter than a minute.

Between 5.8\% and 24.8\% of the labelled time on a day carried a review flag. This is the part of the output a reviewer
would check first; it is a different quantity from the share of flagged crops used in the anchor-weight comparison
(Section~\ref{sec:s_ablation}), which was measured on the earlier tracks over the validation days only.

\begin{table}[htbp]
\centering
\begin{threeparttable}
\caption{Shares of track time by label state, per day and per phase, from the released labels on the refined masks,
Days 3--9, and share of labelled time carrying a review flag.}
\label{tab:s_shares}
\small
\begin{tabular}{@{}lrrrr@{}}
\toprule
 & Labelled & \qmark & No mask & Flagged\tnote{a} \\
 & (\%) & (\%) & (\%) & (\% of labelled) \\
\midrule
\multicolumn{5}{@{}l}{\textit{Per day}}\\
Day 3 (validation) & 98.17 & 0.06 & 1.77 & 9.0 \\
Day 4 (validation)\tnote{b} & 98.07 & 0.29 & 1.40 & 5.8 \\
Day 5 (test) & 92.92 & 5.48 & 1.60 & 16.0 \\
Day 6 (test) & 98.32 & 0.18 & 1.50 & 24.8 \\
Day 7 (test) & 97.89 & 0.19 & 1.93 & 9.8 \\
Day 8 (test) & 95.76 & 1.79 & 2.45 & 16.7 \\
Day 9 (test) & 95.78 & 3.09 & 1.13 & 18.5 \\
Week, Days 3--9\tnote{b} & 96.60 & 1.68 & 1.68 & \\
Test days, Days 5--9 & 96.11 & 2.17 & 1.72 & \\
\midrule
\multicolumn{5}{@{}l}{\textit{Per phase, whole week}\tnote{c}}\\
Dawn & 96.12 & 2.68 & 1.20 & \\
Day\tnote{b} & 99.09 & 0.44 & 0.41 & \\
Dusk & 91.46 & 3.60 & 4.94 & \\
Night & 89.37 & 5.02 & 5.61 & \\
\bottomrule
\end{tabular}
\begin{tablenotes}\footnotesize
\item[a] Share of labelled track time on runs that carry at least one review flag of the re-identification layer
(Section~\ref{sec:s_identity}).
\item[b] The rest of Day 4, and of the week and daytime rows, is the non-calf track hidden by the colour filter
(10.49~min; Section~\ref{sec:s_noncalf}).
\item[c] Phases~B of Section~\ref{sec:s_phases}.
\end{tablenotes}
\end{threeparttable}
\end{table}

\subsection{Review effort}\label{sec:s_review_effort}

Table~\ref{tab:s_cost} lists the playing times of the training-day verification and of watching one full day as overlay video.
The veterinarian also reviewed the overlay videos of Days 3 and 4 end to end (Section~\ref{sec:s_reference}); their
playing time is not reported here. The Day 5 interval notes were written while watching that day's overlay video of
the previous pipeline (20~min 51~s). These are playing times. The time the reviewers actually spent, including pauses,
rewinding and writing, was not recorded for any review, so the video lengths are lower bounds.

\section{Related-work positioning}\label{sec:s_related}

Table~\ref{tab:s_related} sets this study beside the closest work on identity over long periods in livestock video and
on visual identification of cattle. The rows differ in what they evaluate, so the identity measures are not comparable
across rows; the table shows instead the horizon over which identity was evaluated, whether markers or external
identities were used, and whether the video included breaks in recording. Values are those reported in each study's
abstract unless a table note says otherwise; `not stated' means that the sources we read do not give the value.

\begin{landscape}
\begin{table}[htbp]
\centering
\fontsize{7.5}{8.8}\selectfont
\setlength{\tabcolsep}{3pt}
\setlength{\belowcaptionskip}{0pt}%
\begin{threeparttable}
\caption{Positioning of this study among long-term livestock tracking and visual cattle identification studies.}
\label{tab:s_related}
\begin{tabular}{@{}Q{\dimexpr(\linewidth-10\tabcolsep)*11/100\relax}Q{\dimexpr(\linewidth-10\tabcolsep)*21/100\relax}Q{\dimexpr(\linewidth-10\tabcolsep)*15/100\relax}Q{\dimexpr(\linewidth-10\tabcolsep)*15/100\relax}Q{\dimexpr(\linewidth-10\tabcolsep)*13/100\relax}Q{\dimexpr(\linewidth-10\tabcolsep)*25/100\relax}@{}}
\toprule
Study & Animals and sensing & Identity horizon evaluated & Markers or external identities & Breaks crossed & Identity measure reported \\
\midrule
\citet{psota2020longterm} & pigs in group pens; overhead camera & 15 videos of 30~min & ear tags & not evaluated & precision and recall above 95\%; 92.6\% and 82.5\% with tag identity\tnote{a} \\
\addlinespace[1pt]
\citet{guzhva2018now} & 252 dairy cows; 3 top-down cameras over an automatic-milking waiting area & two 1-h recordings & data markers; gate identities for validation & no & 23 of 26 tracks correct \\
\addlinespace[1pt]
\citet{vanderzande2021individual} & pigs in two pens; overhead cameras & two 7-h videos, one per pen & none & no & tracking measures \\
\addlinespace[1pt]
\citet{yang2024longterm} & group-housed pigs; overhead camera & 24-h video dataset & marked backs\tnote{b} & not stated & HOTA, MOTA, IDF1 \\
\addlinespace[1pt]
\citet{hao2026longterm} & pigs in group pens; video & not stated & not stated & not stated & not quoted\tnote{c} \\
\addlinespace[1pt]
\citet{ngobibinbe2026hmm} & pigs in one pen; video tracker & 10~min & sparse, uncertain feeder identities & no & F1 \\
\addlinespace[1pt]
\citet{bi2026automated} & nursery pigs; fixed high-angle camera, foundation-model segmentation & one 132-min video; 550 one-minute clips & none & no & 132-min video: zero identity switches on 132 sampled frames; clips: above 80\% of 4,927 one-minute tracks fully correct \\
\addlinespace[1pt]
\citet{han2025knowledge} & cattle in a barn; 5 synchronised cameras & one test day of a 2-day dataset & periodic face recognition at feeding & not stated & association precision 84.48\% \\
\addlinespace[1pt]
\citet{wang2026tracking} & 13 dairy cows; free-stall barn video & six test videos of 5~min to 1~h\tnote{d} & identity classifier, no markers & no\tnote{d} & IDF1 0.946 \\
\addlinespace[1pt]
\citet{yamamoto2025entire} & dairy cows in a whole barn; multiple cameras & not stated & none (location only) & not stated & MOTA about 90\%, IDF1 about 80\% \\
\addlinespace[1pt]
\citet{andrew2021visual} & dairy cows, open herd; overhead camera & single images & none & not applicable & 93.8\% (trained on half the herd) \\
\addlinespace[1pt]
\citet{yu2025holstein} & 90 dairy cows; 3 ceiling cameras & single images collected over 7 days & none (tracklets used for training) & not applicable & above 96\% per image \\
\addlinespace[1pt]
This study & 4 dairy calves; one overhead camera, infrared at night & 2 training days, then 2 validation and 5 test days & none read & six overnight stops of 5.67--5.81~h; first labels correct after five & validation days: accuracy of labelled calf-time, calf-minutes by class; test days: wrong labels counted against the expert's review and notes \\
\bottomrule
\end{tabular}
\begin{tablenotes}\fontsize{7.5}{8.8}\selectfont
\item HOTA, higher-order tracking accuracy; IDF1, identity F1 score; MOTA, multi-object tracking accuracy. Breaks
crossed: whether the evaluated video included a break in recording, such as a nightly stop.
\item[a] The first value is the abstract's, for location only; the other two are averages of the study's Table~2, with and without
annotations on the first frame.
\item[b] Letters or numbers marked on the pigs' backs for manual identification; from the article's Methods section,
not its abstract.
\item[c] Tracking measures for this study reached us only through a search-engine summary; we did not read the full text
and do not quote them.
\item[d] From the article's full text (its Table~3), not its abstract; no break in recording is crossed within a video.
\end{tablenotes}
\end{threeparttable}
\end{table}
\end{landscape}

\section{Cost and scaling arithmetic}\label{sec:s_scaling}

Table~\ref{tab:s_cost} lists what the system cost to run on this pen. The rest of the section collects the inputs
behind the scaling argument of Section~\mainref{sec:limitations} and says what each implies for a large herd. Every
input was measured on one pen of four calves or taken from the cited sources; none of the implications was tested.

\begin{table}[htbp]
\centering
\footnotesize
\begin{threeparttable}
\caption{Cost of running the system for one camera over one pen of four calves.}
\label{tab:s_cost}
\setlength{\tabcolsep}{5pt}
\begin{tabular}{@{}Q{4.4cm}Q{8.8cm}@{}}
\toprule
Item & Cost \\
\midrule
\multicolumn{2}{@{}l}{\emph{Running cost, Days 3--9 (120.00 h of video, 2,159,944 frames at 5 fps)}} \\
Tracking (A10 GPU) & 159.56 A10 GPU-hours in all; 1.33 per hour of video (3.76 fps); 1.36 with copying of the
  video\tnote{a}\ (Section~\ref{sec:s_compute}) \\
Peak GPU memory & 2.20 GiB allocated, 2.45 GiB reserved \\
Host memory & $\leq$ 6.69 GiB \\
Re-identification layer & offline, CPU only; running time not logged (Section~\ref{sec:s_identity_prov}) \\
Mask refinement (re-detection, A10) & 16.5 A10 GPU-hours for Days 5--9 (90.46~h of video); 109.9 and 139.8~min for
  Days 3 and 4 (Section~\ref{sec:s_refine}) \\
\addlinespace
\multicolumn{2}{@{}l}{\emph{One-time, before deployment}} \\
Detector training & 5.46 A100 GPU-hours, training days only (Section~\ref{sec:s_detector}) \\
Tracker student & distilled once from training-day frames on an A100, with the recipe of \citet{yang2026lightweight}
  (Section~\ref{sec:s_students}) \\
Verification of the training days\tnote{b} & 37.96 min of 50$\times$ overlay video watched by the veterinarian
  (119.24 verified calf-hours) \\
Coat key & one sheet of blind stills named by the veterinarian (Section~\ref{sec:s_anchors_pi}) \\
\addlinespace
\multicolumn{2}{@{}l}{\emph{Per day of operation}} \\
Crops to embed (DINOv3 \vitS) & nominally 17,280 per 18-h day, one per calf every 15~s (about two small images per
  second); the week's pass read 139,235 crops, which include the tracker's own crops every 60~s
  (Sections~\ref{sec:s_identity_week} and~\ref{sec:s_abl_density});
  model of 22 million parameters, about 43~MB of 16-bit weights \\
Watching the whole day as overlay video\tnote{b} & 21~min 3~s to 21~min 55~s at 50$\times$ for a full day
  (Videos S2--S7, Table~\ref{tab:s_videos}) \\
Labelled time carrying a review flag & 5.8--24.8\% per day, Days 3--9 (Table~\ref{tab:s_shares}) \\
\bottomrule
\end{tabular}
\begin{tablenotes}\footnotesize
\item[a] Copying the video files to the GPU node; cutting and embedding the crops are not included.
\item[b] Human times are video playing times; the reviewer's working time was not recorded
(Section~\ref{sec:s_review_effort}).
\end{tablenotes}
\end{threeparttable}
\end{table}

\paragraph{Herd sizes} US dairy production has concentrated in large herds \citep{macdonald2020consolidation}.
Table~\ref{tab:s_herd} gives the share of US milk cows held by farms with more than 999 cows. In 2017, the 189 farms
with 5,000 or more cows held 16.4\% of milk cows (over 1.5 million), the largest farms milked more than 25,000 cows, and
half of all US milk cows were in herds of 1,300 or more. Larger farms are also more likely to milk three times a day
instead of twice \citep{macdonald2020consolidation}, which matters for the parlour route of
Section~\mainref{sec:nextsteps}.

\begin{table}[htbp]
\centering
\footnotesize
\begin{threeparttable}
\caption{US dairy farms with more than 999 milk cows and their share of the national milk-cow inventory.}
\label{tab:s_herd}
\begin{tabular}{@{}lrrrrrr@{}}
\toprule
 & 1992 & 1997 & 2002 & 2007 & 2012 & 2017 \\
\midrule
Farms & 564 & 878 & 1,256 & 1,582 & 1,807 & 1,953 \\
Share of milk cows (\%) & 9.9 & 17.5 & 28.8 & 39.9 & 48.7 & 55.2 \\
\bottomrule
\end{tabular}
\begin{tablenotes}\footnotesize
\item Source: \citet{macdonald2020consolidation}, Table~1.
\end{tablenotes}
\end{threeparttable}
\end{table}

\paragraph{What is closed-set in the re-identification layer} Table~\ref{tab:s_closedset} lists the parts of the re-identification layer
that assume a closed group of known size and what each would need on a farm where animals number in the thousands and
move between pens. The pattern is the same throughout: every assumption holds per pen if the pen's roster is known and
current, and none holds for a barn treated as one open population, where an animal absent from the pools would also
have to be recognised as new \citep{scheirer2013toward,wang2024open}. In this pen the elimination rule made 33 assignments
over the week, 9 of them against the appearance evidence (Section~\ref{sec:s_identity_week}).

\begin{table}[htbp]
\centering
\footnotesize
\setlength{\tabcolsep}{4pt}
\begin{threeparttable}
\caption{Closed-set assumptions of the re-identification layer and what each would need at herd scale.}
\label{tab:s_closedset}
\begin{tabular}{@{}Q{0.22\linewidth}Q{0.34\linewidth}Q{0.38\linewidth}@{}}
\toprule
Component & Assumption in this study & Needed at herd scale (untested) \\
\midrule
Joint assignment every 3~min & the four identities of the pen compete for the segments in view & assignment over the pen's roster, with an `unknown' option for animals not on it \\
Elimination and one-to-one rules & the pen holds exactly four calves, so the last segment takes the last identity, and labels that cannot be one-to-one are withdrawn & valid only with a complete, current roster; on Day 5 the one-to-one rule produced 192.51 of the 198.56 unlabelled calf-minutes (Section~\ref{sec:s_review_q24}) \\
Frozen anchor pool & four identities, named once from a blind coat key & one pool per animal, named from an external identity source such as RFID, added and retired as animals move \\
Temporal pool & accumulates from the layer's own labels over the week, at most 4,000 exemplars per identity & kept per pen; needs a rule for retiring animals that leave \\
Colour non-calf filter & thresholds learned from black-and-white calves on straw & thresholds re-learned for other coats and bedding \\
\bottomrule
\end{tabular}
\end{threeparttable}
\end{table}

\paragraph{Tracker cost per camera} The tracking cost of Table~\ref{tab:s_cost} is for four calves. The tracker's
memory attention runs once per tracked
object: in our earlier benchmark it took about 109~ms per frame with four objects, more than twice the student
backbone's time, and with 25--28 objects the tracker ran at about 1.1~fps \citep{yang2026lightweight}. That comparison
used one pig sequence and did not vary the object count under control, so it shows a per-object cost but not its slope.
The GPU budget of a farm therefore grows with the number of pens and with the number of animals each camera tracks.
An earlier analytic memory budget fits the embedding model within 1.6~GB of an NVIDIA Jetson Orin NX
\citep{yang2026lightweight}, but its speed on such a device, and the tracker's, were not measured here; with a peak
of 2.45~GiB of GPU memory, the tracker, not the embedding, sets the hardware requirement.

\paragraph{Exemplar storage} The frozen anchor pool holds 7,647 exemplars per calf of 6,144 bytes each (eight
384-dimensional vectors in 16-bit floating point), so the anchors take 47.0~MB per identity (1~MB = $10^6$ bytes).
At the same density, 2,000 identities would need about 94~GB and 15.3 million exemplars. Storage is therefore not the
binding constraint, and matching cost stays bounded as long as each segment is compared only with the pools of the
animals on its pen's roster.

\paragraph{Human effort} A review restricted to flagged and unlabelled intervals is smaller than a full-day review
(Table~\ref{tab:s_cost}), but its saving was not measured: the automatic list of candidate events was never reconciled
with the expert review (Section~\ref{sec:s_review_cev}). On Day 6, 24.8\% of labelled time was flagged, yet the expert
review found no wrong label that day. Human effort of both kinds, the one-time check behind the frozen pool
(Table~\ref{tab:s_cost}) and any review of the output, grows with the number of pens;
Section~\mainref{sec:limitations} names the one-time check as a practical limit.

\clearpage\phantomsection
\section*{Supplementary videos}
\addcontentsline{toc}{section}{Supplementary videos}

\noindent\textbf{Supplementary Videos S1--S7.} The final system's identity labels on Days 3--9 (one file per day,
Table~\ref{tab:s_videos};
Days 3--4 validation, Days 5--9 test), drawn on the refined masks at 50 times normal speed (one frame per 2~s of
recording, 25 frames per second, 640\,$\times$\,360 pixels). The calendar date and clock time are printed in each
frame. Colours and numbers name the calves: red 0, Half-and-half; green 1, White; blue 2, Two-dots;
yellow 3, Black. A grey \qmark{} marks an unlabelled segment. While people were in the pen, the whole picture is
mosaicked and marked `Hidden: people in the pen'; the feed alley beyond the rail is mosaicked throughout (Ethics
statement of the main article). The videos of Days 6--9 are re-encoded copies of those watched in the expert review
(Section~\ref{sec:s_review}). The mosaic was added after the review, so the reviewer saw Days 6--9 without it. Videos S1
and S2 show the labels of the two-day pass of the re-identification layer, from which the validation scores of Days 3 and
4 come, and Videos S3--S7 those of the seven-day pass (Section~\ref{sec:s_identity_prov}).

\begin{table}[htbp]
\centering
\caption{Supplementary Videos S1--S7: day, date printed in the frames, split, playing time and the minutes of
recording during which the whole picture is mosaicked.}
\label{tab:s_videos}
\footnotesize
\begin{tabular}{@{}lllllr@{}}
\toprule
Video & Day & Date (2024) & Split & Playing time & Mosaicked (min) \\
\midrule
S1 & 3 (12:45--24:00) & 22 April & Validation & 13 min 23 s & 26.1 \\
S2 & 4 & 23 April & Validation & 21 min 44 s & 150.3 \\
S3 & 5 & 24 April & Test & 21 min 39 s & 90.1 \\
S4 & 6 & 25 April & Test & 21 min 3 s & 121.4 \\
S5 & 7 & 26 April & Test & 21 min 4 s & 179.4 \\
S6 & 8 & 27 April & Test & 21 min 55 s & 38.8 \\
S7 & 9 & 28 April & Test & 21 min 51 s & 48.6 \\
\bottomrule
\end{tabular}
\end{table}

\bibliographystyle{elsarticle-harv}
\bibliography{references}